\documentclass[letterpaper]{article} % DO NOT CHANGE THIS
\usepackage{aaai2027}  % DO NOT CHANGE THIS
\usepackage[hyphens]{url}  % DO NOT CHANGE THIS
\usepackage{graphicx} % DO NOT CHANGE THIS
\usepackage{natbib}  % DO NOT CHANGE THIS AND DO NOT ADD ANY OPTIONS TO IT
\usepackage{caption} % DO NOT CHANGE THIS AND DO NOT ADD ANY OPTIONS TO IT
\usepackage{amsmath}
\usepackage{amssymb}
\usepackage{booktabs}

\newtheorem{proposition}{Proposition}

\title{From Wasserstein Distances to Wasserstein Barycenters:\\
Prediction-Space Ensembling in Set-Valued Knowledge Distillation}

\author{
    Pengcheng Xu, Wenbo Zhang, Jing Zhang
}
\affiliations{
    University of California, Irvine
}

\newcommand{\pd}{\mathrm{pearson}\Delta}
\newcommand{\E}{\mathbb E}
\newcommand{\R}{\mathbb R}
\newcommand{\ip}[2]{\langle #1,#2\rangle}
\newcommand{\norm}[1]{\lVert#1\rVert}
\newcommand{\sg}{\operatorname{sg}}
\newcommand{\guide}[2]{\item[\ref{#1}.] #2 (p.~\pageref{#1}).}
\begin{document}
\maketitle

\begin{abstract}
Distilling a model that predicts entire cell populations requires a student to reproduce a set of gene expression profiles.
A common strategy is to refine the loss, on the premise that it compares the two sets too coarsely.
Yet the primary score on our perturbation benchmark measures only the correlation of mean changes in expression.
Variation across training runs accounts for an estimated quarter of the gap to perfect correlation.
We therefore propose Distill, Then Average, which pools the predictions of students trained with the same moment matching loss and different random seeds.
The pool shares its mean with the Wasserstein barycenter of the students' predictions, so both receive the same score.
At matched cell count, pooling five students improves correlation by $0.0179$ over one member, with gains on all $70$ evaluation perturbations.
Calibrating a shared offset improves the pool further, while none of ten loss changes gives a reliable gain on this cell line.
On CIFAR-100, averaging improves accuracy by $2.42$ percentage points, and the pool is also a better teacher for a new student than the original network.
Code: \url{https://github.com/explcre/wasserstein-ensemble-set-distillation}.
\end{abstract}

\section{Introduction}

Knowledge distillation trains a small student to reproduce the predictions of a larger teacher.
Consider a teacher that predicts how an entire population of cells will change when exposed to a compound~\citep{state2025}.
The teacher takes the identity of the compound, which specifies the \emph{perturbation}, and a sample of unexposed \emph{control cells}.
It predicts a population of exposed cells, so the student must reproduce a set of vectors, one gene expression profile per cell.

Much of the work on set-valued distillation focuses on the discrepancy between the teacher's and student's sets.
Wasserstein knowledge distillation (WKD) can compare the moments of diagonal Gaussians fitted to the sets~\citep{wkd2024}.
The Sinkhorn divergence from optimal transport~\citep{cuturi2013,feydy2019} and kernel maximum mean discrepancy (MMD)~\citep{gretton2012} can distinguish sets that agree on these moments.
Other losses compare patterns across coordinates using correlation or concordance~\citep{dist2022,lin1989}.
Refining the loss makes sense if the student falls short because the existing comparison is too coarse.
Yet this premise leaves open whether the evaluation can detect the distinctions a finer loss makes.
It also leaves unclear how much error to attribute to the loss when retraining the same student changes its predictions.

Our perturbation benchmark illustrates why both issues matter.
First, the primary score correlates predicted and measured changes in mean gene expression relative to control cells.
A student could therefore give every cell the same expression profile and still score perfectly if it got the means right.
Second, these means vary across students trained with the same loss but different random seeds.
We estimate that this variation accounts for about a quarter of the gap to perfect correlation.
Matching distribution shape more closely thus targets differences the score largely ignores, while the loss itself never directly compares students across runs.

We therefore propose Distill, Then Average.
We train several students with the same moment matching loss and different seeds, then combine their predicted cells into one set, the \emph{pool}.
Averaging leaves any shared bias intact, so we use withheld training measurements to estimate a common offset across perturbations.
We subtract each student's estimated offset before pooling.
The Wasserstein geometry behind this loss also gives a way to average several sets.
The distribution that minimizes the sum of squared distances to the students' predictions is their Wasserstein barycenter.
Simple pooling has exactly the same mean as this barycenter and therefore receives the same score.

At matched cell count, pooling five students raises the correlation from $0.885$ to $0.903$, and all $70$ held-out perturbations improve.
Under the same training protocol, none of ten changes to the loss yields a reliable improvement.
Calibration, which corrects a bias that survives averaging, improves the pool further.
The benefit of averaging extends to CIFAR-100, where it improves accuracy by $2.42$ percentage points.
There we also distill the pool into a single new student, which outperforms a student taught by the original teacher with the same loss.

\paragraph{Contributions.}
\begin{enumerate}
\item \textbf{A simple method for set-valued distillation.}
We combine prediction pooling with offset calibration using measurements held out from training perturbations.
Taking two snapshots per run halves the training cost at a fixed pool size, and distilling the pool into a new student restores a single forward pass at some loss of accuracy.
\item \textbf{An analysis of what each remedy can reach.}
Starting from the metric alone, we show that it offers little reason to reweight genes and bound how much a change in distribution shape can help through the sampled mean.
We then split the remaining error into seed variance, which averaging reduces, and shared error, and show why pooling and the barycenter score equally.
\item \textbf{A controlled comparison of loss design and averaging.}
We test ten loss changes and averaging under one protocol, pairing training runs by seed.
We show how the choice of control cells and the number of predicted cells can distort comparisons.
We control both by sharing the same sample of inputs, or \emph{control block}, and matching cell counts.
\end{enumerate}

\section{Related Work}

\paragraph{Distillation objectives.}
Our baseline adapts the feature loss of WKD (WKD-F), which treats spatial positions in a feature map as a set~\citep{wkd2024}.
Fitting a diagonal Gaussian to this set yields a loss on means and standard deviations that transfers directly to cell populations.
We compare it with losses that retain more distributional information, including the Sinkhorn divergence previously used for distillation~\citep{sinkd2024}.

A different approach replaces classical matching of softened class probabilities~\citep{hinton2015} with Pearson correlation, as in DIST~\citep{dist2022}.
We test a related criterion, Lin's concordance~\citep{lin1989}, which also penalizes differences in location and scale and has been used for perturbation prediction~\citep{xcell2026}.
How far to follow the teacher is a question in itself, since trusting it everywhere can mislead~\citep{lan2026clockdistill,lan2027trust}.

Other work varies when a teacher intervenes during on-policy training~\citep{zhang2026uopd,huang2026guide} or how a student solves a task.
For instance, a planner directing an executor can outperform supervised distillation at the same data budget~\citep{xiong2026enhancing}.
We hold both architectures fixed to isolate the effects of changing the loss and combining predictions.

\paragraph{Ensembles and weight averaging.}
Combining predictions from different training runs gives a deep ensemble~\citep{lakshminarayanan2017}, for which the role of diversity remains debated~\citep{abe2022deep,theisen2023ensembles}.
In language model reasoning, diversity can arise during training or prediction.
DIVE evolves separate skill populations to reduce optimization variance~\citep{xiong2026dive}, while SWAP generates diverse candidates for one planning step~\citep{xiong2025deliberate}.
Here we measure how much diversity arises from repeating the same training procedure.

To deploy a single network, one can average weights along a trajectory~\citep{izmailov2018swa} or across fine-tuning runs~\citep{wortsman2022soups}.
A second route is to distill the ensemble into a new student~\citep{allenzhu2023ensemble}.
Distribution distillation~\citep{malinin2020ensemble}, multi-head students~\citep{tran2020hydra} and diversity-preserving weight averaging~\citep{nam2021diversity,nam2022improving} aim to retain differences among members.
Our image experiments compare weight averaging with the simpler option of distilling the ensemble's average logits.

\paragraph{Barycenters and cell populations.}
When the predictions are distributions, the choice of average can matter even if the means agree.
\citet{dognin2019wasserstein} combine classifiers using a Wasserstein barycenter over labels.
In Euclidean space, the characterization of \citet{agueh2011} implies that a barycenter preserves the weighted average of the means.
Yet even in one dimension, probability and quantile averages can differ in spread~\citep{lichtendahl2013average}, a distinction we examine for cell populations.

Perturbation predictors range from graph-based regressors~\citep{roohani2024gears} to foundation models~\citep{cui2024scgpt} and models trained on large perturbation datasets~\citep{state2025,tahoe100m2025,tahoex1_2025}.
Because simple baselines remain competitive~\citep{ahlmanneltze2025}, we measure gains against a fixed student.
The choice of metric also matters because scores based on mean changes can reward mode collapse~\citep{mejia2025}.
In one study, increasing the weight on MMD improved shape scores while mean prediction worsened~\citep{ocoot2026}.
We therefore evaluate mean prediction and distribution shape separately.

\section{Problem Setup}

\paragraph{Task.}
To study how these scores depend on the predicted population, we use a single cell line, C32, from Tahoe-100M~\citep{tahoe100m2025}.
Each population is a matrix with one row per cell and one column for each of $G=2000$ highly variable genes.
Given control cells and a perturbation, a frozen STATE teacher trained with C32 held out predicts such a matrix~\citep{state2025}.
The teacher has $108.7$ million parameters, while the student is a set transformer from the same family with $3.21$ million trainable parameters.

The published split assigns $348$ perturbations to training, $56$ to validation and $735$ to testing.
We evaluate all $70$ test perturbations with at least $100$ cells on the evaluation plate, each corresponding to a different drug.
Training is transductive because the teacher supplies predictions even for these evaluation perturbations.
For training perturbations we also use measurements where available, but no validation or test measurement supervises a student.
One hyperparameter, the scale of the transport loss, was chosen using evaluation distributions (see the supplement).

\paragraph{Correlation of mean changes.}
To score a prediction for perturbation $p$, we average each gene's expression over cells to obtain the vector $\hat\mu_p$.
Subtracting the control mean $\mu_0$ from both $\hat\mu_p$ and the measured mean $\mu_p$ gives two vectors of changes.
We compute their Pearson correlation across genes for each perturbation, then average over all $P$ evaluation perturbations to obtain
\begin{equation}
\begin{aligned}
\hat\Delta_p&=\hat\mu_p-\mu_0,\qquad \Delta_p=\mu_p-\mu_0,\\
\mathrm{pearson}\Delta&=\frac1P\sum_{p=1}^P
\operatorname{corr}_g(\hat\Delta_p,\Delta_p).
\end{aligned}
\label{eq:metric}
\end{equation}

Equation~\eqref{eq:metric} ignores any redistribution of expression among cells that preserves each gene's mean.
Even changes to the means can go undetected because Pearson correlation is the cosine between vectors centered across genes.
For example, doubling every predicted change preserves the score, as does any transformation $\hat\Delta_p\mapsto a\hat\Delta_p+b\mathbf{1}$ with $a>0$ and scalar $b$.

\paragraph{Training loss.}
Our baseline loss penalizes errors in both magnitude and spread, even when the score ignores them.
For each sampled perturbation we draw target cells with replacement, choosing uniformly between teacher predictions and measurements when both are available.
Given this target set $Y$ and the student's prediction $X$ for a sample of controls, WKD-F~\citep{wkd2024} minimizes
\begin{equation}
\mathcal L = \rho\|\mu(X)-\mu(Y)\|^2
            +\|\sigma(X)-\sigma(Y)\|^2 .
\label{eq:wkdf}
\end{equation}
Here $\mu$ contains gene means and $\sigma$ contains sample standard deviations, with $10^{-5}$ added to each variance before taking the square root.
At $\rho=1$ this loss is the squared Wasserstein distance $W_2^2$ between diagonal Gaussians with these moments, while our baseline sets $\rho=2$ to favor the mean.

Since the student also learns from measured populations, success on the task can differ from fidelity to the teacher~\citep{stanton2021kd}.
The teacher scores $0.8472$ relative to the mean of all controls on the plate.
The student averages $0.8882$ over the five seeds used to compare losses, each scored on its own block of controls.

\section{What Limits a Distilled Student?}
\label{sec:analysis}

Three sources of error can keep the student from reaching perfect correlation.
It may systematically misestimate mean expression, its predictions may fluctuate with the sampled cells, or independently trained students may disagree.
We examine how the score weights errors across genes and how much a loss could gain by reducing sampling noise.
We then isolate disagreement across runs, which a loss evaluated within one run can affect only indirectly.

\subsection{Local weighting of errors across genes}

If a student systematically underestimates large changes, it is tempting to give more weight to the genes that change most.
To see whether the score favors such weighting, consider a single perturbation and drop the index $p$.
Write $x_c$ for a vector centered across genes and $\eta=\hat\Delta-\Delta$ for the prediction error.
Since correlation depends on direction, we project the centered error onto the space perpendicular to the measured change $\Delta_c$.
Let $P_\perp$ denote this orthogonal projection and assume both centered changes are nonzero.
The supplement gives proofs of all propositions.

\begin{proposition}[Local weighting]
\label{prop:uniform}
To second order in $\eta_c$, the correlation deficit is
\begin{equation}
1-\operatorname{corr}_g(\hat\Delta,\Delta)
\ \approx\ Q(\eta):=\frac{\|P_\perp\eta_c\|^2}{2\|\Delta_c\|^2}.
\label{eq:H}
\end{equation}
\end{proposition}

Every direction that remains after projection receives the same weight, although the projection removes more of some errors than others.
For an error in gene $g$ alone, the fraction of its squared length that survives is $1-1/G-\Delta_{c,g}^2/\|\Delta_c\|^2$.
Thus the larger the centered change in that gene, the less an isolated error of a given size matters.
Errors across genes interact through the projection, so the score alone offers little reason to upweight the largest changes.
Reweighting could still improve estimation, particularly when the teacher's targets differ from the measurements used for scoring.

\subsection{The limit imposed by sampling noise}

Even if the loss weights genes exactly as desired, the predicted mean can fluctuate with the sample of control cells.
A loss that alters the spread of the predicted population could help by reducing these fluctuations.
To isolate this possibility, fix the perturbation and reference and write $\hat\mu=m+z$ for a given student.
Here $m=\mathbb E\hat\mu$ is the expected prediction over input samples and $z$ is the sampling error, with $\mathbb E z=0$.
We assume finite second moments throughout.

\begin{proposition}[Sampling bound]
\label{prop:cap}
Assume that predictions reach the evaluator without clipping or any other modification.
At fixed $m$, a change in second or higher moments can affect the expected quadratic deficit only through sampling variation in $\hat\mu$.
The resulting gain is at most
\begin{equation}
\mathbb E Q(z)=\frac{\mathbb E\|P_\perp z_c\|^2}{2\|\Delta_c\|^2}
\ \le\ \frac{\mathbb E\|z_c\|^2}{2\|\Delta_c\|^2}.
\label{eq:cap}
\end{equation}
\end{proposition}

To see why, substitute $\eta=m-\mu_0-\Delta+z$ into \eqref{eq:H} and take expectations.
Since $\mathbb E z=0$, the cross term vanishes and eliminating all sampling error recovers exactly $\mathbb E Q(z)$.
The bound is one-sided, since the initial variance places no limit on how much the variance can increase.

We estimated the bound from the variation of predicted means over disjoint groups of $256$ control cells, allowing dependence within each group and assuming uncorrelated errors between groups.
Across $14$ checkpoints, the upper bound was $0.0064$ and the projected contribution was $0.0063$.
As a check, we varied the number of distinct cells each checkpoint predicted.
Extrapolating the observed correlation to infinitely many cells gave a gain of $0.0068$, close to this estimate.

In practice, a change in the loss can also shift $m$ through parameters shared by the loss terms.
Even if $m$ stays fixed before evaluation, clipping negative predictions at zero can move the mean.
Increasing each gene's standard deviation by $5\%$, for instance, leaves the mean unchanged until clipping, which then lowered the score by $0.0103$.

\begin{figure*}[t]
\centering
\includegraphics[width=\textwidth]{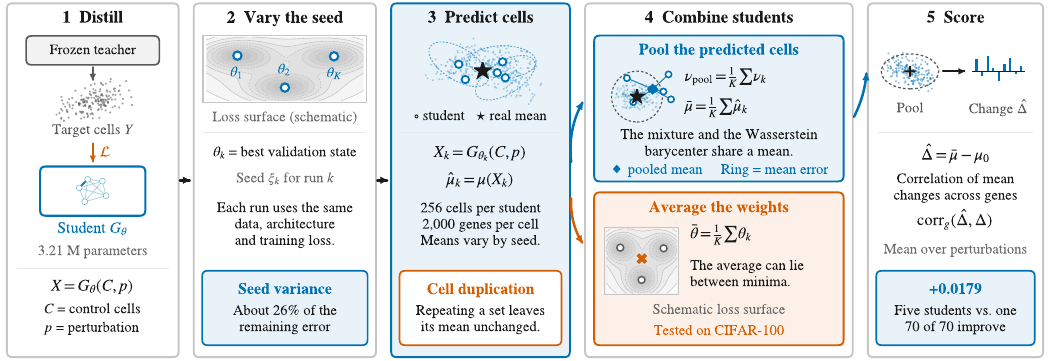}
\caption{Distill, Then Average. The diamond marks the pooled mean, and the ring shows the average distance of student means from the measured mean (star). The schematic surfaces illustrate how averaging weights can place a model between minima. Seed variance accounts for an estimated $26.4\%$ of the correlation deficit (perturbation bootstrap $[25.5,27.3]\%$).}
\label{fig:method}
\end{figure*}

\subsection{Seed variance and shared error}

To separate variation due to sampling from variation due to training, we now hold the input cells fixed and vary the seed.
Let $\eta_k$ be the error of student $k$ and $\bar\eta$ the average error of $K$ students.
Applying the ambiguity identity~\citep{krogh1995neural} after projection gives
\begin{equation}
\frac1K\sum_k Q(\eta_k)-Q(\bar\eta)
=\frac1K\sum_k Q(\eta_k-\bar\eta).
\label{eq:ambiguity}
\end{equation}
The left side measures how much averaging reduces the quadratic deficit relative to the average member.
The right side shows that we can measure this gain directly from the students' disagreement around their mean.

To predict how the gain changes with pool size, suppose the training runs form an exchangeable sequence.
Define the \emph{seed variance} $v=\mathbb E Q(\eta_1-\eta_2)/2$ using the disagreement between two distinct runs.
The remaining \emph{shared error} $c_\infty=\mathbb E Q(\eta_1)-v$ includes common bias, correlated errors and noise in the reference measurements.
Expanding the squared sum~\citep{ueda1996generalization} gives
\begin{equation}
\mathbb E Q(\bar\eta)=c_\infty+v/K .
\label{eq:kfit}
\end{equation}
A second student therefore halves the contribution of seed variance, while further students bring diminishing gains and leave the shared error unchanged.

We estimated $v$ from pairwise disagreement among $14$ students given identical inputs.
The quadratic estimate of $v$ amounts to $28.5\%$ of a single student's observed correlation deficit.
To express that estimate on the correlation scale, we used the average ratio of observed to quadratic gains in two disjoint pools of five of these students.
This gives about $26\%$ of the gap to perfect correlation (Figure~\ref{fig:method}).

To check this estimate, we examined how the observed deficit scales with pool size~\citep{lobacheva2020power}.
We formed disjoint pools at each size from $12$ students and fitted the curve in \eqref{eq:kfit} to their correlation deficits.
The curve fits closely ($R^2=0.999$) and gives the same share to rounding.
The supplement details the conversion and sensitivity to group membership.

\section{Distill, Then Average}
\label{sec:method}

Equation~\eqref{eq:kfit} suggests two complementary steps.
Pooling reduces seed variance directly, while calibrating a common offset targets the part of the shared error due to bias.

\subsection{Pooling predicted populations}

To average out variation between runs, we train $K$ students independently with the same teacher, data, loss and training procedure.
Given the same perturbation and control cells, each student predicts a population, and we concatenate these populations without pairing individual cells (Figure~\ref{fig:method}).
With equal set sizes, this averages the student means as in \eqref{eq:ambiguity}.

We could instead average the predicted distributions using the same transport geometry that motivates the training loss.
Represent each set by a distribution $\nu_k$ that assigns equal mass to its cells.
For weights $w_k$, a Wasserstein barycenter minimizes $\sum_k w_k W_2^2(\nu,\nu_k)$ over distributions $\nu$.
The next result shows that pooling achieves the same score without solving this minimization problem.

\begin{proposition}[Mean of a barycenter]
\label{prop:bary}
Let the $\nu_k$ have finite second moments and let $w_k\geq0$ sum to one.
If $\mu(\nu)$ denotes the mean of $\nu$, then any $W_2$ barycenter $\bar\nu$ satisfies
\begin{equation}
\mu(\bar\nu)=\sum_k w_k\mu(\nu_k)
=\mu\Big(\sum_k w_k\nu_k\Big).
\label{eq:bary}
\end{equation}
The barycenter and the pooled mixture therefore have identical scores under \eqref{eq:metric} in exact arithmetic.
\end{proposition}

This corollary of \citet{agueh2011} follows because translating a distribution with any other mean to the weighted mean would lower its total transport cost.
The spreads can still differ, since the variance of the pooled mixture includes variation between student means.

\begin{figure*}[t]
\centering
\includegraphics[width=\linewidth]{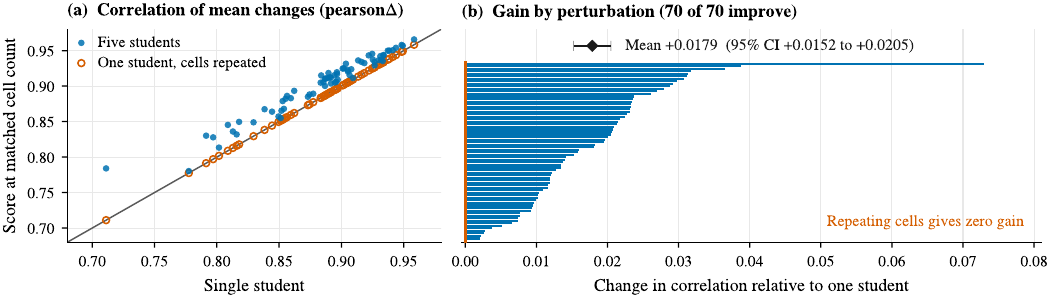}
\caption{Correlation of mean changes on a shared control block. (a) Pooling five students improves on the seed-$0$ member for all $70$ perturbations, while repeating its predictions leaves every score on the diagonal. (b) At $1280$ cells per perturbation in both groups, the mean paired gain is $+0.0179$ (95\% interval $[+0.0152,+0.0205]$ across perturbations).}
\label{fig:ensemble}
\end{figure*}

\subsection{Calibrating a common offset}

Neither average corrects a tendency shared by the students to overpredict some genes and underpredict others across perturbations.
Unlike a shift shared by all genes, this offset varies across genes and can therefore change correlation.

To estimate this bias for each student, we randomly reserve $35$ training perturbations as a calibration set $F$.
We withhold their measurements during training so that they receive only teacher supervision, just like the evaluation perturbations.
After training, we compare predictions on $F$ with the withheld measurements and subtract the average error $b_0$ to obtain a target mean for perturbation $p$,
\begin{equation}
b_0=\frac1{|F|}\sum_{q\in F}(\hat\Delta_q-\Delta_q),
\qquad
\hat\mu_p^{\,*}=[\hat\mu_p-b_0]_+ .
\label{eq:offset}
\end{equation}
We clip the target means at zero and rescale each gene in every predicted cell by the ratio of target to predicted mean.
Genes whose predicted mean is numerically zero are set to zero.
Subtracting one common vector would preserve disagreement in \eqref{eq:ambiguity}, but the estimate varies by run and clipping can alter the correction.
We therefore measure how much calibration adds to pooling.

\subsection{Reducing the cost}

Although pooling itself is simple, a pool of five independent students requires five training runs and five forward passes per input.
To halve training at a fixed even pool size, we take two snapshots from each run~\citep{huang2017snapshot}.
Our constant learning rate needs no change because each checkpoint stores both the best validation state and the current state.

Since snapshots leave the number of forward passes unchanged, we also consider training a new student with the pool as its teacher.
The pool then provides guidance only during training, much as a search agent can learn with external retrieval guidance and later operate independently~\citep{xiong2026adaptive}.
We test this idea on images.

\section{Experiments}

Given the cost of multiple students, we first test how much pooling gains and whether a different loss can match it.
We then test how calibration, barycenter rescaling and snapshots change this gain and whether averaging helps on images.

\subsection{What makes the comparisons fair?}

\paragraph{Training and pairing.}
To keep the training budget per run comparable~\citep{beyer2022patient,musgrave2020metric,narang2021transformer}, we use a common schedule and select each run's best validation checkpoint.
The supplement gives the schedule, stopping rules and tuning grids.

The comparison depends on whether we want to generalize across training runs or across perturbations~\citep{reimers2017reporting,bouthillier2021variance}.
We pair each loss variant with the baseline by seed, fixing initialization and the order of perturbation and source draws.
For a given set of trained models, pairing by perturbation instead tells us how consistently they improve across inputs.
We report both sets of intervals for replicated loss comparisons~\citep{demsar2006statistical,card2020power}.

\paragraph{Choice of controls.}
Pairing by seed also fixes the control block, a sample of $2000$ control cells drawn and permuted with the run seed.
This block supplies the model inputs and its second half supplies the reference mean in \eqref{eq:metric}.
Changing the block moved the score of a fixed checkpoint by as much as $0.036$, so we evaluate each pool and its members on a common block.

\paragraph{Number of predicted cells.}
Even on a common block, pooling gives the evaluator more cells with which to detect significant changes in gene expression.
The evaluator, \texttt{cell-eval} v0.6.8, counts repeated predictions as additional observations when testing for such changes.
Simply repeating one student's predictions five times raises recall of the genes with significant measured changes by $0.336$ (Table~\ref{tab:multi}).
We therefore compare the pool with a single student at matched cell count.

\begin{table}[t]
\centering
\begin{tabular}{@{}lrrr@{}}
\toprule
Metric & Single & Repeated & Gain \\
\midrule
$\mathrm{pearson}\Delta$ & 0.8847 & 0.8847 & $+0.0179$\\
Precision@100 & 0.1446 & 0.0456 & $+0.2224$\\
Overlap@100 & 0.1326 & 0.0377 & $+0.2087$\\
PR-AUC & 0.2328 & 0.3259 & $+0.0096$\\
\midrule
Gene recall & 0.3126 & 0.6487 & $-0.0652$\\
Gene count corr. & 0.0204 & $-0.1955$ & $-0.1456$\\
Discrimination ($\ell^1$) & 0.9908 & 0.9908 & $-0.0035$\\
Discrimination ($\ell^2$) & 0.9927 & 0.9927 & $-0.0012$\\
\bottomrule
\end{tabular}
\caption{Repeating the cells from one student changes several scores even though the mean stays fixed.
Gain compares the pool with the repeated predictions at $1280$ cells each. The lower group gives all four decreases, including Spearman correlation of significant gene counts.}
\label{tab:multi}
\end{table}

\begin{table*}[t]
\centering
\begin{tabular}{@{}lcrrr@{}}
\toprule
Change from WKD-F & Seeds & Mean gain & 95\% interval by seed & 95\% interval by perturbation\\
\midrule
Concordance, weight $0.3$ & 5 & $+0.0015$ & $[-0.0043,+0.0073]$ & $[+0.0003,+0.0027]$\\
Concordance, factor $C_b^{0.5}$ & 5 & $-0.0037$ & $[-0.0074,-0.0001]$ & $[-0.0064,-0.0011]$\\
Mean weight $\rho=4$ & 5 & $-0.0008$ & $[-0.0065,+0.0050]$ & $[-0.0024,+0.0009]$\\
Full target moments & 5 & $-0.0029$ & $[-0.0123,+0.0065]$ & $[-0.0053,-0.0005]$\\
MMD, tuned bandwidth & 5 & $-0.0005$ & $[-0.0076,+0.0066]$ & $[-0.0022,+0.0012]$\\
MMD, default bandwidth & 5 & $-0.0036$ & $[-0.0168,+0.0097]$ & $[-0.0055,-0.0016]$\\
Entropic transport, blur $9$ & 5 & $-0.0143$ & $[-0.0218,-0.0069]$ & $[-0.0165,-0.0122]$\\
Centered sliced Wasserstein & 5 & $-0.0317$ & $[-0.0731,+0.0096]$ & $[-0.0349,-0.0286]$\\
Shape residual & 5 & $-0.0194$ & $[-0.0265,-0.0123]$ & $[-0.0216,-0.0172]$\\
Magnitude penalty & 1 & $-0.2978$ & & \\
\midrule
Withhold calibration data & 5 & $-0.0060$ & $[-0.0102,-0.0017]$ & $[-0.0078,-0.0041]$\\
Withhold data and calibrate & 5 & $+0.0145$ & $[+0.0102,+0.0188]$ & $[+0.0121,+0.0169]$\\
\bottomrule
\end{tabular}
\caption{Gains in $\mathrm{pearson}\Delta$ over WKD-F for ten loss variants and two calibration comparisons. We pair by seed or by perturbation, averaging differences over seeds in the latter case. Only calibration has a positive lower limit across seeds. All paired $t$ intervals are two-sided and unadjusted.}
\label{tab:losses}
\end{table*}

\subsection{Does averaging improve prediction?}

With both controls in place, pooling five students improves correlation over the seed-$0$ member for all $70$ held-out perturbations (Figure~\ref{fig:ensemble}).
Repeating that member's $256$ predictions five times leaves its score unchanged at $0.8847$, while the pool scores $0.9025$.
Averaging the paired differences before rounding gives a gain of $+0.0179$.

Repetition controls for the number of cells, but a single student might also benefit from seeing more distinct inputs.
We therefore gave each student five disjoint samples of $200$ controls and compared its $1000$ predictions with the same number from five students.
In two disjoint groups, extra inputs helped individual students, yet each pool still gained about $0.022$ over its members.

While the interval in Figure~\ref{fig:ensemble} concerns one pool and one member, the advantage also recurs across independently trained pools.
We divided $12$ independent runs into three disjoint groups of four and scored each pool and its members on a shared block.
The pools gained $0.0246$ on average over their respective member means, and each beat its best member.
Across perturbations, larger gains accompanied greater disagreement (Spearman correlation $0.91$), as \eqref{eq:ambiguity} suggests.

Pooling fares worse than the repeated seed-$0$ predictions on four of the $26$ metrics (Table~\ref{tab:multi}).
Two decreases involve tests for significant expression changes, which depend on cell count.
The other two concern how well the predicted means distinguish perturbations using $\ell^1$ and $\ell^2$ distances.
Both become gains when we compare the pool with the average of its members.
The supplement reports all metrics and tests a wider student at a similar parameter budget.

\begin{table}[t]
\centering
\begin{tabular}{@{}lrr@{}}
\toprule
Comparison & Gain & 95\% interval\\
\midrule
\multicolumn{3}{@{}l}{Reference from control cells}\\
Calibrate pool & $+0.0094$ & $[+0.0077,+0.0111]$\\
Use snapshots & $+0.0007$ & $[-0.0005,+0.0019]$\\
\midrule
\multicolumn{3}{@{}l}{Separate centroids across perturbations}\\
Calibrate student & $+0.0027$ & $[-0.0029,+0.0083]$\\
Calibrate pool & $+0.0047$ & $[-0.0007,+0.0100]$\\
Pool students & $+0.032$ & $[+0.025,+0.040]$\\
\bottomrule
\end{tabular}
\caption{Gains in correlation paired by perturbation. We compare calibrated students and pools of five with uncalibrated baselines, and snapshots from five runs with ten independent runs. The last row compares the pool with its seed-$0$ member.}
\label{tab:checks}
\end{table}

\subsection{Does changing the loss help?}

To see whether a different loss could match the pooling gain in a single run, we tested ten changes to WKD-F (Table~\ref{tab:losses}).
Two variants change how we match moments by upweighting the mean or estimating moments from the full target population.
The next group adds concordance, which multiplies correlation by a factor $C_b$ penalizing differences in location and scale.
We tested both $C_b$ and its square root.
A single additional run combined concordance with an adaptively weighted penalty on the magnitude of the predicted change.

The last group compares distributions using MMD at two bandwidths, entropic transport or losses on centered or standardized predictions.
For entropic transport, we varied the smoothing parameter but trained only one mixing weight to completion, limiting the scope of the comparison.

No replicated variant improved the primary score significantly across seeds.
For each variant separately, the upper limit of the seed-paired interval is at most $0.010$, compared with the observed pooling gain of $0.018$.
These intervals leave room for small gains and do not establish equivalence~\citep{lakens2017equivalence}.
Concordance at weight $0.3$ gives a significant gain across perturbations for the runs we trained, but not after Bonferroni adjustment for eight prespecified comparisons.

For losses that change distribution shape, Proposition~\ref{prop:cap} helps explain why there is little to gain through the sampled mean alone.
At fixed expected mean, we estimate that eliminating sampling noise could recover about $0.006$ on the quadratic scale.
The bound is one-sided and therefore does not rule out larger declines such as the $0.0143$ drop with entropic transport.
A decline could reflect increased sampling noise or a shift in the expected mean through shared parameters or clipping.

Entropic transport fares much better when the score measures distribution shape.
On the evaluator's energy-distance correlation, students trained with this loss average $0.902$ against $0.709$ for the baseline pool.
Pooling the transport students raises their score to $0.910$.
On the primary metric, pooling beats the average member for all nine replicated variants (see the supplement for both metrics).

\subsection{What does each part contribute?}

\paragraph{Calibration.}
Since pooling helps across losses, we return to WKD-F to isolate the effect of correcting shared bias.
Withholding measurements alone lowers the score, but using them for calibration after training yields a net gain of $0.0145$ per student on average (Table~\ref{tab:losses}).
The correction also improves the five-student pool from $0.9025$ to $0.9120$.

A score relative to controls rewards removing a shift common to all perturbations~\citep{vinastorne2025systema}, even if their differences remain unchanged.
To isolate those differences, we subtract the average prediction across perturbations, the \emph{perturbed centroid}, and center the measurements on their own centroid.
With these references, calibration has no significant effect on either individual students or the pool, while pooling still gains $0.032$ (Table~\ref{tab:checks}).

\paragraph{Barycenter.}
While calibration deliberately shifts the pooled mean, matching the spread of a diagonal Gaussian barycenter should preserve it.
We rescale each gene around its pooled mean to match the average standard deviation of the five students.
Clipping at zero shifts the means slightly, changing correlation by $-3.2\times10^{-5}$ relative to the original pool.
The effect on gene selection is larger, with precision among the top $100$ genes falling from $0.293$ to $0.004$.

\paragraph{Snapshots.}
To test whether we can retain the pooling gain at lower training cost, we compare ten independent runs with two snapshots from each of five runs.
Both pools predict $2560$ cells per perturbation and their scores do not differ significantly (Table~\ref{tab:checks}).
Snapshots thus halve training at this pool size, although each member still requires a forward pass.

\begin{table}[t]
\centering
\begin{tabular}{@{}lrr@{}}
\toprule
CIFAR-100 model & Top-1 (\%) & ECE\\
\midrule
Original teacher & $79.42$ & $0.0845$\\
WKD-F student & $76.06\pm0.15$ & $0.0389$\\
Within-run weights & $75.96\pm0.17$ & \\
Across-run weights & $1.05$ & \\
Pooled probabilities & $78.48$ & $0.0197$\\
\midrule
KD from teacher & $73.43\pm0.20$ & \\
KD from pool & $74.63\pm0.22$ & \\
\bottomrule
\end{tabular}
\caption{Averaging predictions improves CIFAR-100 accuracy and reduces expected calibration error (ECE). The last two rows compare teachers under the same recipe for plain knowledge distillation (KD). We give means and standard deviations for six runs where available.}
\label{tab:cross}
\end{table}

\subsection{Does averaging help on images?}
\label{sec:cross}

CIFAR-100~\citep{krizhevsky2009cifar} lets us test whether averaging helps on a different task, and whether a pool can teach a student that needs only one forward pass.
We use the WKD-F trainer with a ResNet32$\times$4 teacher and a ResNet8$\times$4 student~\citep{wkd2024}.
Because this trainer evaluates on the test set, we use final checkpoints to avoid selecting on it.
The students average $76.06\%$ top-1 accuracy, below the published $76.77\%$.

Averaging class probabilities across six students improves accuracy by $2.42$ percentage points over the average student (Table~\ref{tab:cross}).
For weights, the result depends on which models we average.
Combining epochs $200$ and $240$ within a run barely changes accuracy, while averaging weights across independent initializations yields near-chance performance.
This failure is consistent with independently trained models occupying different basins, whereas model soups combine fine-tuned models that share a basin~\citep{wortsman2022soups}.

To return to a single forward pass, we distilled the pool's average logits into a fresh student.
Holding the plain distillation loss fixed, we improved accuracy for all six seeds by replacing the original teacher with the pool.
The average gain was $1.20$ percentage points, although the resulting student still trails both the pool and a single WKD-F student.
When the loss matched features as well as logits, changing teachers gave no detectable gain (see the supplement for both recipes and architecture comparisons).

\section{Conclusion and Limitations}

Our results suggest two checks before refining a distillation loss, namely which properties of a prediction the metric measures and how much of the remaining error varies across training runs.
In our setting the metric ignores differences in shape at a fixed mean, while students trained with the same loss disagree about the mean itself.
Averaging reduces this disagreement directly, and calibration corrects a bias that survives averaging.

We compared losses for one teacher, one student family, one cell line and one mean-based primary metric.
Although we detected no improvement among the variants tested on this metric, the results do not establish equivalence.
On a measure of distribution shape, students trained with entropic transport outperform the baseline pool.
The CIFAR-100 experiments test only averaging, which costs additional training runs and forward passes on both tasks.

The next step is to test whether preserving differences among the members during distillation helps a single student retain more of the pool's gain.

\label{end-of-body}
\section*{Acknowledgments}
This work was supported by the National Institutes of Health under Award Numbers R01HG012572, R01NS128523, and
R01DA063316.

\clearpage
\appendix
\setcounter{table}{0}\setcounter{figure}{0}\setcounter{equation}{0}
\renewcommand{\thetable}{S\arabic{table}}
\renewcommand{\thefigure}{S\arabic{figure}}
\renewcommand{\theequation}{S\arabic{equation}}
\section*{Appendix}
This appendix is the paper's supplementary material. It is included here so that the extended version is
self-contained; the conference version carries the main text alone.

The main text above asks when a better match between two cell populations improves prediction and when it helps more to average several students.
The proofs come first, followed by the settings and evidence for each comparison.
Equations (1) through (8) and Propositions 1 through 3 refer to the main text above. Propositions 4 through 6 give the results behind (5), (6) and (8).

\begin{description}
\guide{sec:proofs}{Proofs and conditions for equality}
\guide{sec:details}{Data, training, evaluation and cost}
\guide{sec:loss}{Loss formulas and tuning grids}
\guide{sec:pool}{Pooling gains, uncertainty and model size}
\guide{sec:results}{Loss comparisons by seed and perturbation}
\guide{sec:offset}{Estimating and testing a shared offset}
\guide{sec:bary}{Barycenters, spread and the mean score}
\guide{sec:pitfalls}{Controls for evaluation and teacher quality}
\guide{sec:images}{Averaging and distillation on CIFAR-100}
\guide{sec:related}{Further related work}
\end{description}

\section{Proofs}\label{sec:proofs}

Correlation measures how closely the predicted mean change follows the direction of the measured change.
Projecting errors onto the directions that affect this score lets us separate sampling noise, disagreement across students and a common offset.

Fix a perturbation, the control mean $\mu_0$ and the measured mean $\mu_p$.
Write $\Delta=\mu_p-\mu_0$, $\hat\Delta=\hat\mu_p-\mu_0$ and $\eta=\hat\Delta-\Delta$.
For $x\in\R^G$, $G\ge2$, let $\mathbf1$ be the vector of ones and $x_c=x-\mathbf1(\mathbf1^\top x)/G$.
We require $A=\norm{\Delta_c}^2>0$ and evaluate correlations only for nonzero centered predictions.
On centered vectors, $P_\perp$ projects orthogonally away from $\Delta_c$.
Write
\[
 Q(x)=\frac{\norm{P_\perp x_c}^2}{2A}.
\]
All random vectors have finite second moments.
Expectations condition on the reference and, for sampling results, on the checkpoint.
The six results also have Lean~4 formalizations for finite sets of predictions and vector errors using Mathlib and the standard axioms.

\subsection{Proposition 1. Local weighting}

Splitting an error into parallel and perpendicular components shows why only the latter enters the second-order term in (3).
Centering removes a shift by $b\mathbf1$, and a positive scale factor cancels in the cosine that defines Pearson correlation.

Put $\alpha=\ip{\eta_c}{\Delta_c}/A$ and $e=P_\perp\eta_c$.
Then $\hat\Delta_c=(1+\alpha)\Delta_c+e$ is an orthogonal sum.
For $1+\alpha>0$, Pythagoras gives
\[
 r^2=\frac{\norm e^2}{(1+\alpha)^2A},\qquad
 \operatorname{corr}_g(\hat\Delta,\Delta)=(1+r^2)^{-1/2}.
\]
For $f(x)=1-(1+x)^{-1/2}$ we have $f(0)=0$, $f'(0)=1/2$ and $-3/4\le f''(x)\le0$ on $x\ge0$.
Integrating these bounds twice gives
\begin{equation}
 x/2-3x^2/8\le f(x)\le x/2 . \label{eq:taylor}
\end{equation}
Let $\varepsilon=\norm{\eta_c}/\sqrt A$ tend to zero.
Since $|\alpha|\le\varepsilon$, the sign condition holds locally and $(1+\alpha)^{-2}=1+O(\varepsilon)$.
Thus $r^2=O(\varepsilon^2)$ and the deficit is $f(r^2)=Q(\eta)+O(\varepsilon^3)$.
In one check at the trained models' error level, $Q$ recovered $0.938$ times the exact deficit.
This ratio depends on the size and direction of the errors.

\paragraph{An error in one gene.}
The orthonormal pair $\mathbf1/\sqrt G,\Delta_c/\sqrt A$ gives the matrix for centering followed by projection,
\[
 H=I-\mathbf1\mathbf1^\top/G-\Delta_c\Delta_c^\top/A.
\]
Since $H^\top H=H$, the fraction of squared length retained for a coordinate vector $e_g$ is
\[
 \norm{He_g}^2=H_{gg}=1-1/G-\Delta_{c,g}^2/A.
\]
These weights sum to $G-2$, lie in $[0,1-1/G]$ and ranged from $0.758$ to $0.9995$ in our data.
For simultaneous errors, $2A Q(x)=x^\top Hx$ also contains $\sum_{g\ne h}H_{gh}x_gx_h$.
The diagonal alone therefore cannot prescribe a training loss.
Reweighting may improve estimation, especially when teacher and measured targets disagree.

\subsection{Proposition 2. Sampling bound}

At fixed expected prediction, expanding a square isolates the most a change of spread can recover through the sampled mean.
Assume the evaluator receives the prediction without clipping or any other modification.
For two ways of generating cells, write $\hat\mu_j=m+z_j$ with the same $m$ and $\E z_j=0$.
Put $b=m-\mu_0-\Delta$ and $V_j=\E Q(z_j)$.
By linearity, $\E Hz_j=0$, so
\[
 \E Q(b+z_j)=Q(b)+V_j .
\]
The expected gain from replacing the first prediction by the second is consequently
\[
 V_1-V_2\le V_1\le\frac{\E\norm{z_{1,c}}^2}{2A}.
\]
This proves (4) by nonnegativity and contraction of orthogonal projection.
A fixed realized mean also fixes the exact score by (1).
There is no corresponding bound on the increase in $V_2$.

The first inequality is tight exactly when $Hz_2=0$ almost surely, as when $z_2=0$.
For the second, the squared length removed from $z_{1,c}$ is $\ip{z_{1,c}}{\Delta_c}^2/A$.
Its expectation vanishes exactly when $\ip{z_{1,c}}{\Delta_c}=0$ almost surely, since the integrand is nonnegative.

\paragraph{What carries over to exact correlation.}
Suppose in addition that $z_1,z_2$ have finite fourth moments and, almost surely for both,
\[
 0<\ell\le t_j=1+\ip{b_c+z_{j,c}}{\Delta_c}/A\le u<\infty .
\]
Write $q_j=Q(b+z_j)$, $\beta=Q(b)$ and $R_2=\E q_2^2$.
The exact deficit $d_j=f(2q_j/t_j^2)$ satisfies, by \eqref{eq:taylor},
\[
 q_j/u^2-3q_j^2/(2\ell^4)\le d_j\le q_j/\ell^2.
\]
Use the upper bound for $d_1$ and the lower one for $d_2$.
Taking expectations, substituting $\E q_j=\beta+V_j$ and dropping $-V_2/u^2$ gives
\[
 \E(d_1-d_2)\le
 \frac{V_1}{\ell^2}+\beta(\ell^{-2}-u^{-2})+\frac{3R_2}{2\ell^4}.
\]
If $\norm{b_c+z_{j,c}}\le\varepsilon\sqrt A$ almost surely as $\varepsilon\to0$, take $\ell=1-\varepsilon$ and $u=1+\varepsilon$.
Then $q_j\le\varepsilon^2/2$, so $\beta,V_j=O(\varepsilon^2)$ and $R_2=O(\varepsilon^4)$.
The bound becomes $V_1+O(\varepsilon^3)$.

\subsection{Proposition 3. Mean of a barycenter}

Translating a candidate distribution shows that a barycenter with the wrong mean cannot minimize transport cost.
Let the probability measures $\nu_k$ have finite second moments and $w_k\ge0$ sum to one.
Write $\mu(\nu)=\int x\,d\nu(x)$, $\mu_*=\sum_k w_k\mu(\nu_k)$ and $F(\nu)=\sum_k w_kW_2^2(\nu,\nu_k)$.

For any candidate $\nu$ with finite second moment, let $\nu^t$ be its translate by $t$.
Mapping $(x,y)$ to $(x+t,y)$ bijects the couplings of $\nu,\nu_k$ with those of $\nu^t,\nu_k$.
Expanding $\norm{x+t-y}^2$ and integrating shows that the cost of every coupling changes by
$2\ip{t}{\mu(\nu)-\mu(\nu_k)}+\norm t^2$.
This constant passes through the infimum, giving
\[
 F(\nu^t)-F(\nu)=2\ip t{\mu(\nu)-\mu_*}+\norm t^2.
\]
At any minimizer $\bar\nu$, choosing $t=\mu_*-\mu(\bar\nu)$ gives $-\norm t^2$, which must be nonnegative.
Thus $\mu(\bar\nu)=\mu_*$.
Linearity of integration gives the same mean for $\sum_k w_k\nu_k$, proving (7) and equality under (1) in exact arithmetic.
This is a corollary of \citet{agueh2011}.
Section~\ref{sec:bary} considers spread and numerical implementation.

\subsection{Proposition 4. Disagreement and pool size}\label{sec:disagree}

Expanding around the mean error gives the gain from pooling, and counting pairs gives its dependence on pool size.
Let $u_k=H\eta_k$ and $\bar u=K^{-1}\sum_k u_k$ for $K\ge1$.
Since $\sum_k\ip{u_k}{\bar u}=K\norm{\bar u}^2$,
\begin{equation}
 \frac1K\sum_k\norm{u_k-\bar u}^2
 =\frac1K\sum_k\norm{u_k}^2-\norm{\bar u}^2 .
 \label{eq:amb}
\end{equation}
Dividing this ambiguity identity~\citep{krogh1995neural} by $2A$ proves (5) for any fixed collection.

For random members with $K\ge2$ assume $\E\norm{u_k}^2=a$ for every $k$ and $\E\ip{u_k}{u_l}=c$ for every distinct pair.
Exchangeability suffices, and Cauchy--Schwarz ensures that the cross terms are integrable.
The squared sum contains $K$ diagonal and $K(K-1)$ off-diagonal terms~\citep{ueda1996generalization}, so
\[
 \E\norm{\bar u}^2=\frac{Ka+K(K-1)c}{K^2}=c+\frac{a-c}{K}.
\]
For $K\ge2$, expanding $\E\norm{u_1-u_2}^2=2(a-c)$ gives $a-c\ge0$.
After normalization we have (6), also valid at $K=1$ for a single member of the same sequence, with
\[
 c_\infty=c/(2A),\qquad v=(a-c)/(2A)=\tfrac12\E Q(\eta_1-\eta_2).
\]
For an infinite exchangeable sequence with the same moments at every size, letting $K\to\infty$ gives $c\ge0$.
If $a>0$, the fraction of expected quadratic error removable in the limit is $(a-c)/a$.
The remainder can include common bias and correlated errors from training, controls or the reference.

\subsection{Proposition 5. Estimating a finite gain}\label{sec:finite}

The sample variance estimates the part of the error that averaging reduces, as follows by taking expectations in \eqref{eq:amb}.
For any $K\ge2$ square-integrable vectors $U_k$ with common moments $a,c$ as above and average $\bar U$, set
\[
 S^2=\frac1{K-1}\sum_k\norm{U_k-\bar U}^2.
\]
The expected numerator is $Ka-K[c+(a-c)/K]=(K-1)(a-c)$.
Hence $\E S^2=a-c$ and
\[
 \E\norm{U_1}^2-\E\norm{\bar U}^2=(1-1/K)\E S^2 .
\]
For seeds take $U_k=H\eta_k/\sqrt{2A}$, giving $\E S^2=v$.

For $B\ge2$ exchangeable block means $M_j=m+z_j$ from one checkpoint, set $K=B$ and $U_j=H(M_j-\mu_0-\Delta)/\sqrt{2A}$.
The gain is $(1-1/B)\E S^2$.
Here $m=\E M_j$ and $\E z_j=0$. The common displacement cancels in pairwise differences, so
\[
 \E S^2=\frac{\E\norm{Hz_1}^2-\E\ip{Hz_1}{Hz_2}}{2A}.
\]
Only when the cross moment vanishes does this equal the projected sampling variance.
Then averaging $B$ blocks leaves $1/B$ of that variance.

\subsection{Proposition 6. A common correction}\label{sec:common}

Expanding a translated error shows when calibration helps, while centering reveals what it leaves unchanged.
For fixed centered bias $b$ and correction $h$, and $\E z=0$, define $C(h)=\E[Q(b+z)-Q(b+z-h)]$.
The cross term with $z$ vanishes, giving
\[
 C(h)=\frac{2\ip{Hb}{Hh}-\norm{Hh}^2}{2A}.
\]
Since $A>0$, the correction helps or breaks even exactly when $2\ip{Hb}{Hh}\ge\norm{Hh}^2$.
For an estimate $\hat b=b+\xi$ with finite second moment, $\E\xi=0$ and $\E\ip{Hz}{H\xi}=0$, the corrected error is $z-\xi$.
Subtracting its expected quadratic deficit leaves $(\norm{Hb}^2-\E\norm{H\xi}^2)/(2A)$.
The projected estimation variance must therefore be at most the squared projected bias for a nonnegative gain.

For any $K\ge1$ vectors $u_k$, averaging after subtracting one $h$ gives $\bar u-h$, so every centered vector remains $u_k-\bar u$.
Subtracting \eqref{eq:amb} before and after translation gives
\[
 \frac1K\sum_k(\norm{u_k}^2-\norm{u_k-h}^2)
 =\norm{\bar u}^2-\norm{\bar u-h}^2.
\]
Using $H\eta_k/\sqrt{2A}$ and $Hh/\sqrt{2A}$ yields equal gains in $Q$ for the average member and the pool.
Alternatively take the vectors to be the predicted means of any nonempty collection of perturbations.
Subtracting their own centroid then cancels a common correction exactly, even for the original correlation.
Section~\ref{sec:offset} tests the effect of estimating a different offset in each run and clipping corrected means.

\section{Experimental Details}\label{sec:details}

The C32 experiment tests how well a small model can reproduce responses to drugs for which it has seen teacher predictions.
It can also learn from measured cells for training drugs, so a student can outscore its teacher.

\subsection{Populations and split}

Each perturbation specifies a drug exposure, and each control cell comes from a sample treated only with the vehicle, DMSO.
We use the released STATE teacher~\citep{state2025}, trained with cell line C32 held out, and the corresponding Tahoe-100M split~\citep{tahoe100m2025}.
The split assigns $348$ perturbations to training, $56$ to validation and $735$ to testing.
Of the training perturbations, $347$ have measured cells.
The evaluation set contains all $70$ test perturbations with at least $100$ measured cells on the evaluation plate (plate $10$), one per drug.

The student sees the teacher's predictions for these $70$ perturbations as well as for the $347$ training perturbations.
This makes supervision transductive.
Only training perturbations supply measured targets for fitting, checkpoint selection and calibration.
Section~\ref{sec:loss} describes the separate use of evaluation distributions to set a transport scale.
For each measured training target we take the first $300$ available cells, or all if fewer, from the plate with the most cells for that perturbation.
We pair them with controls from the same plate.
All teacher targets use controls from the evaluation plate.
Evaluation uses up to $500$ measured cells per perturbation.

\paragraph{Models.}
Regenerating targets from the released $108.7$ million parameter teacher and public measurements takes about one GPU minute.
The regenerated targets matched the original distributional summaries and reproduced one checkpoint score within $3\times10^{-10}$.
Both models use the $2000$ highly variable genes in the released data, on the $\log(1+x)$ scale.

The student is a smaller STATE set transformer with bidirectional attention across cells.
It processes an unpadded set of controls together with the same one-hot perturbation vector for every cell.
The small configuration has four layers, three attention heads, hidden width $192$ and intermediate width $768$.
The model has no batch token and uses no dropout in the main comparisons.
It predicts a residual relative to each control and applies a rectified linear unit to the output.
We count $3.21$ million trainable parameters, excluding a frozen token embedding table with $6.14$ million entries that the forward pass never reads.

\subsection{One step of training}

First choose a perturbation uniformly from the $417$ available, then a source uniformly among its available sources.
If perturbation $p$ has $s_p$ sources and a source has $n$ sets for $p$, each such set has probability $1/(417s_p n)$.
With one set per available source, the baseline probabilities are
\[
 \begin{aligned}
 \Pr(\text{measured})&=\frac{347}{2\cdot417}\approx0.4161,\\
 \Pr(\text{teacher})&=\frac{70}{417}+\frac{347}{2\cdot417}\approx0.5839.
 \end{aligned}
\]
Calibration changes this split by withholding measurements (Section~\ref{sec:offset}).

Let $Y_{\rm all}$ be the selected target after reserving validation cells.
Draw $b=\min(256,|Y_{\rm all}|)$ rows with replacement to form $Y$ and independently draw $b$ controls with replacement to form $C$.
Predict $X=G_\theta(C,p)$ in one pass.
Only $X$ receives gradients.
In Section~\ref{sec:loss}, $\hat\delta=\mu(X)-\mu(C)$ and $\delta^t=\mu(Y)-\mu(C)$ denote the student and target changes on this batch.

The base loss uses the selected source at every step.
The kernel, transport and sliced losses also use either source.
Concordance and the penalties on magnitude and correlation use only teacher targets, so they contribute on about $58.4\%$ of baseline draws.
On measured draws these variants use the base loss alone.

\subsection{Selection and stopping}

For each training perturbation we reserve $15\%$ of the cells in each available target set for validation.
We round to the nearest cell and use a separate permutation initialized with the run seed for each set.
Every eligible set must support the split.
The teacher sets for evaluation perturbations stay intact and do not enter selection.
At initialization and every $1000$ steps we average the correlation of changes equally over validation sets.
Each plate supplies one fixed sample of up to $256$ controls drawn with replacement for this comparison.
We retain the checkpoint with the highest raw validation score.

We train with Adam at a constant learning rate of $10^{-3}$ without gradient clipping.
Training lasts at least $120{,}000$ steps, with a limit of $800{,}000$ and patience of $200$ evaluations.
For stopping only, the smoothed score gives weight $0.3$ to its previous value and the remaining weight to the current score.
An improvement of more than $10^{-4}$ over the previous qualifying best resets patience.
Across the $56$ runs summarized for the main comparison, the median peak was at $188{,}000$ steps and the median time after the peak was another $200{,}000$ steps.
Section~\ref{sec:results} describes the resumed run.

\subsection{Evaluation and uncertainty}

A \emph{control block} is a sample of $2000$ DMSO cells from the evaluation plate, drawn without replacement and permuted using the run seed.
The first half supplies training inputs for this plate.
At evaluation the student normally takes the first $256$ cells of the second half, and the entire second half supplies $\mu_0$.
The released evaluator, \texttt{cell-eval} v0.6.8, correlates the predicted and measured mean changes across genes and averages equally over perturbations, as in (1).
Computing the score directly from stored means agrees within $4\times10^{-7}$ per perturbation except when we rescale cells after recording those means (Section~\ref{sec:bary}).

\paragraph{Pairing.}
For loss comparisons, each seed fixes initialization, the order of perturbation and source draws, and the evaluation block.
Random projections use extra draws, so the sampled cell indices can still differ.
For pools, all members predict from the same controls.
We distinguish comparisons of training procedures across seeds, of fixed predictions across drugs, and of independent groups of students.
For variants with multiple seeds, the drug comparison averages paired differences over seeds within each drug.

Unless marked otherwise, intervals are two-sided $95\%$ paired $t$ intervals.
For $n$ paired differences with sample standard deviation $s$, the half-width is $t_{0.975,n-1}s/\sqrt n$.
With three pairs the critical value is $4.30$, so even a ratio of $3.8$ falls short.
Detectable effects can be estimated in advance for paired benchmarks~\citep{zhuang2026mde}.
Establishing equivalence would require a margin chosen in advance and adequate power for two one-sided tests~\citep{lakens2017equivalence}.
We treat intervals containing zero as inconclusive about the sign.

\paragraph{Reference scores and sampling noise.}
The teacher scores $0.8472$ relative to the mean of all controls on the plate, and $0.8426$ relative to the seed-$0$ block.
With each run scored on its own block, the student averages $0.8882$ for seeds $0$ through $4$ (SD $0.0057$, SE $0.0025$) and $0.8889$ for seeds $5$ through $9$.
Table~\ref{tab:context} gives a separate comparison at a shorter training budget.

\begin{table}[t]
\centering
\begin{tabular}{@{}lr@{}}
\toprule
Supervision or predictor & $\pd$\\
\midrule
Mean prediction & $-0.009$\\
Measurements only & $0.448$\\
Teacher targets only & $0.607$\\
Teacher and measurements & $0.724$\\
Teacher and measurements with WKD-F & $0.886$\\
\bottomrule
\end{tabular}
\caption{Reference scores from a collaborating site using a $500{,}000$-step budget. The teacher-only row scores a student trained on teacher targets.}
\label{tab:context}
\end{table}

To estimate the noise ceiling, we randomly split each measured population in half $200$ times.
For each drug we average the correlations between the two measured changes to obtain $r$.
We apply the Spearman--Brown correction $2r/(1+r)$, restrict it to $[0,1]$ and average the square roots over drugs.
Sharing one control mean between halves can inflate the estimate.
The estimated score for an oracle predicting the infinite-sample mean change is $0.9451$ with seed-$0$ controls and about $0.947$ with the full plate.
This estimate accounts for sampling noise alone.
A prediction reproducing the measured sample mean exactly would score one.

\subsection{Hardware and cost}

We trained on one node with eight B200 GPUs, using two or three processes per GPU.
Each process used about $9.8$\,GB and had its own CUDA context and random seed.
Throughput was about $65$ steps per second for WKD-F and $30$ for entropic transport, where dispatch time dominated for sets of roughly $300$ cells.
An operator held back by data movement rather than arithmetic is a familiar situation: the two sparse kernels GNNs are built from are both limited by data load whichever computing paradigm they use, and one unified two-stage data-load design accelerates both~\citep{gong2024gnnone}.
The median training time per member was $2.1$ hours at this occupancy, about one GPU-hour.

\begin{table}[t]
\centering
\begin{tabular}{@{}lrr@{}}
\toprule
Model & Passes & Time (ms)\\
\midrule
C32 student & 1 & 151\\
C32 pool & 5 & 754\\
CIFAR-100 student & 1 & 76\\
CIFAR-100 pool & 6 & 458\\
CIFAR-100 teacher & 1 & 317\\
\bottomrule
\end{tabular}
\caption{Inference on one H100 NVL. Times cover all $70$ perturbations with $256$ cells per member per perturbation, or all $10{,}000$ test images for the ResNet pair.}
\label{tab:time}
\end{table}

Training $K$ independent members costs $K$ runs.
Taking two snapshots per run halves that cost for even $K$, while inference still takes $K$ forward passes (Table~\ref{tab:time}).
The cost of distilling a pool includes training a new student, which then needs only one pass.

\section{Changes to the Loss}\label{sec:loss}

The ten variants in main Table~2 change how the student estimates moments, matches the pattern of gene responses or compares whole distributions.
All start from the same moment loss, so their weights depend on its normalization.

\subsection{Moment matching and the Gaussian formula}

For each gene $g$ and set $X$ of $n>1$ cells write
\[
 \mu_g(X)=\frac1n\sum_i X_{ig},\qquad
 s_g^2(X)=\frac{\sum_i(X_{ig}-\mu_g(X))^2}{n-1}.
\]
Define $\sigma_g(X)=\sqrt{s_g^2(X)+10^{-5}}$.
With $\Delta\mu=\mu(X)-\mu(Y)$ and $\Delta\sigma=\sigma(X)-\sigma(Y)$, the base loss in (2) is
\[
 L_\rho=\rho\sum_g(\Delta\mu_g)^2+\sum_g(\Delta\sigma_g)^2 .
\]
Both terms sum over genes, and each step uses one perturbation.
The overall multiplier is one.
Using divisor $n$ instead of $n-1$ changed the second term by about $0.4\%$ on a test batch.

For Gaussian laws $N_i=\mathcal N(\mu_i,\Sigma_i)$ the full squared transport distance is
\[
 \begin{aligned}
 W_2^2(N_1,N_2)&=\norm{\mu_1-\mu_2}^2+\operatorname{tr}(\Sigma_1+\Sigma_2-2D),\\
 D&=(\Sigma_2^{1/2}\Sigma_1\Sigma_2^{1/2})^{1/2}.
 \end{aligned}
\]
With diagonal covariances $D_{gg}=\sigma_{1g}\sigma_{2g}$, so the Bures term is $\sum_g(\sigma_{1g}-\sigma_{2g})^2$.
Without the variance stabilizer, this reduction agreed with a full eigendecomposition to $1.8\times10^{-15}$.
The same algebra applies to the regularized variances.

For $\rho>0$, $\sqrt{L_\rho}$ is Euclidean distance between the vectors $(\sqrt\rho\,\mu,\sigma)$ of the fitted Gaussians.
The square violates the triangle inequality for equal spreads and means $0,1,2$ on a line.
As a function of the two Gaussians, $L_\rho$ equals $W_2^2$ only at $\rho=1$.
On trained predictions the mean term accounts for $10.2\%$ of the loss at this weight and $18.6\%$ at the baseline $\rho=2$.

\paragraph{Adapting WKD-F.}
The feature loss of \citet{wkd2024} fits a Gaussian over spatial positions and favors diagonal covariance in its ablation.
We use its single-region form, treating $n$ cells as $n$ positions in one example with $G$ features.
This reshape gives identical values for matched sizes and permits different set sizes because we compare summary statistics.
The common gene space needs neither a learned projection nor spatial subdivisions, and there are no class labels for cross-entropy.
Our baseline uses the default ratio of two from the ImageNet setting. We also test the CIFAR-100 ratio of four to give the mean more weight.

\begin{table*}[t]
\centering
\begin{tabular}{@{}llll@{}}
\toprule
Quantity & Default & Values tested & Scored seeds per setting\\
\midrule
Mean weight $\rho$ & $2$ & $2,4$ & $10$ baseline, $5$ at $4$\\
Variance stabilizer & $10^{-5}$ & Fixed & All runs\\
Full target moments & Off & Off, on & $5$ on\\
Concordance $\gamma_c$ & $0$ & $0.03,0.1,0.3,1,3,10,30$ & $3,3,5,1,3,1,1$\\
Exponent $\lambda$ at $\gamma_c=0.3$ & $1$ & $0.25,0.5,0.75,1$ & $1,5,1,5$\\
Cosine start $f$ & Off & $0.3,0.6$ & $3$ each, before decay\\
Magnitude $\gamma_n=\gamma_c$ & $0$ & $0.3,3$ & $1$ per setting\\
Adaptive share & Off & $0.1,0.3,1$ & $1,3,1$\\
MMD weight at $\beta=1$ & $0$ & $0.1,0.3,1$ & $3,3,5$\\
MMD factor $\beta$ at weight $1$ & $1$ & $0.33,1,3$ and probes $10,30$ & $3,5,5$ and $3,3$\\
Transport weight & $0$ & $0.1,0.3,1$ & Only $1$ completed\\
Transport blur & $0.05$ & $3,9,27$ & $3,5,3$\\
Sliced weights & $0$ & $1329$ centered, $268$ standardized & $5$ each\\
Correlation alone as auxiliary & $0$ & No full run & None\\
\midrule
Calibration fraction & $0$ & $0.10$ & $5$\\
Directional shrinkage $\alpha$ & $0$ & $0,0.05,0.1,0.2,0.3,0.5$ & Evaluation only\\
Weight averaging fraction $\phi$ & $0$ & $0.5$ & Short study only\\
Independent students $K$ & $1$ & $1,2,3,5,8,10,14$ & Nested groups\\
Snapshots & Off & Off, on & $5,10$ runs\\
Barycenter rescaling & Off & Off, on & $5$ runs\\
\bottomrule
\end{tabular}
\caption{Settings and replication. Counts follow the order of the values in each row. The last group changes training data, checkpoint use or predictions. The disjoint groups used for fitting are described in Section~\ref{sec:pool}.}
\label{tab:grid}
\end{table*}

\paragraph{Full target moments.}
The second change replaces $Y$ by $Y_{\rm all}$ in $L_\rho$ to remove randomness from resampling.
Condition on the target set and the student batch.
Since $\E[\mu(Y)\mid Y_{\rm all}]=\mu(Y_{\rm all})$, this substitution gives the conditional expectation of the gradient of the mean term.
This is Rao--Blackwellization of the mean gradient, since the expected squared error differs by a constant independent of the student.
For the standard deviation it is a plug-in estimate.
The expectation of the resampled variance uses divisor $|Y_{\rm all}|$ on the original set and the square root is concave.
The difference is $O(1/b)$ for bounded fourth moments and fixed positive stabilizer.
Indeed, the resampled variance has variance $O(1/b)$, so a Taylor expansion with bounded second derivative gives this order for the effect of concavity.
Changing divisors contributes at most the same order because $|Y_{\rm all}|\ge b$.

We measured how much noise resampling adds to the mean term on the $70$ evaluation targets.
With $v_{t,g}$ the sample variance of gene $g$ over the cells of target $t$, the estimated squared error from resampling means, $\sum_g v_{t,g}/256$, averaged $0.5917$.
The squared distance between the seed-$0$ student and the full target means averaged $0.6100$.
Thus resampling accounted for an estimated $49.2\%$ of the mean term on these targets.
Using all target cells removes this source of noise from the mean gradient.
The substitution applies only to ordinary WKD-F, leaving Huber, standardized, transport and kernel comparisons on resampled cells.

\subsection{Concordance and magnitude}

Pearson correlation gives no incentive to increase the length of a correctly directed change.
Lin's concordance~\citep{lin1989} also penalizes differences in location and scale.
X-Cell-Ultra uses concordance in perturbation prediction and reports monitoring gradient magnitudes and addressing systematic underestimation of response size~\citep{xcell2026}.

For the teacher steps defined in Section~\ref{sec:details}, set $a=\hat\delta$, $d=\delta^t$.
Bars denote averages over genes, with divisor $G$ throughout.
Define $v_a=\overline{a_c^2}$, $v_d=\overline{d_c^2}$, $q=\overline{a_cd_c}$ and $m=(\bar a-\bar d)^2$.
The last term squares the difference between two scalar means.
A mean of squared gene differences would also penalize scatter.
For $\epsilon=10^{-8}$ the ordinary concordance loss is
\[
 L_1^{\rm con}=1-\frac{2q}{v_a+v_d+m+\epsilon}.
\]
We add $\gamma_c L_\lambda^{\rm con}$ to the base.
For $\lambda\ne1$ our extension changes only the exponent of Lin's accuracy factor,
\[
 \begin{aligned}
 s_a&=\sqrt{v_a+\epsilon},\qquad s_d=\sqrt{v_d+\epsilon},\\
 r&=\frac{q}{s_as_d+\epsilon},\qquad C_b=\frac{2s_as_d}{v_a+v_d+m+\epsilon},\\
 L_\lambda^{\rm con}&=1-r\max(C_b,\epsilon)^\lambda .
 \end{aligned}
\]
The correlation factor $r$ retains its sign.
For positively correlated responses and $0<C_b<1$, a fractional exponent reduces the penalty for departure from the identity line.
At zero exponent the term would still match correlation, whereas zero weight recovers WKD-F.

Without stabilizers, $r C_b=2q/(v_a+v_d+m)$. The two expressions place $\epsilon$ differently.
At unit exponent they agreed within $8.1\times10^{-9}$ in a double-precision check, but their behavior near a constant prediction differs.
The direct formula retains $v_d$ in its denominator, and its gradient norm stayed near $0.14$ over six orders of magnitude of student scale.
The factorized version divides by $s_a$ and had gradient norms of $9.8$ at scale $10^{-4}$ and $14$ at zero.
We used neither a small-norm cutoff nor gradient clipping for these variants.

\paragraph{Magnitude penalty.}
To match total response size directly, we also used the X-Cell penalty on uncentered changes,
\[
 L_n=\left(1-\frac{\norm a}{\norm d+\epsilon}\right)^2 .
\]
The single run in main Table~2 combined this penalty with ordinary concordance at $\gamma_n=\gamma_c=0.3$.
It used adaptive weights for both, so it tests their combination.

\paragraph{Adaptive weights.}
The base loss falls by roughly two orders of magnitude during training.
A fixed coefficient giving equal contributions initially can become about $10^3$ times too large near convergence.
For either auxiliary term $L$, let $\sg$ denote stopping the gradient and replace $\gamma L$ by
\[
 \gamma L\frac{\sg(L_\rho)}{\sg(|L|)+10^{-12}} .
\]
The numerator is the base loss before either auxiliary term is added.
Away from zero the weighted term therefore has magnitude close to $\gamma L_\rho$, and we differentiate only through the leading $L$.
A related rule for two losses $L_a$ and $L_b$ multiplies $L_a$ by $\sg[(L_a+L_b)/L_a]$.
For concordance alone at $0.3$, adaptive weighting scored $0.0026$ below the fixed coefficient over three seeds.
No interval is available for that comparison.

\paragraph{Correlation without concordance.}
A related diagnostic adapts the correlation loss of DIST~\citep{dist2022}.
DIST compares both inter-class and intra-class relations in logits.
We take only the relation across coordinates and apply it to gene changes on teacher steps,
\[
 L_{\rm corr}=1-\frac{\ip{a_c}{d_c}}{\norm{a_c}\norm{d_c}+\epsilon}.
\]
This term lies in $[0,2]$.
We add a safeguard to DIST. If either norm is below $10^{-9}$ we return the constant one with zero gradient.
Without this safeguard the gradient norm rose from $2.3\times10^{-2}$ at unit scale to $5.4\times10^6$ at zero.
A separate short study reported $-0.040$ for correlation alone and $+0.0075$ when added to WKD-F.
The coefficient is unavailable and there was no full run under our protocol, so these figures do not enter the ten comparisons.

\subsection{Kernels and transport}

\paragraph{Maximum mean discrepancy.}
A Gaussian kernel can distinguish distributions with the same diagonal moments.
We adapt the two-sample estimator of \citet{gretton2012} by replacing its single kernel with a mixture of five Gaussian kernels.
For the $2b$ rows $z_i$ of the concatenated sets, put
\[
 \begin{aligned}
 D&=\operatorname{median}_{i\ne j}\norm{z_i-z_j}^2,\\
 h&=\sqrt{\tfrac12\max(D,10^{-12})},\\
 h_j&=c_j\beta h,\qquad c_j\in\{0.25,0.5,1,2,4\},\\
 k(x,y)&=\tfrac15\sum_{j=1}^5\exp[-\norm{x-y}^2/(2h_j^2)].
 \end{aligned}
\]
We recompute the median over all ordered off-diagonal pairs at each step and hold it fixed during differentiation.
The default factor $\beta=1$ centers the five scales at the median heuristic.
The tuned factor $\beta=3$ shifts them all together.

Writing $x_i,y_i$ for the sampled rows, the quantity added with weight $\gamma_M$ is
\[
 \begin{aligned}
 {\rm MMD}_u^2
 &=\frac{\sum_{i\ne j}[k(x_i,x_j)+k(y_i,y_j)]}{b(b-1)}\\
 &\quad-\frac{2}{b^2}\sum_{i,j} k(x_i,y_j).
 \end{aligned}
\]
The within-set sums omit self-pairs and the cross term includes every pair.
For unequal sizes each within-set denominator uses its own size and the cross denominator uses their product.
For independent samples and a fixed kernel, this estimator has expectation zero under equal laws.
A positive mixture of characteristic Gaussian kernels remains characteristic, but the finite-sample estimate can be negative and the bandwidth here depends on the batch.

\paragraph{Entropic optimal transport.}
Instead of fitting Gaussians, we can transport probability mass between the observed cells.
Let $\alpha,\beta$ now be the empirical laws assigning mass $1/b$ to each row of $X,Y$.
For blur $h$ and couplings $\pi\in\Pi(\alpha,\beta)$ define~\citep{cuturi2013}
\[
 \begin{aligned}
 T_h(\alpha,\beta)=\min_{\pi\in\Pi(\alpha,\beta)}
 \Big\{&\tfrac12\int\norm{x-y}^2\,d\pi\\
 &+h^2\mathrm{KL}(\pi\Vert\alpha\otimes\beta)\Big\}.
 \end{aligned}
\]
We add $\gamma_S$ times the debiased Sinkhorn divergence~\citep{feydy2019},
\[
 T_h(\alpha,\beta)-\tfrac12 T_h(\alpha,\alpha)-\tfrac12 T_h(\beta,\beta).
\]
For this cost the small-blur limit is $W_2^2/2$.
At large blur the couplings tend to product measures, giving half the squared distance between means, a linear-kernel discrepancy.

We use the tensorized PyTorch implementation of GeomLoss with debiasing, overriding automatic backend selection.
A scaling ratio of $0.9$ in place of $0.5$ gives more steps as regularization decreases.
Blur $9$ approximates the median bandwidth of $8.88$ (median squared distance $157.7$).
To set this scale we fitted gene weights on training teacher cells, then compared weighted teacher and measured sets across the $70$ evaluation drugs.
This choice therefore used information about evaluation distributions.
A one-seed validation study at $60{,}000$ steps also favored this blur.
Training uses unweighted genes.
Only weight one completed training, leaving six runs at the two smaller weights unscored.

\subsection{Centered and standardized projections}

To compare distributions after removing location, draw $J=50$ independent Gaussian directions at each step and normalize each to unit length, flooring the norm at $10^{-12}$.
For direction $\theta_j$, project the cells of each set after subtracting its own gene means.
Call the resulting centered samples $a_j,d_j$, each of length $b$.
If $a_{j,(i)}$ denotes the $i$th smallest projection, centered sliced Wasserstein adds $1329$ times
\[
 L_{\rm slice}=\frac1{Jb}\sum_{j=1}^J\sum_{i=1}^b
       (a_{j,(i)}-d_{j,(i)})^2 .
\]
Sorting pairs equal empirical quantiles.
The projected variance depends on covariances between genes, so this comparison still measures spread.

The shape residual uses the same formula with weight $268$ and standardizes each projection separately before sorting.
For a projection $a$ this replaces $a$ by
\[
 \frac{a-\bar a}{\sqrt{\overline{(a-\bar a)^2}}+10^{-8}},
\]
where the average is over cells with divisor $b$.
The motivation comes from the one-dimensional quantile formula.
For positive standard deviations $s_a,s_d$ and exactly standardized laws $a',d'$, expanding the squared quantile difference gives
\[
 \begin{aligned}
 W_2^2(a,d)&=(\bar a-\bar d)^2+(s_a-s_d)^2\\
 &\quad+s_as_d W_2^2(a',d').
 \end{aligned}
\]
Indeed the standardized quantiles have zero integral and unit squared norm.
We omit the factor $s_as_d$ to limit sensitivity to scale.
For each sliced loss we fixed its coefficient in advance at $0.0219$ times the ratio of the base to the sliced gradient norm.
This reproduces the relative gradient magnitude of the reference shape loss on the same batches.

\subsection{Tuning and timing}

Table~\ref{tab:grid} gives the grids behind main Table~2.
Both MMD settings use weight one and both concordance settings use $\gamma_c=0.3$.
The transport comparison uses the median-based blur.
One-seed settings only locate the range of interest.
For example, the baseline's best validation score ranged from $0.6699$ to $0.6881$ across seeds, wider than the differences in the concordance grid.
For the added losses, zero weight reproduced the baseline parameters exactly in a $30$-step CPU check at seed $0$, including the Huber and sliced variants.

\paragraph{Cosine decay.}
A constant loss weight can produce a very different gradient contribution over time.
In three diagnostic runs the shape-to-base gradient norm ratio changed from $0.56$ to $88.6$, $1.54$ to $105$ and $0.76$ to $78.8$ within $1000$ steps.
In the cosine schedule of \citet{wkd2024}, the added feature loss decays while cross-entropy stays fixed. We count steps in place of epochs and hold WKD-F fixed.
The rule can apply to concordance or shape.
For a positive training limit $T$ and $0<f<1$, retain $\gamma$ through step $fT$ and then use
\[
 \gamma(t)=\frac{\gamma}{2}\left(1+\cos\frac{\pi(t-fT)}{T-fT}\right).
\]
Otherwise the weight stays constant.
The source keeps the weight constant through epoch $150$ of $240$, corresponding to $f=0.625$.

At $\gamma_c=0.3$ the two starts were $240{,}000$ and $480{,}000$ steps.
Seeds $0,1,2$ selected steps $231{,}000$, $192{,}000$ and $165{,}000$, respectively.
Both schedules therefore produced identical selected models, with validation scores $0.6860$, $0.6774$ and $0.6815$ and identical test scores for every perturbation.
This comparison gives no evidence about decay after it starts.
Earlier starts such as $f=0.05$ or $0.15$ would place decay before selection in these runs.
Table~\ref{tab:source} identifies the implementations of the ten variants.

\begin{table}[t]
\centering
\begin{tabular}{@{}ll@{}}
\toprule
Calculation & Source file\\
\midrule
WKD-F and $\rho$ & \texttt{wkd\_baseline.py}\\
Full targets, weights & \texttt{m7\_fewshot\_distill.py}\\
Concordance & \texttt{energy.py}\\
Magnitude and MMD & \texttt{energy.py}\\
Transport and slices & \texttt{energy.py}\\
\bottomrule
\end{tabular}
\caption{Losses in the released code. The training routine is in \texttt{experiments} and the other files are in \texttt{set\_distill}.}
\label{tab:source}
\end{table}

\section{Further Results on Averaging}\label{sec:pool}

Pooling improves on a student given the same number of predictions, even when that student receives more distinct control cells.
We first isolate the gain from averaging students, then ask how well their disagreement predicts it.

\begin{figure*}[t]
\centering
\includegraphics[width=\textwidth]{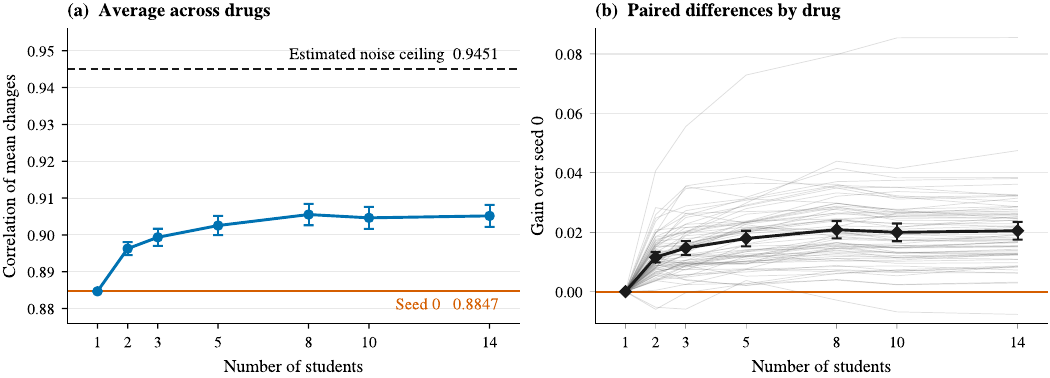}
\caption{Adding students in seed order on one control block. (a) Mean correlation approaches a plateau. The last three scores are within $0.0009$ of one another. The dashed line marks the estimated noise ceiling. Error bars show the intervals in (b) added to the seed-$0$ score. (b) Each thin line follows one drug. Points and $95\%$ paired $t$ intervals summarize gains over seed $0$ across $70$ drugs. These nested groups illustrate the effect of adding members to one starting model. We fit (6) using disjoint groups at each size.}
\label{fig:nested}
\end{figure*}

\subsection{Matched counts and independent groups}

A pool combines $K$ independently trained students with equal weights~\citep{lakshminarayanan2017}. We use the best validation state of each run unless we specify snapshots.
For each perturbation, concatenate the $K$ matrices of $n$ cells into one matrix of $Kn$ rows.
Equal set sizes give the arithmetic mean of the student means without aligning individual cells.

\begin{table}[t]
\centering
\begin{tabular}{@{}lrr@{}}
\toprule
Distinct inputs & Seeds $0$--$4$ & Seeds $5$--$9$\\
\midrule
More cells per student & $+0.0036$ & $+0.0074$\\
Pool over that control & $+0.0217$ & $+0.0216$\\
Paired $t$ for pooling & $19.4$ & $18.4$\\
Improved drugs & $70/70$ & $70/70$\\
\midrule
Fixed inputs, $256$ cells & & \\
Quadratic gain & 0.0261 & 0.0298\\
Observed gain & 0.0243 & 0.0276\\
Correlation of gains & 0.92 & 0.94\\
\midrule
Four students per pool & Over mean & Over best\\
\midrule
Group 1 & $+0.0228$ & $+0.0168$\\
Group 2 & $+0.0229$ & $+0.0172$\\
Group 3 & $+0.0283$ & $+0.0162$\\
\bottomrule
\end{tabular}
\caption{Gains in $\pd$. The first comparison gives each student $1000$ distinct controls instead of $200$, then compares the pool with the average student score at $1000$ cells. The middle rows compare predicted and observed gains over the member average across drugs at fixed inputs. The last rows use three disjoint groups of four.}
\label{tab:distinct}
\end{table}

\paragraph{Matching output counts.}
On the seed-$0$ block, repeating that student's $256$ predictions five times gives the same score on every drug.
With $1280$ predictions on both sides, the pool improves on this control for all $70$ drugs (main Figure~2).
The gain is $+0.0179$ (SE $0.0013$, $t_{69}=13.6$, $p<0.001$, $95\%$ interval $[+0.0152,+0.0205]$), about $30\%$ of the gap to the estimated noise ceiling.
The interval concerns this pool and this member.

\paragraph{Giving one student more inputs.}
We next gave each student five disjoint blocks of $200$ controls, then averaged the scores of the resulting $1000$-cell predictions.
For the pool each of five students used the same first block of $200$.
This keeps the pool size at $1000$ cells and prevents the pool from gaining through additional control samples.
In both groups the gain from pooling exceeded the gain from additional inputs (Table~\ref{tab:distinct}).

\paragraph{Replication across training runs.}
For inference across pools we split twelve independent students into three groups of four.
We evaluated all twelve members and all three pools on one block.
Against the respective member averages, the mean gain was $+0.0246$ across three groups (SE $0.0018$, $t=13.4$).
Against the best member the gains varied even less, with SD $0.0005$.

\subsection{Measuring the two sources of variation}

\paragraph{Vary the controls.}
At each of $14$ fixed checkpoints we divided the evaluation inputs into disjoint blocks and computed their predicted means separately.
For each perturbation we subtracted the average of the block means from each block mean.
We centered each difference across genes, summed the squared lengths and divided by the number of blocks minus one.
Dividing by $2A$ estimates the unprojected quantity in (4).
Projecting before squaring estimates the corresponding removable contribution.
We average these normalized quantities over perturbations and checkpoints.
The calculation allows dependence among cells within a block but treats blocks as exchangeable.
Reading the results as the quantities in (4) also requires the errors of two distinct blocks to have zero expected inner product, before and after projection (Section~\ref{sec:finite}).

\begin{table}[t]
\centering
\begin{tabular}{@{}lrr@{}}
\toprule
Cells per block & 256 & 200\\
\midrule
Disjoint blocks & 3 & 5\\
Unprojected estimate & 0.0064 & 0.0074\\
95\% interval & $[0.0058,0.0071]$ & $[0.0067,0.0081]$\\
Projected estimate & 0.0063 & 0.0072\\
Extrapolated gain & 0.0068 & 0.0074\\
95\% interval & $[0.0061,0.0075]$ & $[0.0068,0.0081]$\\
\midrule
Predicted finite gain & 0.0042 & 0.0058\\
Observed finite gain & 0.0046 & 0.0057\\
95\% interval & $[0.0042,0.0051]$ & $[0.0052,0.0062]$\\
\bottomrule
\end{tabular}
\caption{Sampling estimates and gains in correlation for $14$ checkpoints. Intervals use $1000$ bootstrap samples of perturbations. Finite gains compare all available blocks with one block.}
\label{tab:sample}
\end{table}

To check the quadratic approximation against exact scores, we combined successive blocks and fit the average correlation deficit to $c+a/n$, where $n$ is the number of distinct inputs.
For block size $s$ and $B$ blocks we use $n=s,2s,\ldots,Bs$.
The extrapolated gain from $s$ cells to infinitely many is $a/s$.
Table~\ref{tab:sample} compares this gain with the quadratic estimates.
For the finite increase from $200$ to $1000$ cells, Proposition~5 predicts $0.0072\times4/5\approx0.0058$, close to the observed $0.0057$.

Two experiments illustrate the limits of Proposition~2.
Redrawing cells from a population with inflated spread reduced correlation by as much as $0.62$, consistent with a one-sided bound.
Clipping can also change the mean directly.
About $93\%$ of the trained student's entries were zero.
Increasing each gene's standard deviation by $5\%$ moved no mean by more than $4\times10^{-15}$ before clipping, yet clipping the widened lower tail at zero cost $0.0103$ in correlation.
During training an auxiliary loss can also shift the expected mean through parameters shared with the base loss.

\paragraph{Vary the seed.}
To measure the seed contribution in main Figure~1, we fixed the inputs and used $14$ trained students.
For each perturbation, the sample variance in Section~\ref{sec:finite} estimates $v$.
Equivalently, average $Q(\eta_i-\eta_j)/2$ over distinct pairs, since the sum of squared distances over unordered pairs equals $K$ times the sum of squared deviations from the mean.

The average quadratic estimate of $v$ was $0.03596$, or $28.5\%$ of the observed mean single-student deficit of $0.12628$.
For conversion to correlation units we used two disjoint groups of five.
Within each group we divided the observed reduction in deficit by the reduction predicted by (5), averaging both over perturbations before division.
Their mean ratio of $0.9286$ compares gains, while the $0.938$ check in Section~\ref{sec:proofs} compares deficit levels.
Applying the conversion to the unrounded estimate gives $26.4\%$.
With $2000$ bootstrap samples of perturbations the intervals were $[27.5,29.4]\%$ before conversion and $[25.5,27.3]\%$ with the same factor applied.
Leaving out one member at a time gave a jackknife SE of $1.0$ percentage point for the unscaled share.

\begin{table*}[t]
\centering
\begin{tabular}{@{}lrrrrrr@{}}
\toprule
& \multicolumn{4}{c}{Comparison with seed $0$} & \multicolumn{2}{c}{Comparison with member mean}\\
\cmidrule(lr){2-5}\cmidrule(l){6-7}
Metric & Single & Repeated & Pool & vs.\ repeated & Difference & 95\% interval\\
\midrule

$\pd$ & $0.8847$ & $0.8847$ & $0.9025$ & $+0.0179$ & $+0.0243$ & $[+0.0218,+0.0267]$\\
MSE $\downarrow$ & $0.0004$ &  & $0.0003$ &  & $-0.0001$ & $[-0.0001,-0.0001]$\\
MAE $\downarrow$ & $0.0087$ &  & $0.0080$ &  & $-0.0009$ & $[-0.0010,-0.0009]$\\
MSE$\Delta$ $\downarrow$ & $0.0004$ &  & $0.0003$ &  & $-0.0001$ & $[-0.0001,-0.0001]$\\
MAE$\Delta$ $\downarrow$ & $0.0087$ & $0.0087$ & $0.0080$ & $-0.0007$ & $-0.0009$ & $[-0.0010,-0.0009]$\\
\midrule
Discrimination ($\ell^1$) & $0.9908$ & $0.9908$ & $0.9873$ & $-0.0035$ & $+0.0041$ & $[+0.0021,+0.0061]$\\
Discrimination ($\ell^2$) & $0.9927$ & $0.9927$ & $0.9914$ & $-0.0012$ & $+0.0027$ & $[+0.0012,+0.0042]$\\
Discrimination (cosine) & $0.9851$ & $0.9851$ & $0.9859$ & $+0.0008$ & $+0.0048$ & $[+0.0023,+0.0073]$\\
Energy distance correlation & $0.6422$ & $0.6422$ & $0.7085$ &  & $+0.0017$ & \\
Clustering agreement & $0.4206$ & $0.4206$ & $0.5281$ & $+0.1075$ & $+0.0215$ & \\
\midrule
Gene count correlation & $0.0204$ & $-0.1955$ & $-0.3411$ & $-0.1456$ & $-0.1780$ & \\
Direction match & $0.9925$ & $0.9925$ & $0.9950$ & $+0.0025$ & $+0.0054$ & $[+0.0028,+0.0080]$\\
Log fold change rank & $0.7712$ & $0.7712$ & $0.8306$ & $+0.0594$ & $+0.0318$ & $[+0.0252,+0.0384]$\\
Gene recall & $0.3126$ & $0.6487$ & $0.5836$ & $-0.0652$ & $+0.2734$ & $[+0.2511,+0.2957]$\\
PR-AUC & $0.2328$ & $0.3259$ & $0.3355$ & $+0.0096$ & $+0.1122$ & $[+0.1009,+0.1234]$\\
ROC-AUC & $0.7436$ & $0.7916$ & $0.7930$ & $+0.0014$ & $+0.0377$ & $[+0.0292,+0.0463]$\\
\midrule
Overlap@N & $0.1362$ &  & $0.2577$ &  & $+0.1197$ & $[+0.0843,+0.1551]$\\
Overlap@50 & $0.0920$ &  & $0.1971$ &  & $+0.0742$ & $[+0.0439,+0.1046]$\\
Overlap@100 & $0.1326$ & $0.0377$ & $0.2464$ & $+0.2087$ & $+0.1071$ & $[+0.0746,+0.1396]$\\
Overlap@200 & $0.1370$ &  & $0.2597$ &  & $+0.1199$ & $[+0.0847,+0.1551]$\\
Overlap@500 & $0.1362$ &  & $0.2577$ &  & $+0.1197$ & $[+0.0843,+0.1551]$\\
\midrule
Precision@N & $0.1637$ &  & $0.1934$ &  & $+0.0403$ & $[+0.0100,+0.0706]$\\
Precision@50 & $0.0963$ &  & $0.2049$ &  & $+0.0772$ & $[+0.0466,+0.1078]$\\
Precision@100 & $0.1446$ & $0.0456$ & $0.2680$ & $+0.2224$ & $+0.1400$ & $[+0.1087,+0.1713]$\\
Precision@200 & $0.1569$ &  & $0.2364$ &  & $+0.0981$ & $[+0.0692,+0.1270]$\\
Precision@500 & $0.1638$ &  & $0.1959$ &  & $+0.0418$ & $[+0.0116,+0.0720]$\\
\bottomrule
\end{tabular}
\caption{All C32 metrics. The left group compares $256$ cells from one student, $1280$ cells from repetition and $1280$ cells from five students. The right group uses a separate evaluation of the pool and subtracts the average score of its five members, each with $256$ cells. The intervals pair drugs. The evaluator gives only aggregate scores for gene count correlation, energy distance correlation and clustering. Other blanks indicate unreported repetition comparisons. Lower is better for mean squared and absolute errors (MSE and MAE). Differences use unrounded scores.}
\label{tab:metrics}
\end{table*}

\paragraph{Check against pool size.}
We divided twelve students into disjoint groups at each size $K=1,2,3,4,6$, giving $12,6,4,3,2$ groups, respectively.
The same students appear at different sizes.
Fitting (6) to the mean observed deficit at each size gave $0.0926+0.0332/K$ with $R^2=0.999$.
The implied seed share is again $26.4\%$, leaving about $74\%$ shared.
Across the original perturbations and $399$ bootstrap samples of them, each with a new random regrouping of students, the central $95\%$ range was $[25.1,28.3]\%$.

A different question is how much we gain by adding students to one particular model (Figure~\ref{fig:nested}).
Here seed $0$ was the best of the twelve on the common block, scoring $0.8847$ against their mean of $0.8743$.
Starting every group with that member makes the curve flatter and gives a fitted share of only $20\%$.

\paragraph{Which drugs benefit?}
For each disjoint pool of five the observed gain over the member mean was about $7\%$ below the quadratic prediction.
The predictions also tracked the gains for individual drugs closely (Table~\ref{tab:distinct}).
For all $14$ members together, the gain ranked with disagreement (Spearman $0.91$) and member deficit ($0.88$), and inversely with effect size $\norm{\Delta_c}$ ($-0.85$).

An average can conceal failures in particular groups~\citep{wang2026regimes}.
We grouped the $70$ drugs by their Tahoe-100M mechanism annotations.
The five-student pool improved on seed $0$ for every drug in each of the three broad classes and all $17$ finer classes.
We then tested whether the gain over the average member differs between classes, using every class with at least two drugs.
Kruskal--Wallis tests found no difference across broad or fine classes ($p=0.45$ and $0.97$).

\subsection{Which metrics improve?}

Table~\ref{tab:metrics} gives the $26$ scores behind main Table~1 and the available intervals against the average member.
The count-matched comparison favors the pool on $22$ scores.
The four decreases include two scores for differentially expressed genes and two measures of discrimination, which rank perturbations by distances between mean effects.
For $\ell^1$ and $\ell^2$ discrimination the intervals against seed $0$ were $[-0.011,+0.004]$ and $[-0.006,+0.003]$.
Both differences become positive against the member average.

Gene count correlation ranks drugs by their numbers of significant genes and compares the two rankings by Spearman correlation.
The other Spearman score compares log fold changes within a drug across the genes that are significant in the measurements.
PR-AUC and ROC-AUC measure areas under the precision--recall and receiver operating characteristic curves.
For overlap the cutoff $N$ is the number of significant genes in the measurements.
For precision it is the number in the predictions.
A fixed cutoff limits the corresponding list length in each case.
Since individual members supply fewer cells than the pool, the last two columns mix changes in gene selection with the effect of cell count (Section~\ref{sec:pitfalls}).
The two evaluations also give different pool values for some gene tests, including precision at $100$ ($0.268$ in the repetition comparison and $0.293$ in the separate evaluation).

\subsection{Two snapshots per run}

The best validation state and the current state at checkpoint time are typically $100{,}000$ to $200{,}000$ steps apart.
We can pool both without modifying Adam or introducing the cyclic learning rates of \citet{huang2017snapshot}.
The states share a training trajectory, so we compare them with independent students at equal inference cost.

\begin{table}[t]
\centering
\begin{tabular}{@{}lrrr@{}}
\toprule
States used & Runs & Members & $\pd$\\
\midrule
Best, seed $0$ & 1 & 1 & 0.8847\\
Same cells five times & 1 & 1 & 0.8847\\
Best & 5 & 5 & 0.9025\\
Best and current & 5 & 10 & 0.9054\\
Best & 10 & 10 & 0.9046\\
Best and current & 10 & 20 & 0.9067\\
\bottomrule
\end{tabular}
\caption{Snapshots on a shared block. Only the two ten-member pools match both member count and output size when comparing checkpoint strategies.}
\label{tab:snap}
\end{table}

At fixed run count, adding snapshots gains $0.0028$ for five runs and $0.0020$ for ten before rounding, doubling the number of cells in each case (Table~\ref{tab:snap}).
At $2560$ cells and ten members on each side the paired difference before rounding is $+0.000722$ (SE $0.000594$, $t_{69}=1.2157$, $p=0.228$, $34/70$ improved).
The interval in main Table~3 includes zero.
Thus halving training produced no detectable loss here.

\begin{table*}[t]
\centering
\begin{tabular}{@{}lrrrrr@{}}
\toprule
&\multicolumn{4}{c}{$\pd$} & Energy distance correlation\\
\cmidrule(lr){2-5}
Training loss & Members & Pool & Gain & $t_{69}$ & Members $\to$ pool\\
\midrule
WKD-F & $0.8783$ & $0.9025$ & $+0.0243$ & $19.8$ & $0.707\to0.709$\\
Concordance, $\gamma_c=0.3$ & $0.8756$ & $0.9011$ & $+0.0255$ & $19.3$ & $0.693\to0.705$\\
Concordance, $C_b^{0.5}$ & $0.8756$ & $0.9020$ & $+0.0263$ & $19.1$ & $0.705\to0.715$\\
Mean weight $\rho=4$ & $0.8769$ & $0.9006$ & $+0.0237$ & $20.1$ & $0.680\to0.689$\\
Full target moments & $0.8761$ & $0.8985$ & $+0.0224$ & $19.2$ & $0.721\to0.738$\\
MMD, $\beta=3$ & $0.8782$ & $0.9042$ & $+0.0260$ & $18.9$ & $0.691\to0.697$\\
MMD, $\beta=1$ & $0.8731$ & $0.9000$ & $+0.0269$ & $18.1$ & $0.755\to0.767$\\
Entropic transport, blur $9$ & $0.8612$ & $0.8950$ & $+0.0338$ & $20.9$ & $0.902\to0.910$\\
Centered sliced Wasserstein & $0.8445$ & $0.8947$ & $+0.0502$ & $22.4$ & $0.905\to0.912$\\
Shape residual & $0.8551$ & $0.8934$ & $+0.0383$ & $20.3$ & $0.911\to0.915$\\
\bottomrule
\end{tabular}
\caption{For each loss we score five students and their pool on the seed-$0$ control block. Every pool improves correlation of mean changes over the average member for all $70$ drugs. Energy distance correlation retains the advantage of the last three losses.}
\label{tab:pools}
\end{table*}

\subsection{Pooling students trained with other losses}

All nine replicated variants benefit from averaging (Table~\ref{tab:pools}).
The largest gain occurs for centered sliced Wasserstein, whose students have the lowest mean score on this block.
For each member, scoring its contribution to the pool separately reproduced its individual correlation within $4\times10^{-7}$.

No other pool significantly outperformed the WKD-F pool on the primary metric. The largest advantage was $+0.0016$ for tuned MMD, with interval $[-0.0002,+0.0035]$.
A mixed pool of five WKD-F and five transport students scores $0.9034$.
Section~\ref{sec:results} compares these choices when the metric rewards distribution shape.

\subsection{Spending the parameters on a wider student}

\begin{figure}[t]
\centering
\includegraphics[width=\columnwidth]{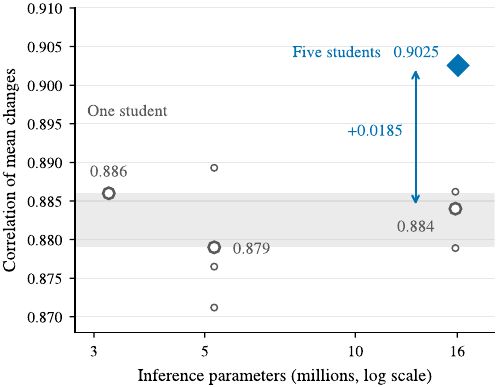}
\caption{C32 accuracy at similar inference parameter counts. Small points show individual runs in a separate learning-rate search. Five students use $16.06$ million parameters and beat the $15.86$ million parameter student by $0.0185$. The runs in the size comparison do not share seeds with the pool.}
\label{fig:size}
\end{figure}

The first size comparison used the main training protocol at a collaborating site, with a learning-rate search for each size.
Scores of $0.886$, $0.879$ and $0.884$ at $3.2$, $5.2$ and $15.9$ million parameters show little benefit from widening (Figure~\ref{fig:size}).
The pool has slightly more parameters than the largest student.
The approximate match in inference parameters leaves the pool with a higher training cost.

We repeated the comparison on one control block with three seeds at each of the two learning rates that reached a plateau for the wider student.
Training stopped between $272{,}000$ and $332{,}000$ steps.
Both averages were below the mean of $0.8783$ for the smaller students on this block (Table~\ref{tab:wide}).
The pool also beat the best of the six wider students.

\begin{table}[t]
\centering
\begin{tabular}{@{}lrrrr@{}}
\toprule
Learning rate & Wide & Pool gain & $t$ & Improved\\
\midrule
$10^{-4}$ & 0.8689 & $+0.0337$ & 13.6 & $70/70$\\
$3\times10^{-4}$ & 0.8699 & $+0.0326$ & 12.7 & $70/70$\\
Best run & & $+0.0236$ & & $66/70$\\
\bottomrule
\end{tabular}
\caption{The five-student pool compared with a $15.86$ million parameter student on the seed-$0$ block. The first two rows average three runs each.}
\label{tab:wide}
\end{table}

\paragraph{A wider range under a different protocol.}
An independent study spanned an elevenfold range in size (Table~\ref{tab:ladder}).
It used AdamW, weight decay $0.01$, gradient clipping at $0.8$ and $5000$ warmup steps followed by cosine decay.
It selected checkpoints by the teacher's energy objective with budgets of $200{,}000$ to $250{,}000$ steps.
Only comparisons within this study share that selection rule.

\begin{table}[t]
\centering
\begin{tabular}{@{}lcrrr@{}}
\toprule
Size (M) & Rate & Distilled & Energy only & $n$\\
\midrule
3.13 & $10^{-4}$ & $0.782\pm0.061$ & 0.610 & 5\\
5.22 & $10^{-4}$ & $0.797\pm0.010$ & 0.581 & 3\\
15.9 & $10^{-4}$ & $0.788\pm0.030$ & 0.638 & 5\\
36 & $3\times10^{-5}$ & $0.808\pm0.013$ & 0.619 & 3\\
\bottomrule
\end{tabular}
\caption{Independent size study with energy-based selection. Each row uses its best learning rate. Scores are $\pd$ with variation across seeds.}
\label{tab:ladder}
\end{table}

The largest student scored only $0.749$ at the smaller models' preferred rate.
At their own best rates the four students differed little relative to seed variation.
All beat the linear mean predictor ($0.684$).
Their advantages over the corresponding energy-only students ranged from $0.150$ to $0.216$.

\begin{table*}[!t]
\centering
\begin{tabular}{@{}lrrrrr@{}}
\toprule
Setting & Seed 0 & Seed 1 & Seed 2 & Seed 3 & Seed 4\\
\midrule
WKD-F & $0.8847$ & $0.8902$ & $0.8843$ & $0.8974$ & $0.8847$\\
\midrule
Concordance, $\gamma_c=0.3$ & $0.8802$ & $0.8893$ & $0.8874$ & $0.8991$ & $0.8928$\\
Concordance, $C_b^{0.5}$ & $0.8784$ & $0.8872$ & $0.8813$ & $0.8905$ & $0.8851$\\
Mean weight $\rho=4$ & $0.8772$ & $0.8896$ & $0.8819$ & $0.8991$ & $0.8896$\\
Full target moments & $0.8689$ & $0.8890$ & $0.8857$ & $0.8952$ & $0.8881$\\
MMD, $\beta=3$ & $0.8766$ & $0.8919$ & $0.8884$ & $0.8925$ & $0.8893$\\
MMD, $\beta=1$ & $0.8635$ & $0.8867$ & $0.8871$ & $0.8948$ & $0.8913$\\
Entropic transport, blur $9$ & $0.8633$ & $0.8762$ & $0.8706$ & $0.8800$ & $0.8794$\\
Centered sliced Wasserstein & $0.8647$ & $0.8714$ & $0.8715$ & $0.8812$ & $0.7936$\\
Shape residual & $0.8647$ & $0.8742$ & $0.8596$ & $0.8725$ & $0.8731$\\
Magnitude penalty & $0.5869$ &  &  &  & \\
\midrule
MMD, $\beta=0.33$ & $0.8648$ & $0.8862$ & $0.8870$ &  & \\
\midrule
Withhold measurements & $0.8774$ & $0.8795$ & $0.8800$ & $0.8959$ & $0.8786$\\
Withhold and calibrate & $0.8977$ & $0.9018$ & $0.9005$ & $0.9092$ & $0.9044$\\
\bottomrule
\end{tabular}
\caption{Test $\pd$ on each seed's control block. Pair within a column. Blanks indicate unscored settings. Baseline seeds $5$ through $9$ scored $0.8884$, $0.8844$, $0.8866$, $0.8934$ and $0.8917$.}
\label{tab:seeds}
\end{table*}

\begin{table*}[!t]
\centering
\begin{tabular}{@{}lrrrrrr@{}}
\toprule
& By seed & \multicolumn{5}{c}{By perturbation}\\
\cmidrule(l){3-7}
Change & $p$ & Gain & 95\% interval & $t_{69}$ & Improved & Adjusted $p$\\
\midrule
Concordance, $\gamma_c=0.3$ & $0.508$ & $+0.0015$ & $[+0.0003,+0.0027]$ & $2.5$ & $46/70$ & $0.123$\\
Concordance, $C_b^{0.5}$ & $0.046$ & $-0.0037$ & $[-0.0064,-0.0011]$ & $-2.8$ & $22/70$ & $0.051$\\
Mean weight $\rho=4$ & $0.735$ & $-0.0008$ & $[-0.0024,+0.0009]$ & $-0.9$ & $35/70$ & $1.000$\\
Full target moments & $0.447$ & $-0.0029$ & $[-0.0053,-0.0005]$ & $-2.4$ & $29/70$ & $0.165$\\
MMD, $\beta=3$ & $0.857$ & $-0.0005$ & $[-0.0022,+0.0012]$ & $-0.6$ & $28/70$ & $1.000$\\
MMD, $\beta=1$ & $0.498$ & $-0.0036$ & $[-0.0055,-0.0016]$ & $-3.7$ & $25/70$ & $0.004$\\
Entropic transport, blur $9$ & $0.0058$ & $-0.0143$ & $[-0.0165,-0.0122]$ & $-13.6$ & $1/70$ & $<0.001$\\
Withhold measurements & $0.018$ & $-0.0060$ & $[-0.0078,-0.0041]$ & $-6.4$ & $9/70$ & $<0.001$\\
\midrule
Centered sliced Wasserstein & $0.100$ & $-0.0317$ & $[-0.0349,-0.0286]$ & $-20.3$ & $0/70$ & $<0.001$\\
Shape residual & $0.002$ & $-0.0194$ & $[-0.0216,-0.0172]$ & $-17.8$ & $0/70$ & $<0.001$\\
\midrule
Withhold and calibrate & $0.001$ & $+0.0145$ & $[+0.0121,+0.0169]$ & $12.1$ & $67/70$ & \\
Pool vs.\ seed $0$ & & $+0.0179$ & $[+0.0152,+0.0205]$ & $13.6$ & $70/70$ & \\
\bottomrule
\end{tabular}
\caption{Differences from WKD-F. The first test pairs five seeds. Other columns pair drugs after averaging over seeds, except for the fixed pool. Intervals are unadjusted. Bonferroni adjustment covers eight comparisons for the first group and ten for the two sliced losses.}
\label{tab:tests}
\end{table*}

\paragraph{Improving the teacher.}
An oracle control corrected the teacher with the measured mean for each evaluation drug.
This uses test information and serves only to diagnose sensitivity to target quality.
It lowered the teacher's energy distance to the measurements from $0.130$ to $0.0835$, a $36\%$ reduction.
Only the smallest and largest students were tested with these targets (Table~\ref{tab:oracle}).
Both improved, with the larger student finishing $0.001$ below the smaller one.

\begin{table}[t]
\centering
\begin{tabular}{@{}lrrr@{}}
\toprule
Size (M) & Original & Corrected & Gain\\
\midrule
3.13 & 0.782 & $0.829\pm0.013$ & $+0.047$\\
36 & 0.800 & $0.828\pm0.023$ & $+0.028$\\
36 & 0.808 & $0.828\pm0.023$ & $+0.020$\\
\bottomrule
\end{tabular}
\caption{Oracle targets at the two endpoints. Each corrected score uses three runs. The last two rows compare the same score with the two-run and three-run original-teacher averages, respectively.}
\label{tab:oracle}
\end{table}

\section{Further Results on Loss Changes}\label{sec:results}

No replicated loss change significantly improved correlation across seeds. Several improved the match between cell distributions.

\begin{figure*}[t]
\centering
\includegraphics[width=\textwidth]{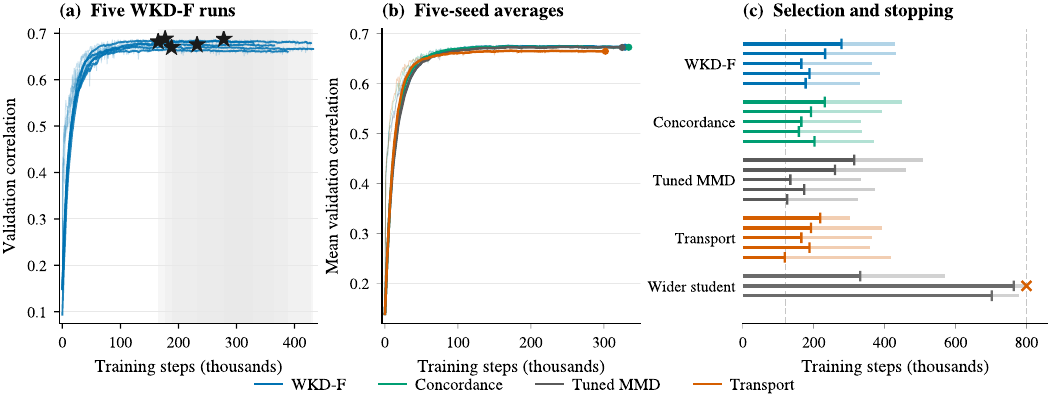}
\caption{Validation during training. (a) Each curve follows one baseline run. Stars mark the checkpoints selected by raw validation correlation. Shading shows training after each peak. (b) Five-seed averages for four losses over their common training steps. Dark lines smooth the faint raw traces in both panels. The transport runs level off lower. (c) Each bar spans one run and the tick marks its best checkpoint. Dashed lines mark the minimum and maximum steps. The cross marks a wider model run that reached the limit before satisfying the stopping criterion. Table~\ref{tab:wide} uses the separate six completed runs.}
\label{fig:training}
\end{figure*}

\subsection{Two kinds of pairing}

Table~\ref{tab:seeds} gives the scores underlying main Table~2.
Unlike the pools in Table~\ref{tab:pools}, each column here uses its own seed's block.
The unadjusted seed intervals place the largest upper limit for a replicated loss at $+0.0097$, for MMD with default bandwidth.
None of these intervals fits inside $\pm0.005$.
The single run with adaptive magnitude and concordance weights lost $0.2978$ and cannot supply an interval.

Table~\ref{tab:tests} asks how consistently the trained models improve across perturbations.
Ordinary concordance improves $46$ of $70$ drugs, and the unadjusted interval for its mean gain excludes zero.
The adjusted $p$ is $0.123$ for the prespecified family of eight comparisons, which includes withholding alone.
Across seeds, only the drop for entropic transport stays significant in this family ($p=0.0058$, adjusted $0.047$).

With Bonferroni adjustment the largest upper limit among the eight comparisons is $+0.022$ across seeds and $+0.003$ across drugs.
The latter limit is unchanged to this precision when both sliced losses are included.
These limits answer different questions, since the drug intervals condition on the particular seeds we trained.
Calibration and pooling fall outside both families.

\subsection{Training curves and distribution shape}

Figure~\ref{fig:training} shows why selecting a checkpoint and stopping training are separate decisions.
The typical run continued for about half its training time after the selected checkpoint.
The wider models shown here scored $0.7593$ to $0.7895$, with one run reaching the step limit before convergence.
Among the sliced losses, one centered run reached the limit, resumed training and eventually stopped with its best checkpoint at step $783{,}000$.
That seed's score of $0.7936$ widens the seed interval even though all five seeds score below WKD-F.

\paragraph{Bandwidth and blur.}
Tuning the MMD bandwidth increased the mean score by $0.0031$ relative to the default.
The selected setting had the smallest seed variance among the three main bandwidths.
For entropic transport, increasing the blur reduced the loss in correlation at each step of the grid (Table~\ref{tab:blur}).
The best setting still had a negative point estimate, with an interval spanning zero across seeds.

\begin{table}[t]
\centering
\begin{tabular}{@{}rrrl@{}}
\toprule
Blur & Seeds & Gain & 95\% interval by seed\\
\midrule
3 & 3 & $-0.0362$ & \\
9 & 5 & $-0.0143$ & $[-0.0218,-0.0069]$\\
27 & 3 & $-0.0030$ & $[-0.0110,+0.0050]$\\
\bottomrule
\end{tabular}
\caption{Transport at weight one. The interval by perturbation at blur $27$ is $[-0.0053,-0.0006]$.}
\label{tab:blur}
\end{table}

\paragraph{Shape and gene selection.}
Relative to WKD-F, transport at blur $9$ increased energy distance correlation by $0.180$ across paired seeds.
Centered sliced Wasserstein and the shape residual gained $0.185$ and $0.189$ on the same metric.
All three recovered more of the significant genes but lost precision at $100$ and ROC-AUC.
For transport, precision at $100$ fell by $0.156$ and ROC-AUC by $0.115$.
On a sample of $20$ perturbations at seed $0$, transport reduced the unbiased energy distance to measured cells from $1.75$ to $0.02$.

Pooling WKD-F students raised energy distance correlation by only about $0.002$ over their average.
The larger gain of $0.066$ over seed $0$ reflects that member's unusually low score, the lowest of the five.
At blur $27$, the transport pool of three scored $0.0008$ above the corresponding WKD-F pool on the primary metric, with interval $[-0.0013,+0.0029]$.
The transport pool had a higher energy distance correlation than the WKD-F pool ($0.852$ versus $0.694$) and a lower precision at $100$ ($0.225$ versus $0.269$).

\subsection{Shrinking predictions toward a common direction}

We also tested whether one trained student benefits from borrowing information across perturbations.
Multiplying a predicted change by a positive scalar leaves correlation unchanged.
We therefore shrink the predicted direction toward the mean direction over all $P$ evaluation drugs.
The following rule uses only predictions,
\[
 u_p=\frac{\hat\Delta_p}{\norm{\hat\Delta_p}+10^{-12}},\qquad
 \hat\Delta_p\longmapsto (1-\alpha)u_p+\frac{\alpha}{P}\sum_q u_q .
\]
At $\alpha=0$ the score is unchanged.
Table~\ref{tab:shrink} shows only small positive changes through $0.10$ and losses at larger reported settings.
Because the grid was evaluated on test drugs, choosing a coefficient for deployment would require separate training or validation data.

\begin{table}[t]
\centering
\begin{tabular}{@{}rrr@{}}
\toprule
$\alpha$ & Five on one block & Four on own blocks\\
\midrule
0.05 & $+0.0005$ & $+0.0002$\\
0.10 & $+0.0005$ & $+0.0001$\\
0.20 & $-0.0009$ & $-0.0016$\\
0.30 & $-0.0044$ & $-0.0051$\\
\bottomrule
\end{tabular}
\caption{Changes in correlation after directional shrinkage. In both groups each prediction and its measured target use the same control block.}
\label{tab:shrink}
\end{table}

\subsection{Six further objectives}

A collaborating site tested six additional changes with the same teacher, small student, split and metric.
It paired five seeds per comparison and selected by validation correlation with a $15\%$ holdout, a $500{,}000$-step limit and patience of $45$ evaluations.
We keep these results separate because the training budget and stopping rule differ.

\begin{table}[t]
\centering
\begin{tabular}{@{}lr@{}}
\toprule
Change & Gain $\pm$ SE\\
\midrule
Denoise teacher, both sources & $-0.0026\pm0.0053$\\
Denoise teacher, teacher only & $+0.0021\pm0.0066$\\
Feature alignment (FitNets) & $-0.0016\pm0.0173$\\
Huber penalty on mean error & $-0.0093\pm0.0042$\\
Bias-aware fusion & $-0.0337\pm0.0029$\\
Gene graph Laplacian & $-0.0217\pm0.0210$\\
\bottomrule
\end{tabular}
\caption{Further objectives compared with WKD-F by seed. The first two rows use the same teacher denoiser with and without measured training targets.}
\label{tab:extra}
\end{table}

Neither denoising the teacher nor regressing on intermediate features gave a detectable improvement (Table~\ref{tab:extra}).
Replacing squared mean error with a robust Huber penalty also failed to improve the final score, despite a gain of $0.0357$ in a short CPU study.

Two methods improved their own diagnostic before training.
Bias-aware Bayesian fusion of teacher targets and denoised measurements improved a target-quality measure by $0.0128$.
A Laplacian penalty on a graph of genes improved a smoothness statistic ($p=0.001$).
Neither gain carried over to the trained student.
The implementations used published formulas, so large decreases could reflect training instability or a mismatch with the evaluation metric.
They concern the implementations and settings tested here.

\subsection{Optimization and regularization}

The strongest short-run improvement came from Fisher-preconditioned sharpness-aware minimization (Fisher-SAM).
Validation curves showed faster convergence, with WKD-F catching up as training continued.
The three short runs all improved, by $0.034$, $0.025$ and $0.044$, about six standard errors on average.
At convergence the paired gains were $-0.0072$, $-0.0009$, $+0.0081$ and $+0.0084$.
Table~\ref{tab:opt} separates this full comparison from the short runs.
Measuring once can hide a trajectory in other fields too: drug safety signals are usually scored on a single cumulative snapshot of adverse event reports, and resolving the same statistic to calendar quarters gives each signal a persistence score instead~\citep{wu2026quarterly}.

\begin{table}[t]
\centering
\begin{tabular}{@{}lr@{}}
\toprule
Change & Gain over WKD-F\\
\midrule
Fisher-SAM, full, four seeds & $+0.0021\pm0.0038$\\
\midrule
\multicolumn{2}{@{}l}{Short runs at $80{,}000$ steps}\\
Fisher-SAM & $+0.0341$\\
Fisher-SAM with SWA & $+0.0322$\\
Weight averaging (SWA) & $+0.0091$\\
Surrogate-gap SAM & $+0.0086$\\
Invariant risk minimization & $+0.0085$\\
Adaptive SAM & $+0.0077$\\
Vicinal mixup & $+0.0010$\\
Euclidean SAM & $-0.0140$\\
R-Drop & $-0.0168$\\
Logit standardization & $-0.0973$\\
Relational distillation & $-0.1235$\\
VICReg & $-0.1305$\\
Contrastive distillation & $-0.1894$\\
Flow matching & $\approx-0.27$\\
\bottomrule
\end{tabular}
\caption{Only the first row estimates a gain at convergence (mean $\pm$ paired SE). Short comparisons used a three-seed design. For SWA only two individual scores were available. We implemented these methods from their published formulas, so large decreases may reflect unstable training or a mismatch with the metric.}
\label{tab:opt}
\end{table}

Fisher-SAM and Euclidean SAM used radius $0.05$.
One Euclidean SAM seed was unstable.
Mixup and invariant risk minimization show the best settings among six and three choices, respectively, with no consistent gain across seeds.
The flow-matching student scored $0.60$ to $0.62$ against $0.886$ for WKD-F.
There is no completed estimate for exponential averaging at $0.999$ or for the five-seed full comparison of Fisher-SAM with weight averaging.

\paragraph{Weight averaging within cell training.}
For stochastic weight averaging (SWA)~\citep{izmailov2018swa}, save a CPU copy of the parameters at each validation step.
For $m$ such states, average the last $\lceil\phi m\rceil$ elementwise in single precision, cast back and copy nonfloating buffers from the best validation state.
Keep the average only if it improves on that state under the same validation criterion.
The short comparison used $\phi=0.5$.
This selection rule protects the validation score, with no corresponding guarantee on test data.

\section{Offset Calibration}\label{sec:offset}

Calibration estimates a gene-specific shift shared across perturbations.
It improves correlation relative to controls, while the gain is no longer significant when each side is centered on its own perturbed populations.

\subsection{Estimating and applying the offset}

Draw a uniform subset $F$ without replacement from the sorted list of $347$ measured training perturbations.
For a positive calibration fraction $f$, take
\[
 |F|=\max(1,\operatorname{round}(347f)).
\]
We used $f=0.10$ and a separate NumPy default random generator seeded with the run seed plus $90210$.
All $35$ selected perturbations retain teacher supervision during fitting.
We set aside their measurements until after checkpoint selection.

We predict each drug in $F$ using the same control inputs as for evaluation. The estimate in (8) for this run is
\[
 b_0=\frac1{|F|}\sum_{q\in F}(\hat\Delta_q-\Delta_q).
\]
Because predictions and measurements use the same control mean, each summand is their difference in mean expression.
Matching the supervision of evaluation drugs makes their errors more comparable.
Transfer still depends on the offset being similar for calibration and evaluation drugs.

Before clipping, multiplying every value by $(m_g-b_{0g})/m_g$ gives mean $m_g-b_{0g}$ whenever $m_g\ne0$.
For a nonnegative predicted cell with value $x_g$ and predicted gene mean $m_g>10^{-12}$, use
\[
 x_g^*=x_g\,\frac{\max(m_g-b_{0g},0)}{m_g}.
\]
Linearity gives the intended mean after clipping, and the standard deviation scales by the same factor.
Genes with a smaller predicted mean are set to zero.
At most $1.4\%$ of gene and perturbation pairs required clipping the target mean to zero.
We transform each member before pooling.

\begin{table}[t]
\centering
\begin{tabular}{@{}llrr@{}}
\toprule
Size & Comparison & Gain & $t_{69}$\\
\midrule
1 & Withhold only vs.\ full & $-0.0060$ & $-6.4$\\
1 & Calibrated vs.\ full & $+0.0145$ & $12.1$\\
3 & Calibrated vs.\ full & $+0.0093$ & $9.2$\\
3 & Same runs, add offset correction & $+0.0139$ & \\
5 & Calibrated vs.\ full & $+0.0094$ & $11.0$\\
\bottomrule
\end{tabular}
\caption{Calibration with controls as reference. Full denotes WKD-F using all available measurements. The calibrated pools of three and five score $0.9087$ and $0.9120$, respectively. The $t$ statistics pair perturbations.}
\label{tab:offset}
\end{table}

\subsection{What changes after correction?}

Withholding data alone reduces the score.
Even after paying this cost, calibrated students improve by $0.0145$ on average over five seeds ($[+0.0102,+0.0188]$).
For three students Table~\ref{tab:offset} compares the calibrated pool with both a full baseline pool and the very same runs before correction.
For five students calibration raises the full baseline pool's score of $0.9025$ by $0.0094$ ($[+0.0077,+0.0111]$, $64/70$ improved).
A run-specific offset may absorb some variation that averaging already removes. Both this overlap and clipping limit the equal-gain conclusion of Proposition~6.

\paragraph{Whose offset?}
In an exploratory diagnostic the squared length of the common offset was $0.154$ out of about $0.43$ in systematic squared bias, or $36\%$.
Leaving out each drug in turn and estimating the offset on the other evaluation drugs gave $+0.0191$.
That diagnostic uses evaluation measurements, so it cannot estimate performance on unseen responses.
Using the teacher's offset for the student instead lowered its score to $0.8606$.
The teacher and student offsets correlated only $0.368$.
Where a post-hoc correction is fitted matters elsewhere too: in a stress test of malware classifiers, structure-aware calibrators fitted on known malware types lost calibration on held-out types, and reverting predictions that fell outside the calibration set's support to a simpler calibrator recovered part of the loss~\citep{zhu2026stress}.

\subsection{Changing the reference}

Following the distinction in \citet{vinastorne2025systema}, we recomputed the correlations after replacing the control mean by a centroid over the $70$ drugs.
The common reference subtracts $\bar\mu=P^{-1}\sum_p\mu_p$ from both sides.
The separate references subtract $\bar\mu$ from measurements and $P^{-1}\sum_p\hat\mu_p$ from predictions.
Before changing the reference the scores in this check matched the evaluator within $3\times10^{-7}$.

\begin{table}[t]
\centering
\begin{tabular}{@{}llrr@{}}
\toprule
Reference & Change & Gain & 95\% interval\\
\midrule
Common & Calibrate $1$ & $+0.0344$ & $[+0.027,+0.042]$\\
Common & Pool $5$ & $+0.045$ & $[+0.037,+0.054]$\\
Separate & Calibrate $1$ & $+0.0027$ & $[-0.0029,+0.0083]$\\
Separate & Calibrate $5$ & $+0.0047$ & $[-0.0007,+0.0100]$\\
Separate & Pool $5$ & $+0.032$ & $[+0.025,+0.040]$\\
\bottomrule
\end{tabular}
\caption{Gains relative to perturbed centroids, paired over drugs. For individual calibration we average over five seeds. Pooling compares five students with seed $0$.}
\label{tab:centroids}
\end{table}

Under separate centering a common offset cancels.
The remaining individual calibration difference has $t=0.96$, and both calibration intervals contain zero (Table~\ref{tab:centroids}).
Pooling still improves $64$ of $70$ drugs ($t=8.8$).
This supports a distinction between correcting an overall shift and reducing errors specific to individual drugs.

\section{Pooling and the Wasserstein Barycenter}\label{sec:bary}

Pooling and barycentric averaging agree on means by Proposition~3.
Their spreads can differ even when every member has the same mean, which matters for scores that use individual cells.

\subsection{When the spreads differ}

For diagonal Gaussian members with means $\mu_k$ and coordinate standard deviations $\sigma_{kg}$, the barycenter has mean $\mu_*=\sum_k w_k\mu_k$ and coordinate standard deviations $\bar\sigma_g=\sum_k w_k\sigma_{kg}$.
To see optimality among all distributions, consider a candidate with mean $m$ and coordinate deviations $s_g$.
In any coupling, each coordinate covariance is at most $s_g\sigma_{kg}$ by Cauchy--Schwarz.
Expanding the cost gives the lower bound
\[
 \norm{m-\mu_k}^2+\sum_g(s_g-\sigma_{kg})^2 .
\]
The weighted sum is minimized at $m=\mu_*$ and $s_g=\bar\sigma_g$.
Taking independent standard normals across coordinates and sharing each normal between the candidate and member attains the bound for every member.
Write $\Sigma_k$ and $\Sigma$ for the diagonal covariances with entries $\sigma_{kg}^2$ and $\bar\sigma_g^2$.
For positive $\bar\sigma_g$ the corresponding diagonal entry of the right side below is $\bar\sigma_g\sum_k w_k\sigma_{kg}=\bar\sigma_g^2$, and both sides vanish for a zero coordinate.
This verifies the covariance equation of \citet{agueh2011},
\[
 \Sigma=\sum_k w_k(\Sigma^{1/2}\Sigma_k\Sigma^{1/2})^{1/2}.
\]

In the mixture the variance of gene $g$ is
\[
 \sum_k w_k\big[\sigma_{kg}^2+(\mu_{kg}-\mu_{*g})^2\big].
\]
Subtracting $\bar\sigma_g^2$ leaves the weighted variance of the member standard deviations plus that of their means.
Thus the mixture and Gaussian barycenter agree in spread for this gene exactly when both quantities are constant across positive-weight members.

\paragraph{Beyond Gaussian members.}
In one dimension the squared transport distance is the integral of the squared quantile difference.
Pointwise minimization gives the weighted average of the quantiles, which is itself nondecreasing~\citep{lichtendahl2013average}.
For $0<s<1$, the quantiles of centered uniform and exponential laws of unit variance are
\[
 u(s)=\sqrt{12}(s-1/2),\quad v(s)=-\log(1-s)-1.
\]
Substitution of $t=1-s$ and $\int_0^1 t^j\log t\,dt=-1/(j+1)^2$ for $j=0,1$ give $\int_0^1uv=\sqrt3/2$.
The equal-weight barycenter has standard deviation
$\norm{(u+v)/2}_{L^2}=\sqrt{1/2+\sqrt3/4}\approx0.966$.
The mixture retains unit variance.
Averaging standard deviations need not recover the barycenter for general laws.

\subsection{Matching barycenter moments in predicted cells}

To test this difference we rescaled the existing cells of the five-student pool without drawing new ones.
For each gene, compute the pooled mean $m_g$, the pooled sample deviation $s_g$ and the average $\bar s_g$ of the members' sample deviations $s_{kg}$ in double precision.
Use divisor $n-1$ for a set of $n$ cells.
We return single-precision values
\[
 \begin{aligned}
 \tau_g&=\begin{cases}
 \bar s_g/s_g & s_g>10^{-12},\\
 1 & \text{otherwise},
 \end{cases}\\
 x'_{ig}&=\max\{m_g+\tau_g(x_{ig}-m_g),0\}.
 \end{aligned}
\]
Before clipping, the deviations sum to zero, and for $s_g>10^{-12}$ the new sample deviation is $\bar s_g$.
The transformation matches diagonal Gaussian moments without assuming the transformed cells have a Gaussian law.

\paragraph{Why clipping matters.}
For $K$ groups of $n>1$ cells, expanding around each member mean gives
\[
 (Kn-1)s_g^2=(n-1)\sum_k s_{kg}^2+n\sum_k(\mu_{kg}-m_g)^2.
\]
Since $\bar s_g^2\le K^{-1}\sum_k s_{kg}^2$, the scale can reach $\sqrt{(Kn-1)/(K(n-1))}$.
At $K=5,n=256$ this is $\sqrt{1279/1275}\approx1.0015674$.
Even this small expansion can move a zero below zero.

\begin{table}[t]
\centering
\begin{tabular}{@{}lr@{}}
\toprule
Rescaling diagnostic & Value\\
\midrule
Maximum scale & $1.001553$\\
Gene and drug pairs with $\tau_g>1$ & $11.2\%$\\
Minimum before clipping & $-3.0\times10^{-3}$\\
Entries below zero & $7.35\%$\\
\midrule
Mean discrepancy, double precision & $1.5\times10^{-14}$\\
Single precision, no clipping & $5.2\times10^{-9}$\\
With clipping in the same check & $6.27\times10^{-4}$\\
\bottomrule
\end{tabular}
\caption{Numerical effects of matching barycenter moments. The last three rows give the largest change in a gene mean under each arithmetic and clipping choice.}
\label{tab:clamp}
\end{table}

Clipping accounts for almost all of the difference in means (Table~\ref{tab:clamp}).
Relative to the mixture, correlation changed by $-3.2\times10^{-5}$ ($t_{69}=-2.5$, $p=0.014$, $21/70$ improved).
The difference is small and statistically detectable.
In the corresponding comparison of gene selection, precision at $100$ fell from $0.293$ to $0.004$.

\subsection{A perfect mean with zero spread}

To illustrate the information missing from (1), assign every predicted cell the measured gene mean.
Replacing these identical cells with any set with the same mean leaves (1) unchanged.
A separate demonstration on $150$ held-out Replogle RPE1~\citep{replogle2022perturbseq} perturbations compares a point mass with a population generated using matched diagonal Gaussian noise (Table~\ref{tab:blind}).

\begin{table}[t]
\centering
\begin{tabular}{@{}lrrrr@{}}
\toprule
Model & $\pd$ & AUC & Energy & Spread\\
\midrule
Point mass & 1.000 & 0.99988 & 4.132 & 0.000\\
With noise & 1.000 & 0.527 & $-0.207$ & 0.993\\
STATE & 0.417 & 0.814 & 0.577 & 1.169\\
Controls & 0.000 & 0.813 & 1.880 & 1.000\\
\bottomrule
\end{tabular}
\caption{Synthetic mean predictions on RPE1. AUC measures how well a two-sample classifier separates generated and measured cells ($0.5$ is chance). Energy is excess over the measurement floor. Spread is the ratio of predicted to measured spread.}
\label{tab:blind}
\end{table}

For both synthetic predictors the mean-based tests used the prescribed measured change.
For the distribution tests we fitted principal components on measured cells, then generated cells in this common space.
The noisy sample can deviate from its prescribed mean.
The point mass reproduced the mean in this space with an average Euclidean error of $5.5\times10^{-7}$.
The prescribed means give perfect correlation and top-$k$ gene overlap even though the classifier distinguishes the point mass almost perfectly.
For copied controls the mean-based test uses a predicted change of zero, which receives zero by convention.
For STATE the correlations across the $150$ perturbations agree with the teacher authors' released scores at $r=0.991$.
This experiment illustrates a property of the metric on another dataset, without testing distillation there.

\begin{figure*}[t]
\centering
\includegraphics[width=\textwidth]{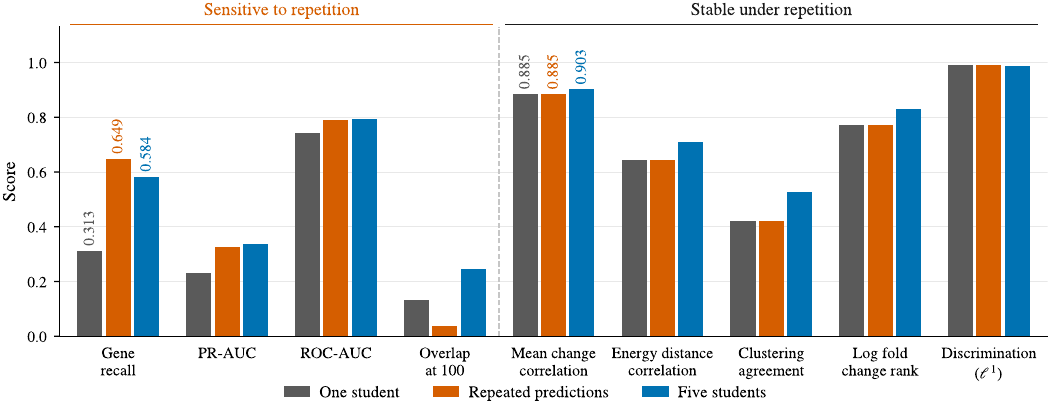}
\caption{Effect of repeating predicted cells. The three sets come from one student, five copies of its predictions and five different students. The comparisons use $256$, $1280$ and $1280$ predictions per drug, respectively. The first four metrics change under repetition. The other five agree to the displayed precision. Gene recall rises more under repetition than under pooling.}
\label{fig:count}
\end{figure*}

\subsection{Earlier work on transport and ensembling}

\citet{cuturi2014fast} developed efficient Wasserstein barycenter computation, and \citet{benamou2015bregman} gave a solver based on iterative Bregman projections.
The closest earlier construction is that of \citet{dognin2019wbc}, who combine model outputs by a Wasserstein barycenter.
\citet{singh2020otfusion} instead use transport to fuse model weights.
Our question concerns when a score can distinguish barycentric aggregation from a mixture.
For the mean score, the translation argument makes that optimization unnecessary. We can estimate the gain from averaging directly from the students' disagreement.

\section{Evaluation Pitfalls}\label{sec:pitfalls}

What an evaluation omits can propagate: GNN systems papers that did not report training accuracy accumulated pitfalls through design, implementation, framework integration and evaluation, which put the practicality of the reported optimizations in question~\citep{gong2025pitfalls}.
A comparison can change when we vary either the control cells or the number of predictions.
A separate problem arises when a scrambled teacher actively harms training, making it a poor substitute for a student trained without a teacher.

\subsection{Holding the control block fixed}

The control block affects both the student's inputs and the origin used to measure changes.
Moving nine checkpoints from their own blocks to the seed-$0$ block changed their scores by up to $0.036$.
Resampling only the reference gave an SD between $0.005$ and $0.006$, comparable to variation across seeds.
To compare losses, evaluate both models of a pair on the block drawn for their seed.
To compare a pool with its members, use one block for the entire comparison.
Otherwise the pool can average over input and reference variation in addition to variation across training runs.

\subsection{Holding the number of predictions fixed}

The evaluator tests which genes change significantly between control and perturbed cells.
Repeating predictions supplies extra observations to the test with no new information about the model.
It raises the average number of genes called significant from $150.9$ to $485.5$, compared with $100.5$ in the measurements.
Figure~\ref{fig:count} shows the effect on nine scores.

Recall increases by $0.336$ under repetition, exceeding the increase of $0.271$ for the pool over the single student.
PR-AUC and ROC-AUC rise by $0.093$ and $0.048$.
Precision and overlap at $100$ fall by $0.099$ and $0.095$, and Spearman correlation of significant gene counts falls by $0.216$.
Matching counts separates these changes from the model difference.
The primary metric remains exactly unchanged because repetition preserves each gene mean.

\subsection{What a scrambled teacher controls for}

We remove the link between perturbations and teacher responses in two ways.
One control pools teacher cells across perturbations, and the other assigns each perturbation a different perturbation's response by a permutation with no fixed points.
Both perform worse than training on measured cells alone in a separate few-shot study with energy-only distillation (Table~\ref{tab:null}).
The correctly paired teacher therefore provides useful perturbation-specific information.

\begin{table}[t]
\centering
\begin{tabular}{@{}lrr@{}}
\toprule
Predictor & $\pd$ & vs.\ linear\\
\midrule
Teacher & 0.849 & $+0.165$\\
Linear mean predictor & $0.684\pm0.012$ & \\
Distilled student & $0.670\pm0.018$ & \\
Measurements only & $0.507\pm0.088$ & $-0.177$\\
Pooled targets & 0.31 & $-0.374$\\
Permuted targets & 0.19 & $-0.494$\\
Mean prediction & $-0.01$ & \\
\bottomrule
\end{tabular}
\caption{Teacher controls on C32 with early stopping and best-validation selection, three seeds and a $3.13$ million parameter student. Training the distilled student to convergence raises its score to $0.692$.}
\label{tab:null}
\end{table}

The same pattern holds for WKD-F.
With two seeds, permuting targets lowered teacher-only performance from $0.802$ to $0.391$ and combined supervision from $0.886$ to $0.525$.
A three-seed comparison for combined supervision gave $0.888$ with the correct responses, $0.53$ after permutation and $0.61$ with pooled targets.
The two permutation estimates may share runs and should be treated as one replication.

\paragraph{Why include a student without a teacher?}
In a separate cell annotation experiment, at temperature one the random teacher's distillation gradient opposed the label gradient on roughly $93\%$ of steps.
Median cosines ranged from $-0.66$ to $-0.45$ for random teachers and from $+0.83$ to $+0.90$ for real ones.
Raising the temperature softened both distributions toward uniformity, reducing the damage and sometimes producing an apparent gain.
The magnitudes were unstable and concern annotation only.
The example explains why we use a budget-matched student trained without a teacher as the reference for transfer.

\section{CIFAR-100}\label{sec:images}

On CIFAR-100~\citep{krizhevsky2009cifar}, averaging probabilities improves classification accuracy and the pool can teach a new student under plain knowledge distillation.
These experiments test averaging alone, leaving the comparison of losses specific to C32.

\subsection{Training and inference}

For main Table~4 we used the WKD authors' trainer and WKD-F configuration for a ResNet32$\times$4 teacher and ResNet8$\times$4 student~\citep{wkd2024}.
The $240$-epoch schedule uses batches of $64$, SGD with momentum $0.9$ and weight decay $5\times10^{-4}$.
The learning rate starts at $0.05$ and falls by a factor of ten after epochs $150$, $180$ and $210$.
The feature term has weight $0.08$ with mean ratio four, and its cosine decay starts after epoch $150$.
We use final checkpoints because the trainer evaluates on the $10{,}000$ test images.

\begin{figure}[t]
\centering
\includegraphics[width=\columnwidth]{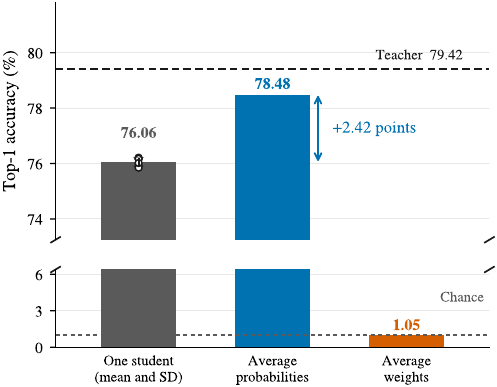}
\caption{Six independently initialized WKD-F students on CIFAR-100, using the authors' configuration. The first bar shows the mean and SD of individual accuracies. Averaging probabilities adds $2.42$ percentage points. The broken vertical scale shows that averaging the same students' weights gives near-chance accuracy.}
\label{fig:images}
\end{figure}

The six students trained with seeds $0$ through $5$ averaged $76.06\pm0.15\%$ top-1 accuracy, $0.71$ points below the published $76.77\pm0.26\%$.
All six score below the lower end of that range.
We compare methods within one trainer.

\begin{table*}[t]
\centering
\begin{tabular}{@{}lrrrrr@{}}
\toprule
Experiment & $c_\infty$ & $v$ & $R^2$ & $v/(c_\infty+v)$ & Gain from second member\\
\midrule
C32, disjoint groups & 0.0926 & 0.0332 & 0.999 & $26.4\%$ & $58\%$\\
CIFAR-100, separate WKD-F implementation & 22.730 & 3.838 & 0.9925 & $14.4\%$ & $53\%$\\
CIFAR-100, authors' WKD-F configuration & 21.082 & 2.894 & 0.9974 & $12.1\%$ & $56\%$\\
CIFAR-100, ResNet50 to MobileNetV2 & 26.950 & 5.116 & 0.9885 & $16.0\%$ & $50\%$\\
\bottomrule
\end{tabular}
\caption{Fits of $d(K)=c_\infty+v/K$. Deficit is one minus correlation for C32 and $100$ minus top-1 accuracy in percent for images. The last column divides the observed gain from one to two members by the gain from one to six.}
\label{tab:fit}
\end{table*}

\paragraph{Probabilities and weights.}
For logits $z_k$ we classify with the largest component of $K^{-1}\sum_k\operatorname{softmax}(z_k)$.
The resulting accuracy is $78.48\%$ (Figure~\ref{fig:images}).
Averaging weights from epochs $200$ and $240$ within each run gave $75.96\pm0.17\%$.
Elementwise averaging of the six independent final states gave $1.05\%$, close to chance at $1\%$.
This is consistent with independent initializations leading to different basins.
Model soups typically combine fine-tuned models with a common initialization~\citep{wortsman2022soups}.

A separate implementation of WKD-F on the same architecture pair used the same six-seed design and final epoch.
The students averaged $73.50\pm0.34\%$, the probability pool reached $76.79\%$ and the weight average scored $0.97\%$.
The gain of $3.29$ points concerns that implementation alone.
Both comparisons use the same $79.42\%$ teacher.

\subsection{Replacing the teacher during distillation}

For plain distillation~\citep{hinton2015} we used the \texttt{mdistiller} trainer with either the original teacher or the pooled teacher.
Each teacher processed the same augmented inputs as the student.
For the pooled teacher we averaged the six WKD-F students' logits to obtain $\bar z=K^{-1}\sum_k z_k$.
For student logits $z$ and teacher logits $u$, the trainer combines label cross-entropy with
\[
 T^2\,\mathrm{KL}\big(\operatorname{softmax}(u/T)\,\Vert\,\operatorname{softmax}(z/T)\big).
\]
Here $T$ is the distillation temperature.
We set $u$ to the original teacher's logits or to $\bar z$.
In the latter case softening follows averaging, so this target generally differs from the average of the softened distributions.
Each pair of runs shares its seed, student initialization, loss weights and schedule.
The order of examples differs, because building the pooled teacher consumes random draws before the data are shuffled.

\begin{table}[t]
\centering
\begin{tabular}{@{}lrr@{}}
\toprule
Recipe & Original teacher & Pooled logits\\
\midrule
Plain KD, six seeds & $73.43\pm0.20$ & $74.63\pm0.22$\\
WKD-LF, three seeds & $76.63$ & $76.70$\\
\bottomrule
\end{tabular}
\caption{Top-1 accuracy (\%) for new students. Plain KD gains by seed were $1.31$, $1.26$, $1.04$, $0.96$, $1.18$ and $1.48$ points. The first row gives means and SDs. The second keeps the original teacher's feature targets.}
\label{tab:distill}
\end{table}

With plain KD, the single-teacher control was close to the published $73.33\%$~\citep{wkd2024}.
Replacing its targets improved all six runs, with a mean gain of $1.20$ points (paired SE $0.08$, $t=15.7$).
The resulting student needs one forward pass and remains below both a single WKD-F student and the pool (Table~\ref{tab:distill}).

The average of the six students' probabilities is less accurate than the original teacher, yet its expected calibration error is smaller by a factor of $4.3$.
With $15$ bins, the errors were $0.0845$ for the teacher, $0.0389$ for individual students on average and $0.0197$ for the probability average.
Better calibration is a possible explanation for the transfer gain, but we did not measure it for the averaged logits used as targets, and other properties of the targets change as well.

\begin{table}[t]
\centering
\begin{tabular}{@{}rrrrrr@{}}
\toprule
$K$ & Seed 100 & Seed 101 & Seed 102 & Mean & Pool\\
\midrule
5 & 74.74 & 74.70 & 74.97 & 74.80 & 78.35\\
11 & 74.77 & 74.84 & 74.91 & 74.84 & 78.64\\
15 & 74.95 & 74.86 & 74.82 & 74.88 & 78.86\\
\bottomrule
\end{tabular}
\caption{Top-1 accuracy (\%) for three new students at each teacher pool size in the second replication. The final column scores the pool itself. Members average $76.1\%$ throughout.}
\label{tab:site}
\end{table}

\paragraph{Feature and logit matching.}
In the WKD authors' combined recipe (WKD-LF) we kept the ResNet32$\times$4 feature targets and class cost matrix fixed and varied only the logit target.
Seeds $100$ through $102$, disjoint from the WKD-F pool, averaged $76.10\%$ under WKD-F.
Both WKD-LF conditions scored higher, with a paired advantage for pooled logits of only $0.07$ points (SE $0.20$).
The teacher effect under plain KD thus does not clearly extend to this loss.

Pooling predictions still helped under WKD-LF.
Six students with seeds $100$ through $105$ averaged $76.48\pm0.23\%$ and the strongest reached $76.82\%$.
Their probability pool scored $78.84\%$, gaining $2.36$ points over the mean and exceeding the WKD-F pool's $78.48\%$.

\begin{figure}[t]
\centering
\includegraphics[width=\columnwidth]{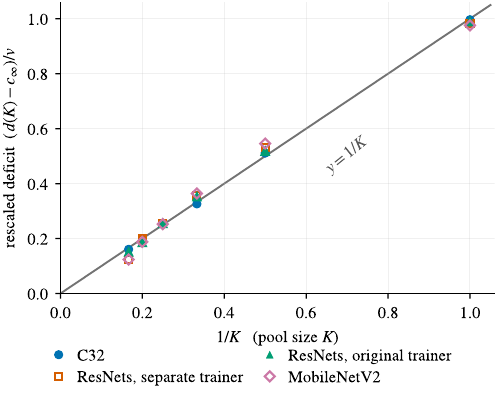}
\caption{Rescaled deficits for the four experiments in Table~\ref{tab:fit}. Each series uses its own fitted constants, so agreement with the diagonal tests the form of the curve. The image points use accuracies rounded to two decimals for plotting.}
\label{fig:fit}
\end{figure}

\paragraph{Replication with another training recipe.}
On separate hardware, logit distillation at $T=1$ gave $72.75\%$ with one original-teacher control.
Across pool sizes the mean student gains over that one control ranged from $2.05$ to $2.13$ points (Table~\ref{tab:site}).
The student gained little as the pool grew.
It remained about $1.2$ to $1.3$ points below the average member.

\subsection{Architecture and pool size}

\paragraph{Comparable inference parameter counts.}
Spending the budget on a deeper published architecture gave a different result from widening the existing student.
A ResNet32$\times$4 student with $7.43$ million parameters ($6.02$ times the small student) averaged about $80.1\%$, beating the six-member pool by about $1.6$ points.
In the second replication, one run of the student widened to five times its parameter count gave $75.85\%$ against the five-member pool's $78.35\%$.
Both used $6.16$ million parameters, and the pool led by $2.50$ points.
The ranking at similar parameter counts can therefore go either way.
Architecture is one likely reason, though the comparisons also differ in recipe and pool size.

\paragraph{A larger capacity gap.}
We also distilled a ResNet50 with $23.71$ million parameters into a MobileNetV2 with $0.81$ million.
We used the \texttt{mdistiller} KD configuration for that pair with the MobileNet learning rate of $0.01$.
Six students averaged $68.06\pm0.76\%$, compared with a published KD score of $67.35\%$.
Their pool scored $72.42\%$.
The gain of $4.36$ points at a $29$-fold gap exceeds the $2.42$ points for the sixfold ResNet pair, though architecture and recipe also differ.

\paragraph{Comparing the curves.}
At each $K$ we averaged accuracy over all $\binom6K$ subsets of the six final checkpoints in each image experiment.
For cells we used the disjoint groups in Section~\ref{sec:pool}.
Fitting the form of (6) to these deficits describes all four curves closely (Table~\ref{tab:fit} and Figure~\ref{fig:fit}).
The second member supplies about half the gain through six members.
For accuracy this pattern is empirical, since the quadratic identity concerns the projected error in gene expression.

\section{Further Related Work}\label{sec:related}

The usefulness of a student depends on the information it receives and on what the evaluation rewards.
Results in other prediction tasks illustrate how the choice of representation, the source of diversity and the comparison design affect both.

\paragraph{What the student learns.}
Distillation extends from class predictions to rubric-conditioned essay scoring~\citep{li2026critic}.
For emotion recognition with missing modalities, a student retrieves missing information from a learned memory and aligns with its teacher~\citep{zhang2026primd}.
A skill retriever can instead learn from a stronger model's reasoning traces during training and encode the request directly at inference~\citep{jiang2026skillreason}.
For agent trajectories, segmenting them into reasoning and action spans and applying a loss to each compresses a teacher agent better than matching its tokens uniformly~\citep{liu2026structured}.
Even when both models observe the same inputs, a pointwise match to a much stronger teacher can be harmful, motivating the use of correlation in DIST~\citep{dist2022}. Ordinal supervision pushes that further: training the student to reproduce the order of the teacher's top-$K$ tokens, without fitting their probability values, removes the teacher's temperature from the objective, and it beat probability matching on every one of six teacher--student pairs~\citep{han2026orderonly}.
Following the teacher everywhere is not safe either: distillation for detection transformers had to stop believing the teacher blindly, which can mislead~\citep{lan2026clockdistill}, and in on-policy self-distillation how much the teacher trusts a token does not say whether emphasizing it serves the training objective, a trust--utility mismatch that calibrating each token's influence addresses~\citep{lan2027trust}.
What to match is itself a design choice: for detectors, matching plain teacher features ignores how each feature contributes to the detection~\citep{lan2024gradient}, and feature selection driven only by the teacher does not follow the student's changing state, which cooperative attention masking adapts to~\citep{lan2025acamkd}.
What distillation changes need not be confined to the target metric: a bias benchmark for text-to-image models that separates four dimensions of bias raised the side effect of distillation among its preliminary findings~\citep{luo2024faintbench}.
Our concordance comparison asks how much scale information to keep.

\paragraph{Geometry of cell populations.}
The geometry of comparison also matters before distillation.
Normalizing cell profiles onto a sphere and using geodesic distance can preserve distinctions lost under $\ell^1$ normalization and Euclidean distance~\citep{rong2024l2}.
Optimal transport can align multi-omics populations when features are weakly linked and cell types are imbalanced~\citep{luo2025cellink}.
Matching a predicted population without a likelihood is the setting of likelihood-free inference as well, where a model can be simulated but has no closed-form likelihood: a network learns the map from data back to the parameters, whose input dimension has to be reduced for the map to be learnable~\citep{zhang2025dimension}, or the posterior density itself, for uncertainty quantification~\citep{zhang2026likelihood}. Learning such a map once replaces a separate model fit for every new dataset~\citep{zhu2026aim}, which is the same trade the student makes against its teacher. Simulators are also built to answer questions a live system cannot be perturbed to answer: a modular digital twin of a short-video platform targets the counterfactual policy evaluation that the platform's own feedback loops make difficult~\citep{zhang2026digitaltwin}, and simulated agent behaviour has been proposed as decision support for transportation service platforms~\citep{xu2026agents}. Our teacher supplies training targets; the primary metric is computed against measured cells.
In our setting the features already correspond, leaving the choice of which differences between populations should count.

\paragraph{Sharing information.}
With many molecular features and few samples, a shared encoder can pool information across DNA methylation datasets~\citep{xu2023miracle}. Two questions about the same text can likewise be learned together: whether a passage was model-generated and which model wrote it share evidence, and training them jointly improved both across nine datasets and four backbone models~\citep{rao2026damtl}.
For single-cell expression prediction from histology, two different predictors can be combined with weights fitted separately for each gene~\citep{luo2026voice}.
Our weights are equal across runs and constant across genes.
When the populations themselves differ, such weights are usually estimated rather than fixed: a fuzzy inference module scores each sample's class and domain evidence so that transfer emphasizes the samples suited to it, since treating all samples equally can transfer the wrong thing~\citep{wang2024fuzzy}, and under a large shift in class proportions a coarse decision is refined with spatial and spectral neighbourhood context rather than trusted on its own~\citep{wang2025serc}.
Our students and their teacher share one population, so neither adjustment arises here.
We also take the drug identities as given. Generative models address the complementary task of proposing new molecules~\citep{xu2024reinvent}.
Predicting a molecule's three-dimensional form from its sequence is a third such task, and for lasso peptides it needs a topology-aware pipeline, because templates are scarce and general-purpose predictors miss their threaded knot~\citep{ouyang2026predicting}.

\paragraph{Where diversity comes from.}
An ensemble of user embedding models can encourage diversity through four architecture families and a redundancy loss~\citep{zheng2026mosaic}.
Diversity can also come from the inputs: for single-source domain generalization in medical image segmentation, a teacher--student scheme augments each instance adversarially rather than the whole image, because image-level augmenters limit how varied the synthetic training data can be~\citep{wang2026tsiaa}.
Members can also be specialized by role and combined through a structured decision procedure rather than averaged~\citep{zhang2026consensus}.
Our students differ only in initialization and training randomness.
They also share a training set, so a later request to remove a training example would reach every member.
Forgetting learned content after training has been cast as gradient-based optimization for tree ensembles~\citep{chen2025future}, and for generative recommenders, whose identifiers are shared between the items to forget and those to keep, as a reassignment of those tokens~\citep{chen2026tracer}.
For weight averaging, shared ancestry can instead be useful.
The weights of a released model and its fine-tuned descendants retain enough common structure to distinguish parent from child~\citep{li2026witness}.
Provenance can also be placed there deliberately: an owner-controlled signal embedded in an agent's memory-write decisions attributes a leaked or migrated snapshot when logs, visible outputs and trusted metadata are absent~\citep{zhang2026memmark}.
Another way to reduce deployment cost is quantization.
For language models of code, eight-bit quantization preserved comparable performance while four-bit quantization reduced it~\citep{haque2025quantization}.
A distillation scheme can also be training-only, transferring fine detail and long-range context so that the deployed network stays small where computing resources are limited~\citep{lan2026recokd}.
Pruning is a second route, where judging weight importance at a fine and a coarse granularity together prunes a language model better than either alone~\citep{liu2025toward}, and a third is to search a network's width and classifier shape against the compute budget of the target platform~\citep{liu2024tsla}.
Even the scaling factor of a low-rank adapter matters: replacing $\alpha/r$ with $\alpha/\sqrt{r}$ keeps accuracy rising as the rank grows~\citep{liu2025rora}.
Training in half precision saves memory as well as time, but needs care: GNN systems that simply lowered precision underperformed and showed abnormal accuracy until value overflow was handled directly~\citep{tarafder2025halfgnn}.
That tradeoff remains open for cell ensembles.

\paragraph{Paying for extra computation.}
A pool of $K$ members pays $K$ forward passes on every input, whether or not that input needs them.
Holding that cost fixed is itself a design goal elsewhere: for continual adaptation of a biomedical vision--language model, reusing one low-rank adapter and recording the correction it learned keeps the trainable parameter count and the inference path fixed, where task-specific prompts, adapters or experts enlarge the model state as tasks accumulate~\citep{wang2027lora}.
Where the extra computation is optional, an agent can learn when to spend it, deciding whether to reason at all, in which role, and under how large a budget~\citep{liu2026should}. Where to direct the effort can also be fixed by structure rather than decided call by call: ranking a document's sections before reading them closely, then extracting details over repeated passes, was reported to raise cross-domain accuracy by $13.2\%$ on average over retrieval and research-agent baselines across seven backbone models~\citep{ma2026intragent}.
When several agents run together, routing to each only the shared context its role needs cut tokens by $35\%$ and runtime by $38\%$ on average without a loss in task performance~\citep{liu2026rcrrouter}.
Randomness and budget can also be set jointly within a single trajectory from decoder-side signals, which used $13.8$--$52.7\%$ fewer inference tokens on average than the recommended static settings~\citep{luo2026autocrat}.
Which calls deserve the budget is the harder half: in financial document question answering the cost of an optional deeper call was predictable to $R^2=0.93$, while ranking the calls that would actually gain reached only $0.60$ AUC~\citep{zhu2026token}. A cheap pass can also do the proposing and an expensive one only the judging: a causal connectionist-temporal-classification decoder emits partial transcripts that the original attention decoder reranks, which gave a large offline recognizer a streaming mode~\citep{zhou2025whisper}. Revising an output as more input arrives carries its own cost: live translation captions produced by re-translation flicker, and a deployed system has to trade that against a strict latency budget~\citep{arkhangorodsky2021meetdot}.
Effort can also be spent where it cannot change the outcome: whether a coding agent's risk treatments are warranted has been evaluated on its own~\citep{luo2026paranoiaeval}, and such defensive actions concentrate at the turns where every next action leads to the same outcome, leaving the success rate unchanged~\citep{luo2026overdefense}.
Selection applies to stored experience too: admitting memories through paired execution tests and gating when a recipient uses them is needed because indiscriminate reuse costs processing time and can lower task success~\citep{liu2026sedm}.
Our pool makes no such decision, so every gain reported here is measured at full cost.

\paragraph{Model size and small data.}
With few samples, a larger model is not automatically a better one.
In biomedical imaging, networks trained from scratch at a size chosen for the task have been used in place of fine-tuned ImageNet backbones, for left-ventricle segmentation in cardiac MRI~\citep{liu2023interpretable,liu2022explainable} and for 1p/19q codeletion status in low-grade gliomas, where the smaller network beat three fine-tuned backbones on the same small dataset~\citep{liu2022efficient}.
A narrow task can also be served by small heads on a general representation: support vector machines on frozen protein language model embeddings annotate the ring and plug residues that a lasso peptide's structure is then built around~\citep{ouyang2026predicting}.
Our capacity ladder points the same way: a model five times wider than the $3.21$M student scores no better than the student, while five independent copies of it do.

\paragraph{Choosing weights and settings.}
Balancing the contributions of several objectives also arises in multi-reward reinforcement learning~\citep{zheng2026dara}.
Our fixed grids vary a small number of weights at a time.
For coupled settings, search conditioned on past measurements can outperform treating the settings independently~\citep{esmat2026ann}.
An alternative is to select a configuration for each problem instance from a fixed portfolio~\citep{zhao2026nominate}.
These possibilities limit what a finite grid can establish about a loss.

\paragraph{Correcting a fitted model.}
The output to preserve determines which correction is appropriate.
TabFM-Logit adds a correction while retaining the structural coefficients of a choice model~\citep{wang2026tabfm}.
TIMBRE changes forecast interval widths while preserving the median~\citep{guan2026timbre}.
Our correction targets the predicted mean itself and can also rescale the spread.

\paragraph{What a comparison holds fixed.}
Differences in experimental protocols can make results difficult to compare~\citep{wang2026industrialvla}.
Whether one component helps one model more than another is a difference of differences, and it needs all four cells run under one protocol: an audit of two public coding-agent leaderboards found no top-20 entry whose four runs recorded matching harness versions within 30 days, and every per-task contrast it could inspect mixed protocols~\citep{tan2026harness}.
A reported score depends on the checkpoint~\citep{fan2026moving}, and evaluation settings can even reverse a ranking on alignment benchmarks~\citep{li2026safetyrepro}.
In an unlearning study an effect changed sign at a second seed~\citep{li2026canaries}.
On fixed web-agent executions, requiring a judge to find recorded support rather than predict likely completion removed most of a reported lead while leaving the ranking intact, and scoring each agent more accurately made the difference between them less accurate, because their errors had partly cancelled~\citep{wang2026same}.
Who or what does the judging also bounds what a comparison can show: rule-based and model-based evaluators miss risks in an agent's step-by-step actions, and retrieving comparable past cases to reason from was needed to bring an evaluator to human-level accuracy~\citep{luo2025agentauditor}.
When two collections cannot be shown to share their source metadata, the honest report is configuration sensitivity rather than a causal ablation~\citep{wu2026quarterly}.
We therefore distinguish replication over seeds from uncertainty over examples and specify the family of paired tests for multiplicity correction, as do \citet{fan2026chains}.

\paragraph{Attributing a gain.}
An end-to-end score alone may leave the source of a gain unclear~\citep{chaughule2026who}. An audit of social world models shows how far that can go: a negotiation assistant can reach a good deal without predicting the other person's response, and of 113 audited works only two primary evaluations compared an explicit forecast with the response it was meant to predict~\citep{jiang2026socialgap}.
For example, gradient attribution can lose to a random mask when both choose from the same parameters~\citep{sun2026lora}.
An audit of test-time search for world action models found a learned candidate selector scoring below random selection, with most states offering no selection headroom at all~\citep{liu2026does}.
Comparing graph-based and flat agent memory can similarly confound the graph with the candidates available to it~\citep{wang2026provenance}.
Separating what a component contributes from what the rest of the system would have done anyway needs the comparison made where the choice has consequences, as in role play, where what an assigned persona changed is distinguished from what the actor model's own defaults kept~\citep{zhang2026animask}.
Our repeated-cell and distinct-input controls separately test sample count and new information.

\paragraph{What a score misses.}
A probe with high AUC need not detect the intended property~\citep{li2026auc}.
A concept pruned out of a diffusion model can be revived from the pattern of which weights were zeroed, so a score showing it gone is not evidence that it is~\citep{zhang2026roots}.
An aggregate also hides differences between items: under one unlearning procedure some samples are reliably erased while others persist, and which is which can be estimated beforehand from the model's internal pathways~\citep{cheng2026circuit}. Checking each part on its own can also miss what the parts compose into: fragments of a restricted request, innocuous when judged alone, were recombined through an agent's memory into the content the check was meant to withhold~\citep{rao2026fragfuse}. A benchmark can be built so that the breakdown is available: a 500-hour set of earnings calls ships speaker roles and industry labels beside its transcripts, so recognition error can be read per speaker and per industry rather than as one number~\citep{jiang2026earnings25}.
One number can also conflate dimensions that behave differently, which is why bias in text-to-image models has been resolved into separate social dimensions instead~\citep{luo2026biasig}.
A language model that ignores context can appear robust to misleading context~\citep{sun2026scope}; reading unchanged performance as robustness skips the prior question of whether the signal was registered at all, which for frustration in voice-native models has been separated into whether it is expressed, perceived and then used~\citep{luo2026frustration}.
What a benchmark covers decides what its score can show: robustness benchmarks had concentrated on hallucination and on misleading text, leaving misleading visual inputs unmeasured~\citep{chen2026mvibench}, and reasoning in text-to-image generation was found underdeveloped only once it was assessed directly across commonsense, mathematical and other reasoning categories~\citep{chen2025r2ibench}. How demanding its items are matters as much as which categories it spans: safety evaluations built from requests that need little subject knowledge leave a model untested on knowledge-intensive scientific ones, which a benchmark drawn from six regulated domains asks directly~\citep{jiang2026sosbench}.
Traces with equal final-answer scores can differ in whether they acknowledge a biasing input~\citep{sun2026bias}.
For mismatched image and claim pairs, lower quartiles and support ratios can reveal local mismatches hidden by a mean~\citep{li2026unmatch}.
In the same spirit, reporting distribution-sensitive scores alongside correlation reveals how differently students with similar mean predictions can distribute expression across cells.

\bibliography{aaai2027}

\begin{thebibliography}{145}
\providecommand{\natexlab}[1]{#1}

\bibitem[{Abe et~al.(2022)Abe, Buchanan, Pleiss, Zemel, and
  Cunningham}]{abe2022deep}
Abe, T.; Buchanan, E.~K.; Pleiss, G.; Zemel, R.; and Cunningham, J.~P. 2022.
\newblock Deep Ensembles Work, But Are They Necessary?
\newblock In \emph{Advances in Neural Information Processing Systems},
  volume~35.

\bibitem[{Adduri et~al.(2025)Adduri, Gautam, Bevilacqua, Imran, Shah,
  Naghipourfar, Teyssier, Ilango, Nagaraj, Dong, Ricci-Tam et~al.}]{state2025}
Adduri, A.~K.; Gautam, D.; Bevilacqua, B.; Imran, A.; Shah, R.; Naghipourfar,
  M.; Teyssier, N.; Ilango, R.; Nagaraj, S.; Dong, M.; Ricci-Tam, C.; et~al.
  2025.
\newblock Predicting cellular responses to perturbation across diverse contexts
  with {S}tate.
\newblock bioRxiv 2025.06.26.661135.

\bibitem[{Agueh and Carlier(2011)}]{agueh2011}
Agueh, M.; and Carlier, G. 2011.
\newblock Barycenters in the {W}asserstein Space.
\newblock \emph{SIAM Journal on Mathematical Analysis}, 43(2): 904--924.

\bibitem[{Ahlmann-Eltze, Huber, and Anders(2025)}]{ahlmanneltze2025}
Ahlmann-Eltze, C.; Huber, W.; and Anders, S. 2025.
\newblock Deep-learning-based gene perturbation effect prediction does not yet
  outperform simple linear baselines.
\newblock \emph{Nature Methods}, 22(8): 1657--1661.

\bibitem[{Allen-Zhu and Li(2023)}]{allenzhu2023ensemble}
Allen-Zhu, Z.; and Li, Y. 2023.
\newblock Towards Understanding Ensemble, Knowledge Distillation and
  Self-Distillation in Deep Learning.
\newblock In \emph{International Conference on Learning Representations
  (ICLR)}. OpenReview.net.

\bibitem[{Arkhangorodsky et~al.(2021)Arkhangorodsky, Chu, Fang, Huang, Jiang,
  Nagesh, Zhang, and Knight}]{arkhangorodsky2021meetdot}
Arkhangorodsky, A.; Chu, C.; Fang, S.; Huang, Y.; Jiang, D.; Nagesh, A.; Zhang,
  B.; and Knight, K. 2021.
\newblock {MeetDot}: Videoconferencing with Live Translation Captions.
\newblock In \emph{Proceedings of the 2021 Conference on Empirical Methods in
  Natural Language Processing: System Demonstrations}, 195--202. Association
  for Computational Linguistics.

\bibitem[{Benamou et~al.(2015)Benamou, Carlier, Cuturi, Nenna, and
  Peyr{\'e}}]{benamou2015bregman}
Benamou, J.-D.; Carlier, G.; Cuturi, M.; Nenna, L.; and Peyr{\'e}, G. 2015.
\newblock Iterative {B}regman Projections for Regularized Transportation
  Problems.
\newblock \emph{SIAM Journal on Scientific Computing}, 37(2): A1111--A1138.

\bibitem[{Beyer et~al.(2022)Beyer, Zhai, Royer, Markeeva, Anil, and
  Kolesnikov}]{beyer2022patient}
Beyer, L.; Zhai, X.; Royer, A.; Markeeva, L.; Anil, R.; and Kolesnikov, A.
  2022.
\newblock Knowledge distillation: {A} good teacher is patient and consistent.
\newblock In \emph{Proceedings of the {IEEE/CVF} Conference on Computer Vision
  and Pattern Recognition (CVPR)}, 10915--10924. IEEE.

\bibitem[{Bouthillier et~al.(2021)Bouthillier, Delaunay, Bronzi, Trofimov,
  Nichyporuk, Szeto, Mohammadi~Sepahvand, Raff, Madan, Voleti, Ebrahimi~Kahou,
  Michalski, Arbel, Pal, Varoquaux, and Vincent}]{bouthillier2021variance}
Bouthillier, X.; Delaunay, P.; Bronzi, M.; Trofimov, A.; Nichyporuk, B.; Szeto,
  J.; Mohammadi~Sepahvand, N.; Raff, E.; Madan, K.; Voleti, V.; Ebrahimi~Kahou,
  S.; Michalski, V.; Arbel, T.; Pal, C.; Varoquaux, G.; and Vincent, P. 2021.
\newblock Accounting for Variance in Machine Learning Benchmarks.
\newblock In \emph{Proceedings of Machine Learning and Systems (MLSys)},
  volume~3, 747--769.

\bibitem[{Card et~al.(2020)Card, Henderson, Khandelwal, Jia, Mahowald, and
  Jurafsky}]{card2020power}
Card, D.; Henderson, P.; Khandelwal, U.; Jia, R.; Mahowald, K.; and Jurafsky,
  D. 2020.
\newblock With Little Power Comes Great Responsibility.
\newblock In \emph{Proceedings of the 2020 Conference on Empirical Methods in
  Natural Language Processing (EMNLP)}, 9263--9274. Association for
  Computational Linguistics.

\bibitem[{Chaughule et~al.(2026)Chaughule, Zhang, Tajwar, Menta, Vats, Jain,
  Chadha, and Chaudhary}]{chaughule2026who}
Chaughule, V.; Zhang, Y.; Tajwar, M.~A.; Menta, S.~A.; Vats, S.; Jain, V.;
  Chadha, A.; and Chaudhary, D. 2026.
\newblock Who Makes the Decision? {A}uditing an Agentic {LLM} Pipeline for
  Illicit Cryptocurrency Transaction Monitoring.
\newblock arXiv:2611.29829.

\bibitem[{Chen et~al.(2026{\natexlab{a}})Chen, Peng, Min, Sun, Chen, Yan, Yang,
  and Cheng}]{chen2026mvibench}
Chen, H.; Peng, J.; Min, D.; Sun, C.; Chen, K.; Yan, Y.; Yang, X.; and Cheng,
  L. 2026{\natexlab{a}}.
\newblock {MVI}-Bench: A Comprehensive Benchmark for Evaluating Robustness to
  Misleading Visual Inputs in {LVLMs}.
\newblock In \emph{Proceedings of the International Conference on Machine
  Learning}.

\bibitem[{Chen et~al.(2025{\natexlab{a}})Chen, Lin, Xu, Shen, Yao, Rimchala,
  Zhang, and Huang}]{chen2025r2ibench}
Chen, K.; Lin, Z.; Xu, Z.; Shen, Y.; Yao, Y.; Rimchala, J.; Zhang, J.; and
  Huang, L. 2025{\natexlab{a}}.
\newblock {R2I}-Bench: Benchmarking Reasoning-Driven Text-to-Image Generation.
\newblock In \emph{Proceedings of the 2025 Conference on Empirical Methods in
  Natural Language Processing}, 12595--12630.

\bibitem[{Chen et~al.(2026{\natexlab{b}})Chen, Cheng, Fan, Amiri, Wu, Tolomei,
  and Zhang}]{chen2026tracer}
Chen, Z.; Cheng, J.; Fan, Z.; Amiri, H.; Wu, D.; Tolomei, G.; and Zhang, Y.
  2026{\natexlab{b}}.
\newblock {TRACER}: Token {ReA}ssignment for Concept {ER}asure in Generative
  Recommendation.
\newblock In \emph{Advances in Neural Information Processing Systems}.

\bibitem[{Chen et~al.(2025{\natexlab{b}})Chen, Huang, Cheng, Guo, Wang,
  Morishetti, Nag, and Amiri}]{chen2025future}
Chen, Z.; Huang, J.; Cheng, J.; Guo, Y.; Wang, M.; Morishetti, L.; Nag, K.; and
  Amiri, H. 2025{\natexlab{b}}.
\newblock {FUTURE}: Flexible Unlearning for Tree Ensemble.
\newblock In \emph{Proceedings of the 34th ACM International Conference on
  Information and Knowledge Management}, 4680--4684. Association for Computing
  Machinery.

\bibitem[{Cheng et~al.(2026)Cheng, Chen, Agarwal, and Amiri}]{cheng2026circuit}
Cheng, J.; Chen, Z.; Agarwal, C.; and Amiri, H. 2026.
\newblock A Mechanistic Perspective and Circuit-Guided Difficulty Metric for
  Unlearning.
\newblock arXiv:2601.09624.

\bibitem[{Cui et~al.(2024{\natexlab{a}})Cui, Wang, Maan, Pang, Luo, Duan, and
  Wang}]{cui2024scgpt}
Cui, H.; Wang, C.; Maan, H.; Pang, K.; Luo, F.; Duan, N.; and Wang, B.
  2024{\natexlab{a}}.
\newblock {scGPT}: toward building a foundation model for single-cell
  multi-omics using generative {AI}.
\newblock \emph{Nature Methods}, 21(8): 1470--1480.

\bibitem[{Cui et~al.(2024{\natexlab{b}})Cui, Qin, Gao, Zhang, Xu, Wu, Li, Sun,
  Zhou, and Li}]{sinkd2024}
Cui, X.; Qin, Y.; Gao, Y.; Zhang, E.; Xu, Z.; Wu, T.; Li, K.; Sun, X.; Zhou,
  W.; and Li, H. 2024{\natexlab{b}}.
\newblock Sinkhorn Distance Minimization for Knowledge Distillation.
\newblock arXiv:2402.17110.

\bibitem[{Cuturi(2013)}]{cuturi2013}
Cuturi, M. 2013.
\newblock Sinkhorn Distances: Lightspeed Computation of Optimal Transport.
\newblock In \emph{Advances in Neural Information Processing Systems},
  volume~26, 2292--2300.

\bibitem[{Cuturi and Doucet(2014)}]{cuturi2014fast}
Cuturi, M.; and Doucet, A. 2014.
\newblock Fast Computation of {W}asserstein Barycenters.
\newblock In \emph{Proceedings of the 31st International Conference on Machine
  Learning}, volume~32 of \emph{Proceedings of Machine Learning Research},
  685--693. PMLR.

\bibitem[{Dem{\v{s}}ar(2006)}]{demsar2006statistical}
Dem{\v{s}}ar, J. 2006.
\newblock Statistical Comparisons of Classifiers over Multiple Data Sets.
\newblock \emph{Journal of Machine Learning Research}, 7: 1--30.

\bibitem[{Dognin et~al.(2019{\natexlab{a}})Dognin, Melnyk, Mroueh, Ross,
  Santos, and Sercu}]{dognin2019wasserstein}
Dognin, P.; Melnyk, I.; Mroueh, Y.; Ross, J.; Santos, C.~D.; and Sercu, T.
  2019{\natexlab{a}}.
\newblock Wasserstein Barycenter Model Ensembling.
\newblock In \emph{International Conference on Learning Representations}.

\bibitem[{Dognin et~al.(2019{\natexlab{b}})Dognin, Melnyk, Mroueh, Ross,
  Nogueira~dos Santos, and Sercu}]{dognin2019wbc}
Dognin, P.~L.; Melnyk, I.; Mroueh, Y.; Ross, J.; Nogueira~dos Santos, C.; and
  Sercu, T. 2019{\natexlab{b}}.
\newblock {W}asserstein Barycenter Model Ensembling.
\newblock In \emph{International Conference on Learning Representations
  (ICLR)}. OpenReview.net.

\bibitem[{Esmat et~al.(2026)Esmat, Lacewell, Gobriel, Jain, and
  Jannesari}]{esmat2026ann}
Esmat, S.; Lacewell, C.~W.; Gobriel, S.; Jain, N.; and Jannesari, A. 2026.
\newblock {LLM}-Guided {ANN} Index Optimization for Human-Object Interaction
  Retrieval.
\newblock arXiv:2606.05489.

\bibitem[{Fan, Li, and Zhuang(2026)}]{fan2026chains}
Fan, Z.; Li, Y.; and Zhuang, Z. 2026.
\newblock Chains That See, Answers That Don't: A Multi-Aspect Evaluation Recipe
  for Forced Chain-of-Thought on {Video-MME}.
\newblock arXiv:2606.22862.

\bibitem[{Fan et~al.(2026)Fan, Li, Zhuang, Sun, and Wang}]{fan2026moving}
Fan, Z.; Li, Y.; Zhuang, Z.; Sun, X.; and Wang, Y. 2026.
\newblock The Moving Target: A Longitudinal Audit of Trust-Benchmark Score
  Drift Across Open-Source Chat {LLM} Release Lines.
\newblock arXiv:2607.02587.

\bibitem[{Feydy et~al.(2019)Feydy, S{\'e}journ{\'e}, Vialard, Amari,
  Trouv{\'e}, and Peyr{\'e}}]{feydy2019}
Feydy, J.; S{\'e}journ{\'e}, T.; Vialard, F.-X.; Amari, S.-i.; Trouv{\'e}, A.;
  and Peyr{\'e}, G. 2019.
\newblock Interpolating between Optimal Transport and {MMD} using Sinkhorn
  Divergences.
\newblock In \emph{Proceedings of the Twenty-Second International Conference on
  Artificial Intelligence and Statistics}, volume~89 of \emph{Proceedings of
  Machine Learning Research}, 2681--2690. PMLR.

\bibitem[{Gandhi et~al.(2025)Gandhi, Javadi, Svensson, Khan, Jones, Yu, Merico,
  Goodarzi, and Alidoust}]{tahoex1_2025}
Gandhi, S.; Javadi, F.; Svensson, V.; Khan, U.; Jones, M.~G.; Yu, J.; Merico,
  D.; Goodarzi, H.; and Alidoust, N. 2025.
\newblock {Tahoe-x1}: Scaling Perturbation-Trained Single-Cell Foundation
  Models to 3 Billion Parameters.
\newblock bioRxiv 2025.10.23.683759.

\bibitem[{Gong and Kumar(2024)}]{gong2024gnnone}
Gong, Y.; and Kumar, P. 2024.
\newblock {GNNOne}: A Unified System Optimizations for {GNN} Kernels.
\newblock In \emph{Proceedings of the 33rd International Symposium on
  High-Performance Parallel and Distributed Computing}, 15--27. Association for
  Computing Machinery.

\bibitem[{Gong et~al.(2025)Gong, Tarafder, Afrin, and Kumar}]{gong2025pitfalls}
Gong, Y.; Tarafder, A.~K.; Afrin, S.; and Kumar, P. 2025.
\newblock Identifying and Analyzing Pitfalls in {GNN} Systems.
\newblock In \emph{2025 USENIX Annual Technical Conference (USENIX ATC 25)},
  1605--1624. USENIX Association.

\bibitem[{Gretton et~al.(2012)Gretton, Borgwardt, Rasch, Sch{\"o}lkopf, and
  Smola}]{gretton2012}
Gretton, A.; Borgwardt, K.~M.; Rasch, M.~J.; Sch{\"o}lkopf, B.; and Smola,
  A.~J. 2012.
\newblock A Kernel Two-Sample Test.
\newblock \emph{Journal of Machine Learning Research}, 13: 723--773.

\bibitem[{Guan et~al.(2026)Guan, Zhang, Liu, Xu, Sun, Song, and
  Zhao}]{guan2026timbre}
Guan, X.; Zhang, Z.; Liu, H.; Xu, P.; Sun, Y.; Song, C.; and Zhao, Q. 2026.
\newblock {TIMBRE}: Teaching Time Series Forecasters to Read, Remember, and
  Reconcile.
\newblock arXiv:2610.04795.

\bibitem[{Han, Wu, and Huang(2026)}]{han2026orderonly}
Han, G.; Wu, Y.; and Huang, X. 2026.
\newblock Order-Only On-Policy Distillation.
\newblock \emph{arXiv preprint arXiv:2611.02112}.

\bibitem[{Haque et~al.(2025)Haque, Yang, Yang, and Xu}]{haque2025quantization}
Haque, M.~N.; Yang, H.; Yang, Z.; and Xu, B. 2025.
\newblock How Quantization Impacts Privacy Risk on {LLMs} for Code?
\newblock arXiv:2508.00128.

\bibitem[{Hinton, Vinyals, and Dean(2015)}]{hinton2015}
Hinton, G.~E.; Vinyals, O.; and Dean, J. 2015.
\newblock Distilling the Knowledge in a Neural Network.
\newblock NIPS 2014 Deep Learning Workshop, arXiv:1503.02531.

\bibitem[{Huang et~al.(2017)Huang, Li, Pleiss, Liu, Hopcroft, and
  Weinberger}]{huang2017snapshot}
Huang, G.; Li, Y.; Pleiss, G.; Liu, Z.; Hopcroft, J.~E.; and Weinberger, K.~Q.
  2017.
\newblock Snapshot Ensembles: Train 1, Get {M} for Free.
\newblock In \emph{International Conference on Learning Representations
  (ICLR)}. OpenReview.net.

\bibitem[{Huang et~al.(2022)Huang, You, Wang, Qian, and Xu}]{dist2022}
Huang, T.; You, S.; Wang, F.; Qian, C.; and Xu, C. 2022.
\newblock Knowledge Distillation from {A} Stronger Teacher.
\newblock In \emph{Advances in Neural Information Processing Systems},
  volume~35, 33716--33727.

\bibitem[{Huang et~al.(2026)Huang, Xu, Liu, Zheng, Zhou, Qi, Yao, Liu, Xu, Xu,
  Huang, Fu, and Lin}]{huang2026guide}
Huang, Y.; Xu, T.; Liu, J.; Zheng, T.; Zhou, S.; Qi, S.; Yao, J.; Liu, S.; Xu,
  H.; Xu, P.; Huang, B.; Fu, H.; and Lin, L. 2026.
\newblock Guide, Then Let Go: Gap-Adaptive Teacher Scheduling for Sparse-Reward
  Agentic {RL}.
\newblock arXiv:2609.37898.

\bibitem[{Izmailov et~al.(2018)Izmailov, Podoprikhin, Garipov, Vetrov, and
  Wilson}]{izmailov2018swa}
Izmailov, P.; Podoprikhin, D.; Garipov, T.; Vetrov, D.~P.; and Wilson, A.~G.
  2018.
\newblock Averaging Weights Leads to Wider Optima and Better Generalization.
\newblock In \emph{Proceedings of the Thirty-Fourth Conference on Uncertainty
  in Artificial Intelligence (UAI)}, 876--885. AUAI Press.

\bibitem[{Jiang et~al.(2026{\natexlab{a}})Jiang, Lin, Cui, Liu, Liu, Yang,
  Wang, Yang, and Zhu}]{jiang2026skillreason}
Jiang, D.; Lin, E.; Cui, L.; Liu, H.; Liu, M.; Yang, F.; Wang, H.; Yang, Z.;
  and Zhu, C. 2026{\natexlab{a}}.
\newblock {SkillReason}: Reasoning-Enhanced Agent Skill Retrieval for Implicit
  User Requests.
\newblock arXiv:2608.08640.

\bibitem[{Jiang and Wang(2026)}]{jiang2026socialgap}
Jiang, D.; and Wang, A. 2026.
\newblock The Social World Model Evaluation Gap.
\newblock In \emph{NeurIPS Workshop on Foundation Models for Temporal Systems:
  From Forecasting to World Modeling}.

\bibitem[{Jiang et~al.(2026{\natexlab{b}})Jiang, Yan, Wang, An, Zhao, and
  Lai}]{ocoot2026}
Jiang, D.; Yan, Z.; Wang, Q.; An, Z.; Zhao, Y.; and Lai, L. 2026{\natexlab{b}}.
\newblock {OCOO-T}: {A} Simple and Scalable Virtual Cell Model for
  Transcriptional Perturbation Response Prediction.
\newblock Preprint, arXiv:2606.12838.

\bibitem[{Jiang et~al.(2026{\natexlab{c}})Jiang, Zhou, Wadhawan, Fahy, Ramesh,
  Weisberg, Derkachevskiy, Sheehan, Prasad, and
  Franceschini}]{jiang2026earnings25}
Jiang, D.; Zhou, H.; Wadhawan, A.; Fahy, B.; Ramesh, V.; Weisberg, D.;
  Derkachevskiy, D.; Sheehan, H.; Prasad, S.; and Franceschini, M.
  2026{\natexlab{c}}.
\newblock {Earnings25}: A Comprehensive 500-Hour Speech Benchmark for Finance.
\newblock In \emph{Interspeech}, 1959--1963.

\bibitem[{Jiang et~al.(2026{\natexlab{d}})Jiang, Ma, Xu, Li, Rao,
  Ramasubramanian, Niu, Li, Chen, Xiang, and Poovendran}]{jiang2026sosbench}
Jiang, F.; Ma, F.; Xu, Z.; Li, Y.; Rao, Z.; Ramasubramanian, B.; Niu, L.; Li,
  B.; Chen, X.; Xiang, Z.; and Poovendran, R. 2026{\natexlab{d}}.
\newblock {SoSBench}: Benchmarking Safety Alignment on Six Scientific Domains.
\newblock In \emph{International Conference on Learning Representations
  (ICLR)}.

\bibitem[{Krizhevsky(2009)}]{krizhevsky2009cifar}
Krizhevsky, A. 2009.
\newblock Learning Multiple Layers of Features from Tiny Images.
\newblock Technical report, University of Toronto.

\bibitem[{Krogh and Vedelsby(1994)}]{krogh1995neural}
Krogh, A.; and Vedelsby, J. 1994.
\newblock Neural Network Ensembles, Cross Validation, and Active Learning.
\newblock In \emph{Advances in Neural Information Processing Systems},
  volume~7, 231--238. MIT Press.

\bibitem[{Lakens(2017)}]{lakens2017equivalence}
Lakens, D. 2017.
\newblock Equivalence Tests: A Practical Primer for $t$ Tests, Correlations,
  and Meta-Analyses.
\newblock \emph{Social Psychological and Personality Science}, 8(4): 355--362.

\bibitem[{Lakshminarayanan, Pritzel, and Blundell(2017)}]{lakshminarayanan2017}
Lakshminarayanan, B.; Pritzel, A.; and Blundell, C. 2017.
\newblock Simple and Scalable Predictive Uncertainty Estimation using Deep
  Ensembles.
\newblock In \emph{Advances in Neural Information Processing Systems},
  volume~30, 6402--6413.

\bibitem[{Lan et~al.(2026)Lan, Hsu, Khan, and Jiang}]{lan2026recokd}
Lan, Q.; Hsu, Y.-C.; Khan, N.~S.; and Jiang, X. 2026.
\newblock {ReCo-KD}: Region- and Context-Aware Knowledge Distillation for
  Efficient {3D} Medical Image Segmentation.
\newblock \emph{arXiv preprint arXiv:2601.08301}.

\bibitem[{Lan and Tian(2024)}]{lan2024gradient}
Lan, Q.; and Tian, Q. 2024.
\newblock Gradient-Guided Knowledge Distillation for Object Detectors.
\newblock In \emph{Proceedings of the IEEE/CVF Winter Conference on
  Applications of Computer Vision}.

\bibitem[{Lan and Tian(2025)}]{lan2025acamkd}
Lan, Q.; and Tian, Q. 2025.
\newblock {ACAM-KD}: Adaptive and Cooperative Attention Masking for Knowledge
  Distillation.
\newblock In \emph{Proceedings of the IEEE/CVF International Conference on
  Computer Vision}.

\bibitem[{Lan and Tian(2026)}]{lan2026clockdistill}
Lan, Q.; and Tian, Q. 2026.
\newblock {CLoCKDistill}: Consistent Location-and-Context-aware Knowledge
  Distillation for {DETRs}.
\newblock In \emph{Proceedings of the IEEE/CVF Winter Conference on
  Applications of Computer Vision}.

\bibitem[{Lan et~al.(2027)Lan, Xiao, Guan, Fan, Lin, Choi, and
  Zhu}]{lan2027trust}
Lan, Q.; Xiao, X.; Guan, X.; Fan, M.; Lin, M.; Choi, J.~I.; and Zhu, L. 2027.
\newblock Trust Is Not Enough: Influence Calibration for On-Policy
  Self-Distillation in Agentic {RL}.
\newblock In \emph{Proceedings of the AAAI Conference on Artificial
  Intelligence}.

\bibitem[{Li et~al.(2026{\natexlab{a}})Li, Zeng, Luo, Jia, Li, Geng, Kolter,
  Lee, and Li}]{li2026witness}
Li, S.; Zeng, H.; Luo, X.; Jia, F.; Li, F.; Geng, Z.; Kolter, J.~Z.; Lee,
  T.~S.; and Li, T. 2026{\natexlab{a}}.
\newblock Witness Overlap: Directional Provenance Inside Open-Weight Model
  Families.
\newblock In \emph{Advances in Neural Information Processing Systems}.

\bibitem[{Li et~al.(2026{\natexlab{b}})Li, Lian, Yang, Xia, Liu, Xu, Ma, Cao,
  and Gong}]{li2026unmatch}
Li, X.; Lian, L.; Yang, Y.; Xia, Y.; Liu, C.~C.; Xu, Y.; Ma, Y.; Cao, J.; and
  Gong, Y. 2026{\natexlab{b}}.
\newblock {UNMATCH}: Selective Unbalanced Token-Patch Matching for Forensic
  Image-Claim Verification.
\newblock arXiv:2609.31766.

\bibitem[{Li et~al.(2027)Li, Yang, Zhang, Hao, Zhang, Sha, Zhou, Cao, and
  Ma}]{li2026critic}
Li, X.; Yang, Y.; Zhang, Y.; Hao, R.; Zhang, H.; Sha, Z.; Zhou, Y.; Cao, J.;
  and Ma, Y. 2027.
\newblock {CRITIC}: Rubric-Conditioned Essay Scoring via Score-Blind
  Distillation and Channel-Wise Adapters.
\newblock In \emph{Artificial Neural Networks and Machine Learning -- ICANN
  2026}, Lecture Notes in Computer Science, 207--217. Springer.

\bibitem[{Li, Fan, and Zhuang(2026{\natexlab{a}})}]{li2026canaries}
Li, Y.; Fan, Z.; and Zhuang, Z. 2026{\natexlab{a}}.
\newblock Auditing Reasoning-Trace Memorization Claims after Unlearning with
  Head-Conditioned Canaries.
\newblock arXiv:2605.18891.

\bibitem[{Li, Fan, and Zhuang(2026{\natexlab{b}})}]{li2026safetyrepro}
Li, Y.; Fan, Z.; and Zhuang, Z. 2026{\natexlab{b}}.
\newblock {SafetyRepro}: Configuration-Conditional Rank Instability on
  Alignment Benchmarks.
\newblock arXiv:2605.25492.

\bibitem[{Li, Fan, and Zhuang(2026{\natexlab{c}})}]{li2026auc}
Li, Y.; Fan, Z.; and Zhuang, Z. 2026{\natexlab{c}}.
\newblock When {AUC} 0.998 Is Not Enough: A Candidate Evaluation Protocol for
  Hidden-State Probes of Indirect Prompt Injection in Multimodal Computer-Use
  Agents.
\newblock arXiv:2606.22864.

\bibitem[{Lichtendahl, Grushka-Cockayne, and
  Winkler(2013)}]{lichtendahl2013average}
Lichtendahl, K.~C.; Grushka-Cockayne, Y.; and Winkler, R.~L. 2013.
\newblock Is It Better to Average Probabilities or Quantiles?
\newblock \emph{Management Science}, 59(7): 1594--1611.

\bibitem[{Lin(1989)}]{lin1989}
Lin, L. I.-K. 1989.
\newblock A Concordance Correlation Coefficient to Evaluate Reproducibility.
\newblock \emph{Biometrics}, 45(1): 255--268.

\bibitem[{Liu et~al.(2021)Liu, Deng, Yuan, Lin, Song, and
  Wang}]{liu2022explainable}
Liu, J.; Deng, F.; Yuan, G.; Lin, X.; Song, H.; and Wang, Y. 2021.
\newblock An Explainable Convolutional Neural Networks for Automatic
  Segmentation of the Left Ventricle in Cardiac {MRI}.
\newblock In \emph{Proceedings of CECNet 2021: The 11th International
  Conference on Electronics, Communications and Networks}, Frontiers in
  Artificial Intelligence and Applications, 306--314. IOS Press.

\bibitem[{Liu et~al.(2022{\natexlab{a}})Liu, Deng, Yuan, Yang, Song, and
  Luo}]{liu2022efficient}
Liu, J.; Deng, F.; Yuan, G.; Yang, C.; Song, H.; and Luo, L.
  2022{\natexlab{a}}.
\newblock An Efficient {CNN} for Radiogenomic Classification of Low-Grade
  Gliomas on {MRI} in a Small Dataset.
\newblock \emph{Wireless Communications and Mobile Computing}, 2022: 8856789.

\bibitem[{Liu et~al.(2025{\natexlab{a}})Liu, Kong, Dong, Shen, Zhao, Tang,
  Yuan, Niu, Zhang, Lin, Huang, and Wang}]{liu2025rora}
Liu, J.; Kong, Z.; Dong, P.; Shen, X.; Zhao, P.; Tang, H.; Yuan, G.; Niu, W.;
  Zhang, W.; Lin, X.; Huang, D.; and Wang, Y. 2025{\natexlab{a}}.
\newblock {RoRA}: Efficient Fine-Tuning of {LLM} with Reliability Optimization
  for Rank Adaptation.
\newblock In \emph{ICASSP 2025 -- 2025 IEEE International Conference on
  Acoustics, Speech and Signal Processing (ICASSP)}, 1--5. IEEE.

\bibitem[{Liu et~al.(2026{\natexlab{a}})Liu, Kong, Dong, Yang, Li, Xie, Gong,
  Shen, Zhao, Tang, Yuan, Niu, Zhang, Lin, Huang, and Wang}]{liu2026structured}
Liu, J.; Kong, Z.; Dong, P.; Yang, C.; Li, T.; Xie, Y.; Gong, Y.; Shen, X.;
  Zhao, P.; Tang, H.; Yuan, G.; Niu, W.; Zhang, W.; Lin, X.; Huang, D.; and
  Wang, Y. 2026{\natexlab{a}}.
\newblock Structured Agent Distillation for Large Language Model Agents.
\newblock In \emph{Proceedings of the 25th International Conference on
  Autonomous Agents and Multiagent Systems}, 3676--3685.

\bibitem[{Liu et~al.(2025{\natexlab{b}})Liu, Kong, Zhao, Yang, Shen, Tang,
  Yuan, Niu, Zhang, Lin, Huang, and Wang}]{liu2025toward}
Liu, J.; Kong, Z.; Zhao, P.; Yang, C.; Shen, X.; Tang, H.; Yuan, G.; Niu, W.;
  Zhang, W.; Lin, X.; Huang, D.; and Wang, Y. 2025{\natexlab{b}}.
\newblock Toward Adaptive Large Language Models Structured Pruning via
  Hybrid-grained Weight Importance Assessment.
\newblock In \emph{Proceedings of the AAAI Conference on Artificial
  Intelligence}, volume~39, 18879--18887.

\bibitem[{Liu et~al.(2024)Liu, Kong, Zhao, Zeng, Tang, Shen, Yang, Zhang, Yuan,
  Niu, Lin, and Wang}]{liu2024tsla}
Liu, J.; Kong, Z.; Zhao, P.; Zeng, W.; Tang, H.; Shen, X.; Yang, C.; Zhang, W.;
  Yuan, G.; Niu, W.; Lin, X.; and Wang, Y. 2024.
\newblock {TSLA}: A Task-Specific Learning Adaptation for Semantic Segmentation
  on Autonomous Vehicles Platform.
\newblock \emph{IEEE Transactions on Computer-Aided Design of Integrated
  Circuits and Systems}, 44(4): 1406--1419.

\bibitem[{Liu et~al.(2026{\natexlab{b}})Liu, Sun, Kong, Fan, Dong, Yang, Zhang,
  Yuan, Lin, Wang, and Huang}]{liu2026does}
Liu, J.; Sun, D.; Kong, Z.; Fan, Z.; Dong, P.; Yang, F.; Zhang, W.; Yuan, G.;
  Lin, X.; Wang, Y.; and Huang, D. 2026{\natexlab{b}}.
\newblock When Does Test-Time Search Help World Action Models? An Empirical
  Audit of Candidate Selection and Simulator Integrity.
\newblock arXiv:2610.41970.

\bibitem[{Liu et~al.(2022{\natexlab{b}})Liu, Yuan, Yang, Song, and
  Luo}]{liu2023interpretable}
Liu, J.; Yuan, G.; Yang, C.; Song, H.; and Luo, L. 2022{\natexlab{b}}.
\newblock An Interpretable {CNN} for the Segmentation of the Left Ventricle in
  Cardiac {MRI} by Real-Time Visualization.
\newblock \emph{Computer Modeling in Engineering \& Sciences}, 135(2):
  1571--1587.

\bibitem[{Liu et~al.(2026{\natexlab{c}})Liu, Zhao, Kong, Shen, Dong, Yang, Cui,
  Tang, Yuan, Niu, Zhang, Lin, Liu, Wang, and Huang}]{liu2026should}
Liu, J.; Zhao, P.; Kong, Z.; Shen, X.; Dong, P.; Yang, F.; Cui, L.; Tang, H.;
  Yuan, G.; Niu, W.; Zhang, W.; Lin, X.; Liu, G.; Wang, Y.; and Huang, D.
  2026{\natexlab{c}}.
\newblock When Should a Robot Think? Resource-Aware Reasoning via Reinforcement
  Learning for Embodied Robotic Decision-Making.
\newblock arXiv:2603.16673.

\bibitem[{Liu et~al.(2026{\natexlab{d}})Liu, Zhao, Kong, Zhang, Yang, Dong,
  Yang, Fan, Li, Tang, Yuan, Niu, Nanjekye, Lin, Huang, and
  Wang}]{liu2026rcrrouter}
Liu, J.; Zhao, P.; Kong, Z.; Zhang, W.; Yang, F.; Dong, P.; Yang, C.; Fan, W.;
  Li, T.; Tang, H.; Yuan, G.; Niu, W.; Nanjekye, J.; Lin, X.; Huang, D.; and
  Wang, Y. 2026{\natexlab{d}}.
\newblock {RCR}-Router: Role-Conditioned Context Routing for Resource-Efficient
  Multi-Agent {LLM} Systems.
\newblock In \emph{Findings of the Association for Computational Linguistics:
  EMNLP 2026}, 8938--8963. Association for Computational Linguistics.

\bibitem[{Liu et~al.(2026{\natexlab{e}})Liu, Min, Wang, Yao, Han, Zhang, He,
  Li, Qi, Xu, Ding, Tang, You, Ai, Yang, He, and Shi}]{liu2026sedm}
Liu, Y.; Min, A.; Wang, Y.; Yao, Y.; Han, Y.; Zhang, R.; He, J.; Li, Z.; Qi,
  Y.; Xu, H.; Ding, Z.; Tang, Y.; You, Q.; Ai, L.; Yang, E.; He, L.; and Shi,
  T. 2026{\natexlab{e}}.
\newblock {SEDM}: Selective Self-Evolving Distributed Memory for Agents.
\newblock \emph{arXiv preprint arXiv:2509.09498}.

\bibitem[{Lobacheva et~al.(2020)Lobacheva, Chirkova, Kodryan, and
  Vetrov}]{lobacheva2020power}
Lobacheva, E.; Chirkova, N.; Kodryan, M.; and Vetrov, D. 2020.
\newblock On Power Laws in Deep Ensembles.
\newblock In \emph{Advances in Neural Information Processing Systems},
  volume~33.

\bibitem[{Luo et~al.(2025{\natexlab{a}})Luo, Dai, Ni, Li, Zhang, Wang, Liu, and
  Salam}]{luo2025agentauditor}
Luo, H.; Dai, S.; Ni, C.; Li, X.; Zhang, G.; Wang, K.; Liu, T.; and Salam, H.
  2025{\natexlab{a}}.
\newblock {AgentAuditor}: Human-Level Safety and Security Evaluation for {LLM}
  Agents.
\newblock In \emph{Advances in Neural Information Processing Systems}.

\bibitem[{Luo et~al.(2024)Luo, Deng, Chen, and Liu}]{luo2024faintbench}
Luo, H.; Deng, Z.; Chen, R.; and Liu, Z. 2024.
\newblock {FAI}ntbench: A Holistic and Precise Benchmark for Bias Evaluation in
  Text-to-Image Models.
\newblock In \emph{ICML 2024 Workshop on Data-centric Machine Learning Research
  (DMLR)}.

\bibitem[{Luo et~al.(2026{\natexlab{a}})Luo, Huang, Huang, Deng, Chen, Li, Liu,
  and Salam}]{luo2026biasig}
Luo, H.; Huang, Z.; Huang, H.; Deng, Z.; Chen, R.; Li, X.; Liu, Z.; and Salam,
  H. 2026{\natexlab{a}}.
\newblock {BiasIG}: Benchmarking Multi-dimensional Social Biases in
  Text-to-Image Models.
\newblock In \emph{Proceedings of the International Joint Conference on Neural
  Networks}.

\bibitem[{Luo et~al.(2026{\natexlab{b}})Luo, Liu, Zhang, Pang, Wen, Ma, Yao,
  Zhang, Zhang, Chen, and Salam}]{luo2026autocrat}
Luo, H.; Liu, Q.; Zhang, J.; Pang, H.; Wen, J.; Ma, Y.; Yao, Y.; Zhang, C.;
  Zhang, H.; Chen, Y.; and Salam, H. 2026{\natexlab{b}}.
\newblock {AutoCRAT}: Within-trajectory Joint Control of Stochasticity and
  Compute for {LLM} Reasoning.
\newblock In \emph{Findings of the Association for Computational Linguistics:
  EMNLP 2026}, 20592--20612.

\bibitem[{Luo et~al.(2026{\natexlab{c}})Luo, Liu, Zhang, Xu, Jin, Chen, Liu,
  and Salam}]{luo2026overdefense}
Luo, H.; Liu, X.; Zhang, X.; Xu, Z.; Jin, Y.; Chen, Y.; Liu, X.; and Salam, H.
  2026{\natexlab{c}}.
\newblock Over-Defense in Coding Agents Begins at Silent Forks.
\newblock \emph{arXiv preprint arXiv:2610.24949}.

\bibitem[{Luo, Lu, and Salam(2026)}]{luo2026frustration}
Luo, H.; Lu, Y.; and Salam, H. 2026.
\newblock Voice-Native {LLMs} Hear Frustration but Do Not Listen to It.
\newblock \emph{arXiv preprint arXiv:2611.02893}.

\bibitem[{Luo et~al.(2026{\natexlab{d}})Luo, Zhang, Xu, Huang, Jin, Li, and
  Salam}]{luo2026paranoiaeval}
Luo, H.; Zhang, X.; Xu, Z.; Huang, Z.; Jin, Y.; Li, X.; and Salam, H.
  2026{\natexlab{d}}.
\newblock {ParanoiaEval}: Benchmarking Unnecessary Defensive Work in Agentic
  Coding.
\newblock \emph{arXiv preprint arXiv:2610.08662}.

\bibitem[{Luo et~al.(2025{\natexlab{b}})Luo, Huang, Zeng, Tao, Bao, Feng,
  Hopkirk, Pham, Bate, Saunders et~al.}]{luo2025cellink}
Luo, X.; Huang, Y.; Zeng, H.; Tao, Y.; Bao, X.; Feng, F.; Hopkirk, A.~L.; Pham,
  T.; Bate, T. S.~R.; Saunders, D.~C.; et~al. 2025{\natexlab{b}}.
\newblock {CelLink}: integrating single-cell multi-omics data with weak feature
  linkage and imbalanced cell populations.
\newblock \emph{Nucleic Acids Research}, 53(22): gkaf1270.

\bibitem[{Luo et~al.(2026{\natexlab{e}})Luo, Tao, Zeng, Wang, Ouyang, Zhu, Liu,
  Chen, and Liu}]{luo2026voice}
Luo, X.; Tao, Y.; Zeng, H.; Wang, S.; Ouyang, C.; Zhu, M.; Liu, K.; Chen, S.;
  and Liu, J. 2026{\natexlab{e}}.
\newblock {VOICE}: A Vision-Omics Foundation Model Integrating Direct and
  Retrieval-Based Prediction of In-situ Single-Cell Gene Expression.
\newblock arXiv:2608.08366.

\bibitem[{Lv, Yang, and Li(2024)}]{wkd2024}
Lv, J.; Yang, H.; and Li, P. 2024.
\newblock Wasserstein Distance Rivals {Kullback-Leibler} Divergence for
  Knowledge Distillation.
\newblock In \emph{Advances in Neural Information Processing Systems},
  volume~37, 65445--65475.

\bibitem[{Ma et~al.(2026)Ma, Rao, Li, Chen, Sun, Zhao, Chen, and
  Xiang}]{ma2026intragent}
Ma, F.; Rao, Z.; Li, X.; Chen, Z.; Sun, H.; Zhao, Y.; Chen, X.; and Xiang, Z.
  2026.
\newblock {IntrAgent}: An {LLM} Agent for Content-Grounded Information
  Retrieval through Literature Review.
\newblock In \emph{Proceedings of the 64th Annual Meeting of the Association
  for Computational Linguistics (Volume 1: Long Papers)}, 674--715. Association
  for Computational Linguistics.

\bibitem[{Malinin, Mlodozeniec, and Gales(2020)}]{malinin2020ensemble}
Malinin, A.; Mlodozeniec, B.; and Gales, M. 2020.
\newblock Ensemble Distribution Distillation.
\newblock In \emph{International Conference on Learning Representations}.

\bibitem[{Mej{\'i}a et~al.(2025)Mej{\'i}a, Miller, Leblanc, Wang, Swain, and
  de~Lima~Camillo}]{mejia2025}
Mej{\'i}a, G.~M.; Miller, H.~E.; Leblanc, F. J.~A.; Wang, B.; Swain, B.; and
  de~Lima~Camillo, L.~P. 2025.
\newblock Diversity by Design: Addressing Mode Collapse Improves {scRNA}-seq
  Perturbation Modeling on Well-Calibrated Metrics.
\newblock Preprint, arXiv:2506.22641.

\bibitem[{Musgrave, Belongie, and Lim(2020)}]{musgrave2020metric}
Musgrave, K.; Belongie, S.~J.; and Lim, S.-N. 2020.
\newblock A Metric Learning Reality Check.
\newblock In \emph{Computer Vision -- {ECCV} 2020}, volume 12370 of
  \emph{Lecture Notes in Computer Science}, 681--699. Springer.

\bibitem[{Nam et~al.(2022)Nam, Lee, Heo, and Lee}]{nam2022improving}
Nam, G.; Lee, H.; Heo, B.; and Lee, J. 2022.
\newblock Improving Ensemble Distillation With Weight Averaging and
  Diversifying Perturbation.
\newblock In \emph{Proceedings of the 39th International Conference on Machine
  Learning}, volume 162 of \emph{Proceedings of Machine Learning Research},
  16353--16367. PMLR.

\bibitem[{Nam et~al.(2021)Nam, Yoon, Lee, and Lee}]{nam2021diversity}
Nam, G.; Yoon, J.; Lee, Y.; and Lee, J. 2021.
\newblock Diversity Matters When Learning From Ensembles.
\newblock In \emph{Advances in Neural Information Processing Systems},
  volume~34, 8367--8377.

\bibitem[{Narang et~al.(2021)Narang, Chung, Tay, Fedus, Fevry, Matena, Malkan,
  Fiedel, Shazeer, Lan, Zhou, Li, Ding, Marcus, Roberts, and
  Raffel}]{narang2021transformer}
Narang, S.; Chung, H.~W.; Tay, Y.; Fedus, L.; Fevry, T.; Matena, M.; Malkan,
  K.; Fiedel, N.; Shazeer, N.; Lan, Z.; Zhou, Y.; Li, W.; Ding, N.; Marcus, J.;
  Roberts, A.; and Raffel, C. 2021.
\newblock Do Transformer Modifications Transfer Across Implementations and
  Applications?
\newblock In \emph{Proceedings of the 2021 Conference on Empirical Methods in
  Natural Language Processing (EMNLP)}, 5758--5773. Association for
  Computational Linguistics.

\bibitem[{Ouyang et~al.(2026)Ouyang, Ran, Zhu, and Yang}]{ouyang2026predicting}
Ouyang, X.; Ran, X.; Zhu, D.; and Yang, Z.~J. 2026.
\newblock Predicting lasso peptide structure with {LassoPred}.
\newblock In \emph{Methods in Enzymology}, volume 730, 91--106. Elsevier.

\bibitem[{Rao et~al.(2026{\natexlab{a}})Rao, Mohamed, Liu, and
  Liu}]{rao2026damtl}
Rao, Z.; Mohamed, Y.; Liu, S.; and Liu, Z. 2026{\natexlab{a}}.
\newblock Two Birds with One Stone: Multi-task Detection and Attribution of
  {LLM}-Generated Text.
\newblock In \emph{Security and Privacy in Communication Networks
  (SecureComm)}, 582--601. Springer Nature Switzerland.

\bibitem[{Rao et~al.(2026{\natexlab{b}})Rao, Zhu, Lu, Chen, Niu, Guan, Li, and
  Xiang}]{rao2026fragfuse}
Rao, Z.; Zhu, W.; Lu, C.~A.; Chen, Z.; Niu, W.; Guan, L.; Li, B.; and Xiang, Z.
  2026{\natexlab{b}}.
\newblock {FragFuse}: Bypassing Access Control of Large Language Model Agents
  via Memory-Based Query Fragmentation and Fusion.
\newblock In \emph{35th USENIX Security Symposium (USENIX Security 26)},
  4761--4780. USENIX Association.

\bibitem[{Reimers and Gurevych(2017)}]{reimers2017reporting}
Reimers, N.; and Gurevych, I. 2017.
\newblock Reporting Score Distributions Makes a Difference: Performance Study
  of {LSTM}-networks for Sequence Tagging.
\newblock In \emph{Proceedings of the 2017 Conference on Empirical Methods in
  Natural Language Processing (EMNLP)}, 338--348. Association for Computational
  Linguistics.

\bibitem[{Replogle et~al.(2022)Replogle, Saunders, Pogson, Hussmann, Lenail,
  Guna, Mascibroda, Wagner, Adelman, Lithwick-Yanai, Iremadze, Oberstrass,
  Lipson, Bonnar, Jost, Norman, and Weissman}]{replogle2022perturbseq}
Replogle, J.~M.; Saunders, R.~A.; Pogson, A.~N.; Hussmann, J.~A.; Lenail, A.;
  Guna, A.; Mascibroda, L.; Wagner, E.~J.; Adelman, K.; Lithwick-Yanai, G.;
  Iremadze, N.; Oberstrass, F.; Lipson, D.; Bonnar, J.~L.; Jost, M.; Norman,
  T.~M.; and Weissman, J.~S. 2022.
\newblock Mapping information-rich genotype-phenotype landscapes with
  genome-scale {Perturb-seq}.
\newblock \emph{Cell}, 185(14): 2559--2575.e28.

\bibitem[{Rong et~al.(2024)Rong, Cai, Qiu, Xu, Garmire, Lian, and
  Xin}]{rong2024l2}
Rong, Z.; Cai, J.; Qiu, J.; Xu, P.; Garmire, L.~X.; Lian, Q.; and Xin, H. 2024.
\newblock {L2} Normalization and Geodesic Distance for Enhanced Information
  Preservation in Visualizing High-dimensional Single-cell Sequencing Data.
\newblock In \emph{Proceedings of the 15th ACM International Conference on
  Bioinformatics, Computational Biology and Health Informatics}, 1--11. ACM.

\bibitem[{Roohani, Huang, and Leskovec(2024)}]{roohani2024gears}
Roohani, Y.; Huang, K.; and Leskovec, J. 2024.
\newblock Predicting transcriptional outcomes of novel multigene perturbations
  with {GEARS}.
\newblock \emph{Nature Biotechnology}, 42(6): 927--935.

\bibitem[{Singh and Jaggi(2020)}]{singh2020otfusion}
Singh, S.~P.; and Jaggi, M. 2020.
\newblock Model Fusion via Optimal Transport.
\newblock In \emph{Advances in Neural Information Processing Systems},
  volume~33, 22045--22055.

\bibitem[{Stanton et~al.(2021)Stanton, Izmailov, Kirichenko, Alemi, and
  Wilson}]{stanton2021kd}
Stanton, S.; Izmailov, P.; Kirichenko, P.; Alemi, A.~A.; and Wilson, A.~G.
  2021.
\newblock Does Knowledge Distillation Really Work?
\newblock In \emph{Advances in Neural Information Processing Systems},
  volume~34, 6906--6919.

\bibitem[{Sun et~al.(2026{\natexlab{a}})Sun, Chow, Wang, Liu, Gao, Wu, and
  Kong}]{sun2026scope}
Sun, X.; Chow, W.; Wang, Y.; Liu, J.; Gao, W.; Wu, Q.; and Kong, L.
  2026{\natexlab{a}}.
\newblock Learning When to Trust via Selective Context Preference Optimization.
\newblock arXiv:2608.06377.

\bibitem[{Sun et~al.(2026{\natexlab{b}})Sun, Gao, Wang, Kong, Li, Fan, Zhuang,
  Dong, Zheng, Paranjape, Mandal, and Zhang}]{sun2026bias}
Sun, X.; Gao, W.; Wang, Y.; Kong, L.; Li, Y.; Fan, Z.; Zhuang, Z.; Dong, W.;
  Zheng, Z.; Paranjape, H.; Mandal, A.; and Zhang, J.~R. 2026{\natexlab{b}}.
\newblock Beyond Accuracy: Measuring Bias Acknowledgment in Chain-of-Thought
  Reasoning for Responsible {AI} Evaluation.
\newblock arXiv:2606.15127.

\bibitem[{Sun et~al.(2026{\natexlab{c}})Sun, Zhou, Xiang, Zhang, Xu, Guan, Ma,
  and Xu}]{sun2026lora}
Sun, Y.; Zhou, J.; Xiang, Z.; Zhang, Y.; Xu, P.; Guan, X.; Ma, R.; and Xu, H.
  2026{\natexlab{c}}.
\newblock Static Gradient Attribution Underperforms a Density-Matched Random
  Mask on Loss-Based Forgetting Within {LoRA} {B}-Matrix.
\newblock arXiv:2610.12744.

\bibitem[{Tan et~al.(2026)Tan, Jia, Zhu, Han, Wang, and He}]{tan2026harness}
Tan, Y.; Jia, Y.; Zhu, Y.; Han, W.; Wang, S.; and He, J. 2026.
\newblock Can Coding-Agent Leaderboards Tell Whether a Harness Advantage Is
  Model-Specific? An Audit of {Terminal-Bench} and {SWE-bench}.
\newblock arXiv:2612.00693.

\bibitem[{Tarafder, Gong, and Kumar(2025)}]{tarafder2025halfgnn}
Tarafder, A.~K.; Gong, Y.; and Kumar, P. 2025.
\newblock Optimization of {GNN} Training Through Half-precision.
\newblock In \emph{Proceedings of the 34th International Symposium on
  High-Performance Parallel and Distributed Computing}. Association for
  Computing Machinery.

\bibitem[{Theisen et~al.(2023)Theisen, Kim, Yang, Hodgkinson, and
  Mahoney}]{theisen2023ensembles}
Theisen, R.; Kim, H.; Yang, Y.; Hodgkinson, L.; and Mahoney, M.~W. 2023.
\newblock When Are Ensembles Really Effective?
\newblock In \emph{Advances in Neural Information Processing Systems},
  volume~36.

\bibitem[{Tran et~al.(2021)Tran, Veeling, Roth, Swiatkowski, Dillon, Snoek,
  Mandt, Salimans, Nowozin, and Jenatton}]{tran2020hydra}
Tran, L.; Veeling, B.~S.; Roth, K.; Swiatkowski, J.; Dillon, J.~V.; Snoek, J.;
  Mandt, S.; Salimans, T.; Nowozin, S.; and Jenatton, R. 2021.
\newblock Hydra: Preserving Ensemble Diversity for Model Distillation.
\newblock arXiv:2001.04694.

\bibitem[{Ueda and Nakano(1996)}]{ueda1996generalization}
Ueda, N.; and Nakano, R. 1996.
\newblock Generalization Error of Ensemble Estimators.
\newblock In \emph{Proceedings of International Conference on Neural Networks
  (ICNN'96)}, volume~1, 90--95. IEEE.

\bibitem[{Vi{\~n}as~Torn{\'e} et~al.(2025)Vi{\~n}as~Torn{\'e}, Wiatrak, Piran,
  Fan, Jiang, Teichmann, Nitzan, and Brbi{\'c}}]{vinastorne2025systema}
Vi{\~n}as~Torn{\'e}, R.; Wiatrak, M.; Piran, Z.; Fan, S.; Jiang, L.; Teichmann,
  S.~A.; Nitzan, M.; and Brbi{\'c}, M. 2025.
\newblock Systema: a Framework for Evaluating Genetic Perturbation Response
  Prediction beyond Systematic Variation.
\newblock \emph{Nature Biotechnology}, 44(6): 1050--1059.

\bibitem[{Wang et~al.(2026{\natexlab{a}})Wang, Karimzadeh, Ravindra, Bounds,
  Alerasool, Huang, Ma, Gulbranson, Cui, Lee et~al.}]{xcell2026}
Wang, C.; Karimzadeh, M.; Ravindra, N.~G.; Bounds, L.~R.; Alerasool, N.; Huang,
  A.~C.; Ma, S.; Gulbranson, D.~R.; Cui, H.; Lee, Y.; et~al.
  2026{\natexlab{a}}.
\newblock {X-Cell}: Scaling Causal Perturbation Prediction Across Diverse
  Cellular Contexts via Diffusion Language Models.
\newblock bioRxiv 2026.03.18.712807.

\bibitem[{Wang et~al.(2026{\natexlab{b}})Wang, Ju, Zhang, Sun, Duan, Zheng, and
  Cai}]{wang2026provenance}
Wang, Y.; Ju, J.; Zhang, J.; Sun, Z.; Duan, Y.; Zheng, M.; and Cai, T.
  2026{\natexlab{b}}.
\newblock When Does Execution Provenance Help Agent Memory Retrieval?
\newblock arXiv:2609.25913.

\bibitem[{Wang et~al.(2026{\natexlab{c}})Wang, Rao, Zhang, Li, Wu, Duan, Zheng,
  Wang, You, and Cai}]{wang2026industrialvla}
Wang, Y.; Rao, Z.; Zhang, J.; Li, X.; Wu, Z.; Duan, Y.; Zheng, M.; Wang, F.;
  You, S.; and Cai, T. 2026{\natexlab{c}}.
\newblock {IndustrialVLA-Bench}: A Traceable Multi-Axis Evaluation of Open
  Robot Policy Models.
\newblock arXiv:2609.25562.

\bibitem[{Wang et~al.(2026{\natexlab{d}})Wang, Sun, Kong, Gao, Li, Fan, and
  Zhuang}]{wang2026regimes}
Wang, Y.; Sun, X.; Kong, L.; Gao, W.; Li, Y.; Fan, Z.; and Zhuang, Z.
  2026{\natexlab{d}}.
\newblock Do Time Series Foundation Model Benchmarks Hide Regime-Dependent
  Failures? {E}vidence from Traffic Speed Forecasting.
\newblock arXiv:2606.18367.

\bibitem[{Wang et~al.(2026{\natexlab{e}})Wang, Sun, Li, Fan, and
  Zhuang}]{wang2026tabfm}
Wang, Y.; Sun, X.; Li, Y.; Fan, Z.; and Zhuang, Z. 2026{\natexlab{e}}.
\newblock Embedding Foundation Model Predictions in Discrete-Choice Models with
  Structural Guarantees.
\newblock In \emph{Advances in Neural Information Processing Systems}.

\bibitem[{Wang et~al.(2025)Wang, Chen, Tian, He, and Chen}]{wang2025serc}
Wang, Z.; Chen, L.; Tian, Y.; He, J.; and Chen, C. L.~P. 2025.
\newblock Spatially Enhanced Refined Classifier for Cross-Scene Hyperspectral
  Image Classification.
\newblock \emph{IEEE Transactions on Geoscience and Remote Sensing}, 63: 1--15.

\bibitem[{Wang, Chen, and Wang(2024)}]{wang2024fuzzy}
Wang, Z.; Chen, L.; and Wang, F.-Y. 2024.
\newblock Fuzzy Inference Attention Module for Unsupervised Domain Adaptation.
\newblock \emph{IEEE Transactions on Fuzzy Systems}, 32(4): 1706--1718.

\bibitem[{Wang et~al.(2026{\natexlab{f}})Wang, Chen, Xie, Zhang, Cai, and
  Ding}]{wang2026tsiaa}
Wang, Z.; Chen, L.; Xie, X.; Zhang, Y.; Cai, Y.; and Ding, W.
  2026{\natexlab{f}}.
\newblock Teacher-Student Instance-Level Adversarial Augmentation for Single
  Domain Generalized Medical Image Segmentation.
\newblock \emph{IEEE Transactions on Medical Imaging}, 45(2): 764--776.

\bibitem[{Wang et~al.(2026{\natexlab{g}})Wang, Li, Xue, and Zhu}]{wang2026same}
Wang, Z.; Li, W.; Xue, F.; and Zhu, J. 2026{\natexlab{g}}.
\newblock Same Executions, Different Gaps: Judgment Rules in Web-Agent
  Evaluation.
\newblock arXiv:2611.30190.

\bibitem[{Wang et~al.(2027)Wang, Wang, Zhang, Wang, and Hou}]{wang2027lora}
Wang, Z.; Wang, Y.; Zhang, Y.; Wang, X.; and Hou, Y. 2027.
\newblock Tracing What {LoRA} Learns in Continual Biomedical Vision-Language
  Adaptation.
\newblock In \emph{Proceedings of the AAAI Conference on Artificial
  Intelligence}.

\bibitem[{Wortsman et~al.(2022)Wortsman, Ilharco, Gadre, Roelofs,
  Gontijo~Lopes, Morcos, Namkoong, Farhadi, Carmon, Kornblith, and
  Schmidt}]{wortsman2022soups}
Wortsman, M.; Ilharco, G.; Gadre, S.~Y.; Roelofs, R.; Gontijo~Lopes, R.;
  Morcos, A.~S.; Namkoong, H.; Farhadi, A.; Carmon, Y.; Kornblith, S.; and
  Schmidt, L. 2022.
\newblock Model soups: averaging weights of multiple fine-tuned models improves
  accuracy without increasing inference time.
\newblock In \emph{Proceedings of the 39th International Conference on Machine
  Learning}, volume 162 of \emph{Proceedings of Machine Learning Research},
  23965--23998. PMLR.

\bibitem[{Wu et~al.(2026)Wu, Zhang, Zhu, Yang, and Li}]{wu2026quarterly}
Wu, J.; Zhang, P.; Zhu, D.; Yang, T.; and Li, M. 2026.
\newblock Quarterly Signal Persistence Scoring and Temporal Taxonomy for
  {FAERS} Screening.
\newblock SSRN preprint.

\bibitem[{Xiong et~al.(2026{\natexlab{a}})Xiong, Gungordu, Kerce, and
  Fekri}]{xiong2026adaptive}
Xiong, S.; Gungordu, O.; Kerce, J.~C.; and Fekri, F. 2026{\natexlab{a}}.
\newblock Adaptive Information Control for Search-Augmented {LLM} Reasoning.
\newblock In \emph{Findings of the Association for Computational Linguistics:
  EMNLP 2026}, 1036--1078. Association for Computational Linguistics.

\bibitem[{Xiong, Payani, and Fekri(2026)}]{xiong2026enhancing}
Xiong, S.; Payani, A.; and Fekri, F. 2026.
\newblock Enhancing Language Model Reasoning with Structured Multi-Level
  Modeling.
\newblock In \emph{International Conference on Learning Representations},
  volume 2026, 36557--36610.

\bibitem[{Xiong et~al.(2026{\natexlab{b}})Xiong, Payani, Gungordu, and
  Fekri}]{xiong2026dive}
Xiong, S.; Payani, A.; Gungordu, O.; and Fekri, F. 2026{\natexlab{b}}.
\newblock {DIVE}: Unlocking Self-Improvement in Frozen Language Models Through
  Diversity-Driven Skill Evolution.
\newblock arXiv:2608.12486.

\bibitem[{Xiong et~al.(2025)Xiong, Payani, Yang, and
  Fekri}]{xiong2025deliberate}
Xiong, S.; Payani, A.; Yang, Y.; and Fekri, F. 2025.
\newblock Deliberate Reasoning in Language Models as Structure-Aware Planning
  with an Accurate World Model.
\newblock In \emph{Proceedings of the 63rd Annual Meeting of the Association
  for Computational Linguistics (Volume 1: Long Papers)}, 31900--31931.
  Association for Computational Linguistics.

\bibitem[{Xu et~al.(2023)Xu, Cai, Gao, and Rong}]{xu2023miracle}
Xu, P.; Cai, J.; Gao, Y.; and Rong, Z. 2023.
\newblock {MIRACLE}: Multi-task Learning based Interpretable Regulation of
  Autoimmune Diseases through Common Latent Epigenetics.
\newblock arXiv:2306.13866.

\bibitem[{Xu et~al.(2024)Xu, Fu, Gao, and Sun}]{xu2024reinvent}
Xu, P.; Fu, T.; Gao, W.; and Sun, J. 2024.
\newblock {REINVENT}-Transformer: Molecular De Novo Design through
  Transformer-based Reinforcement Learning.
\newblock In \emph{KDD 2024 Workshop on Artificial Intelligence and Data
  Science for Healthcare (AIDSH)}.

\bibitem[{Xu et~al.(2026)Xu, Shi, Zhang, Lin, Jiang, Zhan, Li, Guo, Cheng, and
  Shen}]{xu2026agents}
Xu, T.; Shi, L.; Zhang, H.; Lin, Y.; Jiang, H.; Zhan, D.; Li, X.; Guo, Z.;
  Cheng, Q.; and Shen, Z.-J.~M. 2026.
\newblock {LLM} Agents in Transportation-enabled Service Platforms: From
  Behavioral Simulation to Platform Decision Support.
\newblock \emph{SSRN preprint 7235878}.

\bibitem[{Zhang et~al.(2026{\natexlab{a}})Zhang, Wang, Kao, Zhang, Gao, Wang,
  Da, Tian, Lyu, and Chen}]{zhang2026consensus}
Zhang, B.; Wang, X.; Kao, H.; Zhang, G.; Gao, C.; Wang, Y.; Da, Z.; Tian, Z.;
  Lyu, N.; and Chen, K. 2026{\natexlab{a}}.
\newblock Consensus Matrix: A Role-Specialized Multi-Agent Framework for
  Structured Collaborative Decision-Making in Agentic Visual Media Workflows.
\newblock In \emph{Proceedings of the IEEE/CVF Conference on Computer Vision
  and Pattern Recognition Workshops}, 4613--4622.

\bibitem[{Zhang et~al.(2026{\natexlab{b}})Zhang, Ding, Yang, Liu, Zhai, Huang,
  Li, Ma, Lu, and Yuan}]{zhang2026roots}
Zhang, C.; Ding, Z.; Yang, C.; Liu, J.; Zhai, X.; Huang, S.; Li, B.; Ma, X.;
  Lu, J.; and Yuan, G. 2026{\natexlab{b}}.
\newblock Roots Beneath the Cut: Uncovering the Risk of Concept Revival in
  Pruning-Based Unlearning for Diffusion Models.
\newblock In \emph{Proceedings of the IEEE/CVF Conference on Computer Vision
  and Pattern Recognition (CVPR)}, 35872--35881.

\bibitem[{Zhang et~al.(2026{\natexlab{c}})Zhang, Lin, He, Jiang, Shen, and
  Zheng}]{zhang2026digitaltwin}
Zhang, H.; Lin, Y.; He, J.; Jiang, D.; Shen, Z.-J.; and Zheng, Z.
  2026{\natexlab{c}}.
\newblock {LLM}-Augmented Digital Twin for Policy Evaluation in Short-Video
  Platforms.
\newblock \emph{arXiv preprint arXiv:2603.11333}.

\bibitem[{Zhang et~al.(2026{\natexlab{d}})Zhang, Mao, Dong, Li, Su, Chen, Yang,
  and Lin}]{zhang2026memmark}
Zhang, H.; Mao, X.; Dong, G.; Li, Z.; Su, X.; Chen, K.; Yang, J.; and Lin, Z.
  2026{\natexlab{d}}.
\newblock {MemMark}: State-Evolution Attribution Watermarking for Agent
  Long-Term Memory Systems.
\newblock In \emph{Findings of the Association for Computational Linguistics:
  EMNLP 2026}.

\bibitem[{Zhang et~al.(2026{\natexlab{e}})Zhang, Pang, Li, Wang, Dong, Xue, Wu,
  Li, Phan, Zhao, Schuller, and Luo}]{zhang2026primd}
Zhang, J.; Pang, Z.; Li, M.; Wang, Y.; Dong, G.; Xue, C.; Wu, Y.; Li, Z.; Phan,
  H.; Zhao, S.; Schuller, B.; and Luo, J. 2026{\natexlab{e}}.
\newblock Modality Disentangled Learning for Incomplete Multimodal Emotion
  Recognition: A Primitive Memory Distillation Perspective.
\newblock In \emph{Findings of the Association for Computational Linguistics:
  EMNLP 2026}, 47534--47552. Association for Computational Linguistics.

\bibitem[{Zhang et~al.(2025)Zhang, Ubas, de~Borja, Svensson, Thomas, Thakar,
  Lai, Winters, Khan, Jones et~al.}]{tahoe100m2025}
Zhang, J.; Ubas, A.~A.; de~Borja, R.; Svensson, V.; Thomas, N.; Thakar, N.;
  Lai, I.; Winters, A.; Khan, U.; Jones, M.~G.; et~al. 2025.
\newblock {Tahoe-100M}: A Giga-Scale Single-Cell Perturbation Atlas for
  Context-Dependent Gene Function and Cellular Modeling.
\newblock bioRxiv 2025.02.20.639398.

\bibitem[{Zhang and Chkrebtii(2026)}]{zhang2026likelihood}
Zhang, R.; and Chkrebtii, O. 2026.
\newblock Likelihood-Free Posterior Density Learning for Uncertainty
  Quantification in Inference Problems.
\newblock \emph{Journal of Machine Learning for Modeling and Computing}, 7(4):
  139--155.

\bibitem[{Zhang, Chkrebtii, and Xiu(2025)}]{zhang2025dimension}
Zhang, R.; Chkrebtii, O.; and Xiu, D. 2025.
\newblock Dimension-Reduced Reconstruction Map Learning for Parameter
  Estimation in Likelihood-Free Inference Problems.
\newblock \emph{Journal of Machine Learning for Modeling and Computing}, 6(4):
  29--50.

\bibitem[{Zhang et~al.(2026{\natexlab{f}})Zhang, Xu, Du, Zhang, and
  Cai}]{zhang2026uopd}
Zhang, W.; Xu, P.; Du, W.; Zhang, J.; and Cai, H. 2026{\natexlab{f}}.
\newblock {UOPD}: Uncertainty-Aware Intervention for On-Policy Distillation of
  Multi-Turn Agents.
\newblock arXiv:2609.34036.

\bibitem[{Zhang et~al.(2026{\natexlab{g}})Zhang, Xu, Luo, Chen, Salam, and
  Liu}]{zhang2026animask}
Zhang, X.; Xu, Z.; Luo, H.; Chen, Y.; Salam, H.; and Liu, X.
  2026{\natexlab{g}}.
\newblock {ANIMASK}: What the Model Contributes to Role Play in Simulated Story
  Worlds.
\newblock \emph{arXiv preprint arXiv:2609.16667}.

\bibitem[{Zhao et~al.(2026)Zhao, Zhao, Guan, Wei, and Deng}]{zhao2026nominate}
Zhao, Y.; Zhao, Q.; Guan, X.; Wei, K.; and Deng, Y. 2026.
\newblock Nominate-then-Adjudicate: {LLM}-Assisted One-Pass and Per-Instance
  {MIP} Solver Tuning.
\newblock arXiv:2610.29391.

\bibitem[{Zheng et~al.(2026{\natexlab{a}})Zheng, Sun, Mou, Ma, You, He,
  Paranjape, Agarwal, and Li}]{zheng2026mosaic}
Zheng, J.~Z.; Sun, X.; Mou, X.; Ma, Y.; You, C.; He, M.~J.; Paranjape, H.;
  Agarwal, A.; and Li, H. 2026{\natexlab{a}}.
\newblock {Mosaic}: A Fleet of User Embedding Specialists for Recommendation at
  {Meta}.
\newblock In \emph{Proceedings of the 20th ACM Conference on Recommender
  Systems}, 1314--1323. ACM.

\bibitem[{Zheng et~al.(2026{\natexlab{b}})Zheng, Zhai, Cheng, Sha, Huang, Zhou,
  Qi, Liang, Ding, and Xu}]{zheng2026dara}
Zheng, T.; Zhai, S.; Cheng, Z.; Sha, T.; Huang, Y.; Zhou, S.; Qi, S.; Liang,
  J.; Ding, X.; and Xu, P. 2026{\natexlab{b}}.
\newblock Make Sparse Rewards Count: Density-Aware Reward Aggregation for
  Multi-Reward {RL}.
\newblock arXiv:2610.00574.

\bibitem[{Zhou et~al.(2025)Zhou, Song, Fahy, Song, Zhang, Peng, Wadhawan,
  Jiang, Verma, Ramesh, Prasad, and Franceschini}]{zhou2025whisper}
Zhou, H.; Song, X.; Fahy, B.; Song, Q.; Zhang, B.; Peng, Z.; Wadhawan, A.;
  Jiang, D.; Verma, A.; Ramesh, V.; Prasad, S.; and Franceschini, M.~M. 2025.
\newblock Adapting {Whisper} for Streaming Speech Recognition via Two-Pass
  Decoding.
\newblock In \emph{Interspeech}, 4428--4432.

\bibitem[{Zhu et~al.(2026{\natexlab{a}})Zhu, Yang, Ding, and
  Qi}]{zhu2026stress}
Zhu, J.; Yang, Y.; Ding, X.; and Qi, R. 2026{\natexlab{a}}.
\newblock Stress-Testing Structure-Aware Calibration of Malware Graph Neural
  Networks under Type Shift.
\newblock arXiv:2609.28517.

\bibitem[{Zhu et~al.(2026{\natexlab{b}})Zhu, Yang, Ding, and Qi}]{zhu2026token}
Zhu, J.; Yang, Y.; Ding, X.; and Qi, R. 2026{\natexlab{b}}.
\newblock Token-Budgeted Escalation for Financial Document Question Answering:
  Cost Is Predictable, Benefit Is the Bottleneck.
\newblock arXiv:2610.07760.

\bibitem[{Zhu and Zhang(2026)}]{zhu2026aim}
Zhu, Y.; and Zhang, R. 2026.
\newblock {AIM}: Amortized Inference for Multistate Transition Models.
\newblock \emph{arXiv preprint arXiv:2607.23294}.

\bibitem[{Zhuang, Li, and Fan(2026)}]{zhuang2026mde}
Zhuang, Z.; Li, Y.; and Fan, Z. 2026.
\newblock Pre-Registering the Detectable Effect: A Paired-{MDE} Budget for
  4-bit Quantization Benchmarks, with a Pilot Audit.
\newblock arXiv:2605.28873.

\end{thebibliography}
\end{document}